\documentclass{article}
\usepackage{rsp_preprint}

\usepackage[utf8]{inputenc}
\usepackage[T1]{fontenc}
\usepackage{microtype}
\usepackage{amsmath,amssymb,amsthm,mathtools}
\usepackage{booktabs}
\usepackage{multirow}
\usepackage{longtable}
\usepackage{adjustbox}
\usepackage{array}
\usepackage{graphicx}
\usepackage{xcolor}
\usepackage{enumitem}
\usepackage{listings}
\usepackage{algorithm}
\usepackage{algpseudocode}
\usepackage{url}
\usepackage{hyperref}

\definecolor{rspblue}{HTML}{1B4F72}
\definecolor{rspteal}{HTML}{117A65}
\definecolor{rspamber}{HTML}{B9770E}
\definecolor{rspred}{HTML}{922B21}
\definecolor{rspbg}{HTML}{F4F6F9}

\hypersetup{
  colorlinks=true,
  linkcolor=rspblue,
  citecolor=rspteal,
  urlcolor=rspblue
}
\ExplSyntaxOn
\providecommand{\doi}[1]{\tl_if_in:nnTF{#1}{doi.org/}{\url{#1}}{\url{https://doi.org/#1}}}
\ExplSyntaxOff

\newtheorem{theorem}{Theorem}
\newtheorem{proposition}[theorem]{Proposition}
\newtheorem{lemma}[theorem]{Lemma}

\theoremstyle{definition}

\theoremstyle{remark}

\newcommand{\R}{\mathbb{R}}
\newcommand{\E}{\mathbb{E}}
\newcommand{\Prob}{\mathbb{P}}

\newcommand{\cG}{\mathcal{G}}
\newcommand{\cT}{\mathcal{T}}
\newcommand{\cM}{\mathcal{M}}
\newcommand{\cA}{\mathcal{A}}
\newcommand{\cI}{\mathcal{I}}
\newcommand{\cR}{\mathcal{R}}
\newcommand{\cC}{\mathcal{C}}
\newcommand{\cF}{\mathcal{F}}
\newcommand{\cP}{\mathcal{P}}
\newcommand{\cH}{\mathcal{H}}
\newcommand{\cB}{\mathcal{B}}
\newcommand{\LS}{\mathrm{LS}}

\newcommand{\LM}{\mathrm{LM}}
\newcommand{\CV}{\mathrm{CV}}
\newcommand{\ind}{\mathbf{1}}
\newcommand{\defeq}{\triangleq}
\newcommand{\rspw}{RSP}
\newcommand{\rspbase}{\mbox{RSP-Base}}
\newcommand{\rspllm}{\mbox{RSP-LLM}}
\newcommand{\krspw}{RSP-Rules}
\newcommand{\cert}{RSP-Certify}
\newcommand{\Undo}{\mathrm{Undo}}

\newcommand{\CallsAgent}{469}
\newcommand{\CallsL}{150}

\newcommand{\CostCalls}{775}
\newcommand{\CostSacctCPUh}{96.6}

\newcommand{\CostTokM}{16.34}

\newcommand{\ExtraHFivegaussianunits}{\ensuremath{+}0.318}
\newcommand{\ExtraHFivegaussianunitsHi}{\ensuremath{+}0.380}
\newcommand{\ExtraHFivegaussianunitsLo}{\ensuremath{+}0.256}
\newcommand{\ExtraHFivegaussianunitsN}{25}

\newcommand{\ExtraLminusLLMSRR}{\ensuremath{+}1.300}

\newcommand{\ExtraLminusmainRdeployed}{\ensuremath{+}0.071}
\newcommand{\ExtraLminusmainRdeployedHi}{\ensuremath{+}0.132}
\newcommand{\ExtraLminusmainRdeployedLo}{\ensuremath{+}0.009}

\newcommand{\GOneMinusPatchS}{\ensuremath{+}0.240}

\newcommand{\HThreeHi}{\ensuremath{+}0.129}
\newcommand{\HThreeLo}{\ensuremath{+}0.005}
\newcommand{\HThreeMean}{\ensuremath{+}0.067}

\newcommand{\HThreeP}{0.038}

\newcommand{\KcRerunBernoulliBat}{0.047}
\newcommand{\KcRerunBernoulliBatpair}{0.042}
\newcommand{\KcRerunBernoulliNode}{0.938}
\newcommand{\KcRerunGaussianBat}{0.052}
\newcommand{\KcRerunGaussianBatpair}{0.061}
\newcommand{\KcRerunGaussianNode}{0.939}
\newcommand{\KcRerunPoissonBat}{0.041}
\newcommand{\KcRerunPoissonBatpair}{0.050}
\newcommand{\KcRerunPoissonNode}{0.946}

\newcommand{\KdGainRsqBernoulli}{0.972}
\newcommand{\KdGainRsqGaussian}{0.973}
\newcommand{\KdGainRsqPoisson}{0.960}
\newcommand{\KdNPoints}{81}
\newcommand{\KdSlope}{1.003}
\newcommand{\KdSlopeSE}{0.011}

\newcommand{\MeanAgentRDep}{\ensuremath{+}2.339}
\newcommand{\MeanAgentS}{\ensuremath{+}0.950}

\newcommand{\MeanEBMRDep}{\ensuremath{+}1.961}
\newcommand{\MeanEBMS}{\ensuremath{+}0.677}

\newcommand{\MeanGOneRDep}{\ensuremath{+}1.891}
\newcommand{\MeanGOneS}{\ensuremath{+}0.798}

\newcommand{\MeanGTwoRDep}{\ensuremath{+}1.931}
\newcommand{\MeanGTwoS}{\ensuremath{+}0.900}

\newcommand{\MeanGZeroRDep}{\ensuremath{+}1.783}
\newcommand{\MeanGZeroS}{\ensuremath{+}0.667}

\newcommand{\MeanGamboostLSSS}{\ensuremath{+}0.496}

\newcommand{\MeanGamlssS}{\ensuremath{+}0.546}

\newcommand{\MeanLLMSRRDep}{\ensuremath{+}0.714}
\newcommand{\MeanLLMSRS}{\ensuremath{+}0.499}
\newcommand{\MeanLR}{\ensuremath{+}2.014}
\newcommand{\MeanLRDep}{\ensuremath{+}2.002}
\newcommand{\MeanLS}{\ensuremath{+}0.931}

\newcommand{\MeanMboostRDep}{\ensuremath{+}1.713}
\newcommand{\MeanMboostS}{\ensuremath{+}0.351}

\newcommand{\MeanMgcvS}{\ensuremath{+}0.631}

\newcommand{\MeanPATCHRDep}{\ensuremath{+}0.985}
\newcommand{\MeanPATCHS}{\ensuremath{+}0.558}

\newcommand{\MeanXGBCalS}{\ensuremath{+}0.620}

\newcommand{\NReal}{23}

\newcommand{\NUnitsS}{34}

\newcommand{\PFourXOneGOne}{\ensuremath{+}0.165}
\newcommand{\PFourXOneGTwo}{\ensuremath{+}0.299}
\newcommand{\PFourXOneGZero}{\ensuremath{+}0.000}

\newcommand{\PFourXTwoGOne}{\ensuremath{+}0.300}
\newcommand{\PFourXTwoGTwo}{\ensuremath{+}0.356}
\newcommand{\PFourXTwoGZero}{\ensuremath{+}0.131}

\newcommand{\POneHi}{\ensuremath{+}0.021}
\newcommand{\POneLo}{\ensuremath{+}0.003}
\newcommand{\POneMean}{\ensuremath{+}0.012}

\newcommand{\PThreeNNull}{4}

\newcommand{\PTwoAOne}{\ensuremath{+}0.0124}
\newcommand{\PTwoATwo}{\ensuremath{-}0.0058}
\newcommand{\SZeroGFourFrac}{0.91}

\newcommand{\SZeroGTwoMinusGZero}{\ensuremath{+}0.252}
\newcommand{\SZeroGTwoMinusGZeroHi}{\ensuremath{+}0.368}
\newcommand{\SZeroGTwoMinusGZeroLo}{\ensuremath{+}0.136}
\newcommand{\SZeroMedianNgCO}{0.955}
\newcommand{\SZeroNullCommits}{0}
\newcommand{\SZeroNullTasks}{8}
\newcommand{\SZeroOneBernoulliOOne}{0.033}
\newcommand{\SZeroOneBernoulliOTwoMult}{0.072}
\newcommand{\SZeroOneBernoulliOTwoParam}{0.083}
\newcommand{\SZeroOneGaussianOOne}{0.028}
\newcommand{\SZeroOneGaussianOTwoMult}{0.072}
\newcommand{\SZeroOneGaussianOTwoParam}{0.092}
\newcommand{\SZeroOnePoissonOOne}{0.025}
\newcommand{\SZeroOnePoissonOTwoMult}{0.050}
\newcommand{\SZeroOnePoissonOTwoParam}{0.058}

\newcommand{\TokAgent}{10.38}
\newcommand{\TokL}{2.85}

\newcommand{\DescAgentDists}{student-t 26, gaussian 21, negbin 10, bernoulli 6, poisson 4}
\newcommand{\DescAgentExecErr}{12}
\newcommand{\DescAgentExecTurns}{402}
\newcommand{\DescAgentFailed}{0}
\newcommand{\DescAgentTasks}{67}

\newcommand{\DescGrpCDiff}{\ensuremath{+}0.104}
\newcommand{\DescGrpCDiffHi}{\ensuremath{+}0.196}
\newcommand{\DescGrpCDiffLo}{\ensuremath{+}0.012}

\newcommand{\DescGrpCntDiff}{\ensuremath{-}0.038}
\newcommand{\DescGrpCntDiffHi}{\ensuremath{+}0.026}
\newcommand{\DescGrpCntDiffLo}{\ensuremath{-}0.103}

\newcommand{\DescGrpPowDiff}{\ensuremath{+}0.056}

\newcommand{\DescGrpPowL}{0.937}
\newcommand{\DescGrpPowMain}{0.839}

\newcommand{\DescGrpRampAgent}{0.924}
\newcommand{\DescGrpRampDiff}{\ensuremath{+}0.328}

\newcommand{\DescGrpRampMain}{0.945}

\newcommand{\DescGrpTThreeDiff}{\ensuremath{+}0.057}

\newcommand{\DescLDiffRAtom}{\ensuremath{+}0.087}
\newcommand{\DescLDiffRAtomN}{18}
\newcommand{\DescLDiffRNoAtom}{\ensuremath{-}0.004}
\newcommand{\DescLDiffRNoAtomN}{5}

\newcommand{\DescLTasksAtomR}{18}

\newcommand{\DescLTasksR}{23}

\newcommand{\DescSRCallTwo}{63}
\newcommand{\DescSRFailed}{2}

\newcommand{\DescSRTasks}{67}
\newcommand{\DescSRWithScale}{33}

\newcommand{\BThreeAllCert}{68/75}

\newcommand{\BThreeBuilt}{398}
\newcommand{\BThreeClassLift}{4/32}
\newcommand{\BThreeClassMul}{28/63}
\newcommand{\BThreeClassRe}{21/48}
\newcommand{\BThreeClassSource}{0/3}
\newcommand{\BThreeClassSplit}{3/16}
\newcommand{\BThreeClassWarp}{3/6}

\newcommand{\BThreeEgateAgree}{72/75}

\newcommand{\BThreeLLMCert}{6/18}
\newcommand{\BThreeLLML}{0.182}

\newcommand{\BThreeLaplace}{\ensuremath{+}0.030}
\newcommand{\BThreeLaplaceHi}{\ensuremath{+}0.075}
\newcommand{\BThreeLaplaceLo}{\ensuremath{-}0.014}
\newcommand{\BThreeLaplaceN}{28}

\newcommand{\BThreeMechTwoFeasible}{69/70}

\newcommand{\BThreeN}{75}

\newcommand{\BThreeStepCert}{131/398}
\newcommand{\BThreeSteps}{398}
\newcommand{\BThreeTCons}{293/293}

\newcommand{\BTwoTrueDepK}{\ensuremath{+}0.287}

\newcommand{\BTwoTrueDepS}{\ensuremath{+}0.227}

\newcommand{\BTwoWrongContra}{97/141}

\newcommand{\BTwoWrongDepK}{\ensuremath{+}0.212}

\newcommand{\BTwoWrongDepS}{\ensuremath{+}0.227}

\newcommand{\BTwoWrongHarmAnchor}{8/48}
\newcommand{\BTwoWrongHarmS}{13/48}

\newcommand{\BTwoWrongSBelow}{0/48}
\newcommand{\BTwoWrongTasksContra}{47/48}

\newcommand{\BTwoWrongVKBelow}{4/48}

\newcommand{\CalAllPass}{all nine passed}
\newcommand{\CalEightCells}{9}
\newcommand{\CalEightCovMin}{1.000}
\newcommand{\CalEightCovMinLo}{0.983}
\newcommand{\CalEightNullMax}{0.000}
\newcommand{\CalEightNullMaxHi}{0.036}
\newcommand{\CalEightWorlds}{1{,}980}
\newcommand{\CalFiveADKink}{139}

\newcommand{\CalFiveADMaxDOne}{7.9\cdot10^{-9}}
\newcommand{\CalFiveADMaxDTwo}{1.5\cdot10^{-7}}
\newcommand{\CalFiveADRows}{49{,}344}

\newcommand{\CalFiveALMMaxViol}{9.9\cdot10^{-7}}
\newcommand{\CalFiveALMTasks}{168}
\newcommand{\CalFourOK}{890}
\newcommand{\CalFourSets}{890}
\newcommand{\CalFourTasks}{75}
\newcommand{\CalOneChecks}{240}
\newcommand{\CalOneConfigs}{40}
\newcommand{\CalOneGapMax}{0.0048}

\newcommand{\CalOnePhiErr}{3.6\cdot10^{-15}}
\newcommand{\CalOneViol}{0}
\newcommand{\CalSevenAdvGraph}{0.0500}
\newcommand{\CalSevenAdvN}{200{,}000}
\newcommand{\CalSevenAdvVThree}{0.0750}
\newcommand{\CalSevenCells}{12}
\newcommand{\CalSevenUnitMaxGraph}{0.0432}

\newcommand{\CalSixCPHi}{0.030}
\newcommand{\CalSixContra}{0}
\newcommand{\CalSixTasks}{40}
\newcommand{\CalSixTested}{120}
\newcommand{\CalSixVThree}{0.019}
\newcommand{\CalThreeMaxErr}{4.4\cdot10^{-7}}
\newcommand{\CalTwoConfigs}{60}
\newcommand{\CalTwoMaxEExcess}{3.5\cdot10^{-14}}
\newcommand{\CalTwoMaxPout}{0.0109}

\newcommand{\CostCpuhAll}{62.7}

\newcommand{\CostCpuhRegistered}{46.7}

\newcommand{\EsixCheckTyped}{8/8}
\newcommand{\EsixCheckUntyped}{2/8}

\newcommand{\EthreeAnonFracPointed}{0.00}

\newcommand{\EthreeAnonHarm}{1/8}

\newcommand{\EthreeAnonLminusG}{\ensuremath{+}0.157}
\newcommand{\EthreeAnonLminusGHi}{\ensuremath{+}0.305}
\newcommand{\EthreeAnonLminusGLo}{\ensuremath{+}0.008}

\newcommand{\EthreeAnonUsePointed}{0/8}

\newcommand{\EthreeConsistentFracPointed}{0.00}

\newcommand{\EthreeConsistentHarm}{1/8}

\newcommand{\EthreeConsistentLminusG}{\ensuremath{+}0.284}
\newcommand{\EthreeConsistentLminusGHi}{\ensuremath{+}0.463}
\newcommand{\EthreeConsistentLminusGLo}{\ensuremath{+}0.104}

\newcommand{\EthreeConsistentMinusAnon}{\ensuremath{+}0.127}

\newcommand{\EthreeConsistentUsePointed}{0/8}

\newcommand{\EthreeCounterfactualFracPointed}{0.01}

\newcommand{\EthreeCounterfactualHarm}{1/8}

\newcommand{\EthreeCounterfactualLminusG}{\ensuremath{+}0.207}
\newcommand{\EthreeCounterfactualLminusGHi}{\ensuremath{+}0.359}
\newcommand{\EthreeCounterfactualLminusGLo}{\ensuremath{+}0.056}

\newcommand{\EthreeCounterfactualMinusAnon}{\ensuremath{+}0.051}

\newcommand{\EthreeCounterfactualUsePointed}{0/8}

\newcommand{\EthreeScrambledFracPointed}{0.48}

\newcommand{\EthreeScrambledHarm}{0/8}

\newcommand{\EthreeScrambledLminusG}{\ensuremath{+}0.107}
\newcommand{\EthreeScrambledLminusGHi}{\ensuremath{+}0.238}
\newcommand{\EthreeScrambledLminusGLo}{\ensuremath{-}0.024}

\newcommand{\EthreeScrambledMinusAnon}{\ensuremath{-}0.049}

\newcommand{\EthreeScrambledUsePointed}{1/8}

\newcommand{\LLMCalls}{96}

\newcommand{\LLMTokM}{1.85}

\newcommand{\NOneBlocks}{692}
\newcommand{\NOneDeficient}{27}
\newcommand{\NOneNegAlias}{26}

\newcommand{\PrimThreeHolm}{0.019}

\newcommand{\SuppModel}{\texttt{gemini-4-hydrogen-high}}
\newcommand{\SuppGemCalls}{248}
\newcommand{\SuppGemTokM}{12.48}
\newcommand{\SuppGemInTokM}{4.08}
\newcommand{\SuppGemThinkTokM}{8.23}
\newcommand{\SuppGemVisOutTokM}{0.17}
\newcommand{\SuppGemToolSteps}{0}
\newcommand{\SuppGemLeaks}{0}
\newcommand{\SuppCPUh}{36.7}
\newcommand{\FixOneWrongHarmOld}{13/48}
\newcommand{\FixOneWrongHarmNew}{0/48}
\newcommand{\FixOneWrongAncOld}{8/48}
\newcommand{\FixOneWrongAncNew}{0/48}
\newcommand{\FixOneWrongDiffNew}{+0.058}
\newcommand{\FixOneWrongPNew}{0.047}

\newcommand{\FixOneDocDiffNew}{+0.026}
\newcommand{\FixOneTrueCompNew}{93.7\%}
\newcommand{\FixOneFWER}{0.04997}

\newcommand{\SuppCBFrzDep}{+2.039}
\newcommand{\SuppXGBFrzDep}{+1.996}

\newcommand{\GemBOneUng}{+2.014}
\newcommand{\GemBOneDep}{+2.001}

\newcommand{\GemNullCommits}{0/4}
\newcommand{\GemAtomVal}{98.4\%}
\newcommand{\GemJLLMCert}{8/14}

\newcommand{\GemHThreeUnitDep}{+0.019}
\newcommand{\GemHThreeUnitDepP}{0.049}

\newcommand{\UnitCertAllJAll}{20/23}
\newcommand{\UnitCertAllTCons}{62/62}

\newcommand{\UnitGTwoMinusGZero}{+0.113}
\newcommand{\UnitGTwoMinusGZeroP}{0.002}
\newcommand{\UnitGTwoMinusGOne}{+0.055}
\newcommand{\UnitGTwoMinusGOneP}{0.004}
\newcommand{\UnitWrongMeanDiff}{+0.157}
\newcommand{\UnitYachtK}{+2.828}
\newcommand{\UnitYachtSZero}{+2.919}
\newcommand{\GemEThreeCleanDiff}{+0.145}
\newcommand{\GemEThreeCleanLo}{+0.004}
\newcommand{\GemEThreeCleanHi}{+0.285}
\newcommand{\GemEThreeCleanP}{0.020}
\newcommand{\GemEThreeCleanPtd}{0.62}
\newcommand{\GemEThreeCleanHarm}{0/8}

\newcommand{\GemCoreSketchEff}{+0.79}

\title{Residual-Space Programming:\\Bringing LLMs into Statistical Model Revision}
\hypersetup{pdftitle={Residual-Space Programming: Bringing LLMs into Statistical Model Revision}}

\hypersetup{pdfauthor={Lingyou Pang, Lei Huang, Jianyu Lin, Tianyu Wang, and Carey E. Priebe}}
\author{%
  Lingyou Pang\textsuperscript{1}\quad Lei Huang\textsuperscript{2,*}\quad
  Jianyu Lin\textsuperscript{1,*}\quad Tianyu Wang\textsuperscript{1,*}\quad
  Carey E. Priebe\textsuperscript{1,\textdagger}\\[1pt]
  {\normalfont\small\textsuperscript{1}Department of Applied Mathematics and Statistics, Johns Hopkins University}\\[-1pt]
  {\normalfont\small\textsuperscript{2}Department of Statistics and Data Science, University of California, Davis}\\[1pt]
  {\normalfont\small\texttt{lpang7@jh.edu}\quad\texttt{lllhuang@ucdavis.edu}\quad\texttt{cep@jhu.edu}}\\
  {\normalfont\small\textsuperscript{*}Equal contribution (co-second authors).\quad
  \textsuperscript{\textdagger}Principal investigator.}
}

\begin{document}

\maketitle

\begin{abstract}
How can a large language model strengthen white-box statistical modeling without acting as a black-box predictor or surrendering formal error control? We introduce \emph{residual-space programming} (\rspw), which keeps every distributional model as an explicit probabilistic expression graph. One reverse-mode sweep returns the score residuals at all nodes. We use them to rank structural edits and locate latent effects before joint refitting. The deterministic search (\rspbase{}) requires no language-model calls. Two blind calls in \rspllm{} enlarge the model class by proposing new features, leaving estimation and testing unchanged. Domain constraints in \krspw{} restrict the same class. We use the node scores to estimate the gain from relaxing a constraint. A graphical test controls familywise error in model selection. To assess which edits contribute to the final fit, \cert{} undoes selected rewrites and refits the reduced models. Over the resulting dictionary, we give simultaneous finite-sample lower bounds on the weight an optimal predictive mixture assigns to models retaining a given structure. For each LLM studied, we identify tasks on which these bounds certify that every optimal mixture must retain LLM-proposed features.
\end{abstract}

\section{Introduction}\label{sec:intro}

How should a large language model, or LLM, be used for white-box statistical modeling? The most direct approach feeds tabular data straight into a language model as an in-context regressor \citep{vacareanu2024words}, a language-interfaced fine-tuned predictor \citep{dinh2022lift}, or a system that writes probabilistic programs \citep{li2024boxlm,duerr2026autostan} or searches over equations \citep{shojaee2025llmsr}. Treating the language model itself as the predictor, however, generally leaves us without an explicit likelihood or a transparent functional form to criticize. Further concerns include memorization \citep{bordt2024elephants} and data-adaptive forking paths \citep{miao2026garden}.

Classical white-box modeling follows Box's cycle of criticism and revision \citep{box1976science} and preserves that transparency. Given a proposed change to a fitted model, a score test can often assess it without fitting the enlarged model. The difficulty is to specify the change. A residual pattern at the output $\eta$ may suggest a missing term but gives little indication of which internal interaction, warp, or random effect to try.

We propose \emph{residual-space programming}, or \rspw. A rewrite at a specified node of the fitted model determines both the direction in which to read the residuals and the alternative model to fit.

Every model stays an explicit probabilistic expression graph. One reverse-mode sweep gives the adjoint $a_{iv}=\partial\ell_i/\partial h_v$ of the log density for row $i$ at every node $v$. We use these derivatives to rank candidate edits before fitting them. After a rewrite and joint refit, the result is again a white-box program, so the same calculation applies at the next step. An LLM can enlarge the set of candidate rewrites without taking part in estimation or testing.

The feature dictionary and the admissible rewrites of \rspbase{} define a class of models. A new feature in \rspllm{} enlarges this class, whereas a domain constraint in \krspw{} restricts it. The accepted rewrites determine which reduced models \cert{} fits for structural inference.

\paragraph{Contributions.}
\begin{itemize}[leftmargin=1.2em,itemsep=1.5pt,topsep=2pt]
  \item \textbf{A white-box LLM interface to internal residual space.} The deterministic compiler \rspbase{} reads the residuals at every node without any LLM calls. We show when an interaction is invisible to an additive residual dictionary at the output and how much of the misfit remains if the original coefficients are held fixed. Through the same interface, \rspllm{} uses two blind LLM calls to translate off-table semantics such as variable names and physical units into closed-form candidate atoms. The compiler scores the first proposals at the \rspbase{} fit by the same criterion used for the original dictionary and returns the scores to the LLM for refinement.
  \item \textbf{Self-auditing domain-knowledge compilation.} Qualitative domain knowledge, expert- or LLM-authored, enters the same white-box calculus in \krspw{} through measurement typing and inequality constraints on the fitted graph. The local calculation that scores a proposed edit also estimates the gain from releasing a constraint, allowing the data to flag contradicted beliefs. A graphical test controls familywise error in choosing among the resulting models.
  \item \textbf{Certified inference with formal LLM attribution.} An edit that improves the fit when it enters may be redundant after further revisions. Because every deterministic or LLM-proposed edit is an explicit, reversible graph step, \cert{} combines structural ablations with finite-sample simplex e-value regions and solver-independent dual bounds. With no additional LLM calls, we can bound the weight that an optimal mixture over the ablation dictionary must assign to models retaining a given structure.
\end{itemize}
In our experiments, \rspbase{} outperforms classical additive and boosting baselines on matched comparisons. Two blind calls add to its log score on named real tables. Black-box gradient boosting and a multi-turn coding agent still lead in raw log score, and hard domain constraints improve physical compliance without automatically raising predictive log score.

\paragraph{Related Work and Scope.}
\rspw{} brings classical score tests \citep{rao1948large} into automated model search \citep{lloyd2014automatic,saad2019bayesian}. LLMs have been used to criticize a fitted model \citep{li2024critical} and to propose corrections from observations with large residuals \citep{rezaei2026maricl}. In \rspw{} each proposed edit determines a score test at a particular node (Table~\ref{tab:rewrites}). Root-only models are a special case (Appendices~\ref{app:v3-ir}--\ref{app:quantile}).

Conformal methods can flag atypical LLM responses \citep{pang2025unsupervised} or control the expected loss of a rule for accepting them \citep{pang2025taming}. In \rspllm{} the LLM proposes features and the uncertainty concerns the fitted model. We ask whether it improves on the anchor and whether an optimal predictive mixture can dispense with the proposed features.

\section{White-Box Residual-Space Programming: Graph, Read, and Write}\label{sec:reads}

\paragraph{The White-Box Expression Graph.}
Observations $(x_i,y_i)$ arrive in independent units, allowing arbitrary within-unit dependence, and are split once by unit into disjoint Development $D$, Gate $G$, and Lockbox $T$ sets. We search and refit on $D$, test on $G$, and evaluate predictive performance on $T$.

A white-box program $P=(\cF,\{\cT_k\}_{k=1}^K,\beta)$ pairs a likelihood family $\cF$ with log-density $\ell(y;\eta)$ over $K$ distribution channels $\eta\in\R^K$ for location, log-scale, and optional shape or dispersion, together with one directed acyclic graph (DAG) $\cT_k$ per channel and parameters $\beta$.

Starting from a canonical anchor $P^{(0)}$, seven operations expand the graph by addition (\texttt{ADD}), multiplication (\texttt{MUL}), smooth warping (\texttt{WARP}), regime splitting (\texttt{SPLIT}), additive log-link sourcing (\texttt{SOURCE}), family lifting (\texttt{LIFT}), or latent-Gaussian placement (\texttt{RE}, covering random effects and penalized splines). Backward pruning (\texttt{PRUNE}) removes terms. Each rewrite returns a graph of the same form. This representation accommodates GLMs, GAMs \citep{wood2017generalized}, GAMLSS \citep{rigby2005generalized}, nonlinear mixed-effects models, and symbolic laws (Table~\ref{tab:rewrites}, Appendix~\ref{app:rewrites}).

\begin{figure}[t]
  \centering
  \includegraphics[width=0.93\textwidth]{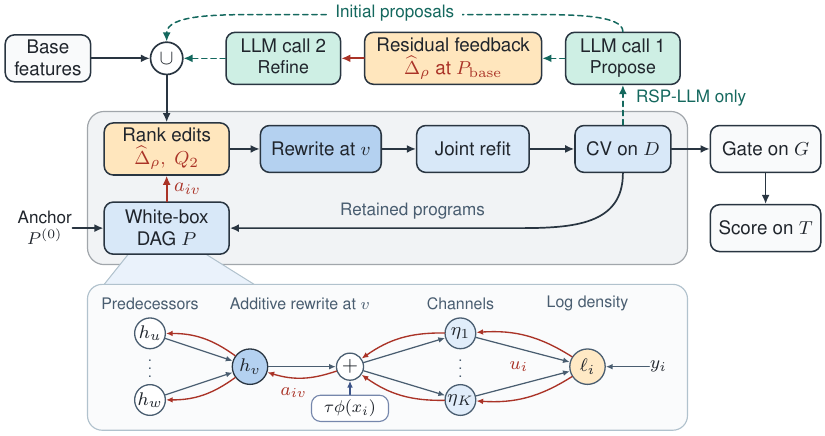}
  \vspace{-0.2em}
  \caption{\textbf{Residual-space programming.} The enlarged DAG shows the reverse sweep (red) for $h_v\leftarrow h_v+\tau\phi$ at $\tau=0$. In \rspllm{} (dashed), the compiler scores the first proposals at the \rspbase{} fit $P_{\mathrm{base}}$ and returns the estimated gains $\widehat{\Delta}_\rho$ to the LLM for refinement. Search restarts at $P^{(0)}$ with the base features and valid proposals from both calls.}
  \label{fig:rspw-search}
  \vspace{-0.55em}
\end{figure}

\begin{samepage}
\paragraph{Reading the Residual Space.}
Write $h_v(x)$ for node $v$'s value on the DAG, $J_v(x)=\partial\eta(x)/\partial h_v\in\R^K$ for its path Jacobian to the channel roots, and $u_i=\nabla_\eta\ell(y_i;\eta(x_i))$ for the outer score residual. One reverse-mode sweep returns every node adjoint $a_{iv}=\partial\ell_i/\partial h_v=J_v(x_i)^\top u_i$ (Lemma~\ref{lem:adjoint}, Appendix~\ref{app:proofs}).\par
\end{samepage}

For a candidate feature $\phi$, consider the additive rewrite $h_v\leftarrow h_v+\tau\phi$. Its score at $\tau=0$ is
\[
  \sum_i \phi(x_i)a_{iv}=\sum_i \bigl[J_v(x_i)\phi(x_i)\bigr]^\top u_i.
\]
Thus a node read uses the same residual $u_i$ as an outer read. The graph supplies the feature $J_v\phi$ that an analyst working at the output would have to specify (Figure~\ref{fig:rspw-search}). Even a univariate $\phi$ may give a high-order interaction at the output.

The loss from restricting the outer dictionary to additive terms can be quantified. In the Gaussian location setting of Theorem~\ref{thm:sep}, let $J_v=c$ and suppose a centered function of a missing covariate enters locally at $v$. Under independent covariates the best additive outer read retains the fraction $(\E c)^2/\E c^2$ of the node read's noncentrality. For constant nonzero $c$ the two reads agree. For $\E c=0$ the additive read has zero noncentrality.

Some of the change in $\eta$ may already be obtained by varying the fitted parameters. For a smooth expansion rewrite $\rho$ with tangent $t_\rho=\partial_\tau\eta^\rho|_0$, we therefore retain the component $\tilde t_\rho=t_\rho-\Pi_\cT t_\rho$ orthogonal to the model tangent space $\cT=\{x\mapsto\partial_\beta\eta(x)d\}$ under $W(x)=\E[-\nabla^2_\eta\ell\mid x]$. For $n$ rows write $S_\rho=n^{-1/2}\sum_i\tilde t_\rho(x_i)^\top u_i$. Let $\hat I_\rho$ estimate the information per row and $\hat J_\rho$ the variance of $S_\rho$ clustered by unit. With $\LM_\rho=S_\rho^\top \hat I_\rho^{-1} S_\rho$, the order-1 read is
\begin{subequations}
\begin{equation}
\widehat{\Delta}_\rho = \frac{\LM_\rho - 2\operatorname{tr}(\hat I_\rho^{-1}\hat J_\rho)}{2n}. \label{eq:read}
\end{equation}
It estimates the \emph{expected net out-of-sample log-score gain in nats per row} from inserting and refitting $\rho$, with a complexity correction using unit scores under clustering (Proposition~\ref{prop:gain}, Appendix~\ref{app:proofs}).

\begin{samepage}
For a latent-Gaussian rewrite \texttt{RE}$(v,g,K)$, add $(Zb)_i$ at node $v$ with grouping or spline design $Z$ for variable $g$ and $b\sim\mathcal{N}(0,\tau K)$, where $K$ here denotes the covariance kernel. The term linear in $b$ vanishes on integration. Let $a_v=(a_{iv})_i$ and $\ddot\ell_{iv}=\partial^2\ell_i/\partial h_v^2$. The second-order terms give
\begin{equation}
Q_2(v,g,K) = \frac{1}{2}\Bigl[a_v^\top Z K Z^\top a_v + \operatorname{tr}\!\bigl(K Z^\top\operatorname{diag}(\ddot\ell_v)Z\bigr)\Bigr], \label{eq:read2}
\end{equation}
\end{samepage}
\end{subequations}
the \emph{local marginal log-likelihood derivative at $\tau=0^+$}. It ranks possible placements of a random effect or penalized spline before fitting any mixed model (Proposition~\ref{prop:order2}, Appendix~\ref{app:proofs}).

\paragraph{Writing to the Graph.}
At the selected node we apply the rewrite to the expression itself. This preserves parameter sharing. For instance, a product of $q$ factors with $m$ basis functions each has $q(m-1)+1$ free parameters, whereas its linear span has dimension $m^q$ (Proposition~\ref{prop:share}).

We refit all parameters jointly. In the least-squares setting of Proposition~\ref{prop:tax}, adding even the exact missing feature to a frozen fit leaves a fraction $r^2$ of the misfit intact, where $r^2$ is the fraction of the feature's squared norm projected onto the original model space.

The reads are local. To decide whether to retain an edit, we compare the out-of-fold log scores of the parent and the refitted model on $D$ (Figure~\ref{fig:rspw-search}). Both the residuals and the path Jacobians may change, so we recompute the reads on the new graph.

\section{Algorithms: Search, Constraints, and Certification}\label{sec:theory}

Because \texttt{ADD}, \texttt{MUL}, \texttt{WARP}, and \texttt{SOURCE} accept closed-form features $\phi(x)$, an LLM can enlarge the basis without predicting outcomes or generating code. We compare the same search with and without this extension. Appendix~\ref{app:proofs} gives the proofs and Section~\ref{app:audit} reviews their assumptions.

\subsection{Basic Algorithms: \rspbase{} and \rspllm{}}\label{sec:buys}

\paragraph{Deterministic White-Box Search (\rspbase{}).}
Starting from the canonical anchor $P^{(0)}$ on $D$, \rspbase{} runs a bounded beam search over typed graph edits (Figure~\ref{fig:rspw-search}, Algorithm~\ref{alg:rspw}, Appendix~\ref{app:compiler}). At each depth the compiler calibrates order-1 candidates with a unit-level multiplier bootstrap and shortlists the leading expansions and latent placements. Each shortlisted model is refitted jointly from a nested warm start, including its variance components. A move is retained if its gain over the parent in unit-blocked five-fold cross-validation exceeds half a standard error of the paired difference. The best qualifying programs advance to the next depth (beam width three). After search halts, the parsimonious finalist $P_{\mathrm{base}}$ is refitted on all of $D$.

\paragraph{Two-Call Semantic Feature Extension (\rspllm{}).}
In \rspllm{} the compiler uses the first fit $P_{\mathrm{base}}$ to prepare a $D$-only summary of variable names, standardized statistics, and residual diagnostics. A frozen blind LLM proposes up to eight closed-form candidate features in Call~1. The compiler scores those proposals at $P_{\mathrm{base}}$ via $\widehat{\Delta}_\rho$ and feeds the scores back to Call~2 for up to eight refined features. All valid features from both calls join the basis alphabet. Search restarts from $P^{(0)}$, so a new feature can also displace a term chosen in the first search.

In either procedure, only the final comparison with $P^{(0)}$ uses Gate~$G$. If the finalist fails this single test, we retain $P^{(0)}$. We score the selected model on Lockbox~$T$ (Figure~\ref{fig:rspw-search}, Appendix~\ref{app:gate-v3}).

\subsection{Domain-Knowledge Compilation: \krspw}\label{sec:krsp}

\paragraph{Turning Off-Table Context into Constraints.}
A proposed feature enlarges the set of models under consideration. A domain constraint restricts it \citep{silvapulle2005constrained}. An LLM or domain expert records documentation, units, and qualitative domain laws in a structured ledger hashed before $G$ and $T$ are touched. \krspw{} translates this ledger into two forms of white-box structure: measurement-scale typing \citep{stevens1946theory}, which blocks dimensionally invalid edits \citep{buckingham1914physically} and preserves scale invariance at the anchor (Proposition~\ref{prop:typed}, Appendix~\ref{app:proofs}), and qualitative modeling constraints such as monotonicity, convexity, bounds, censoring, or zero-inflation (Table~\ref{tab:typing}, Appendix~\ref{app:typing}).

\paragraph{Merging Constraints into Read and Write.}
Functional constraints are fitted through an augmented Lagrangian (ALM) \citep{rockafellar1973dual} whose multipliers measure the local cost of tightening each active bound (Algorithm~\ref{alg:krspw}, Proposition~\ref{prop:kkt}). With the active constraints held at equality, we evaluate expansions along the constrained face. Releasing an active assertion can admit additional directions. The corresponding score estimates the gain from relaxing the assertion. These diagnostics (K-reads) allow the compiler to narrow the scope of a contradicted assertion or deactivate it without reversing its sign (Theorem~\ref{thm:face}, Appendix~\ref{app:proofs}).

\begin{samepage}
On $G$ we compare the constrained and unconstrained finalists ($S_K,S_0$) with their respective anchors ($M_{0,K},M_0$) and test the constrained anchor for noninferiority to $M_0$ with margin $m$. The earlier two-step rule adapted the fixed-sequence allocation of \citet{wiens2003fixed}. For these three tests we use a graphical $\alpha$-recycling gate \citep{bretz2009graphical}. Given valid local tests conditional on $D$, it controls familywise error at level $\alpha$ under arbitrary dependence (Theorem~\ref{thm:fwer}, Appendix~\ref{app:proofs}).\par
\end{samepage}

\subsection{Structural Certification: \cert}\label{sec:certify}

\paragraph{Reversible Derivations and Ablations.}
The search compares an edited model with its parent. An edit that improved the fit at one step may be redundant by the last. To assess its contribution to the finished model, \cert{} replays the derivation from the canonical anchor and records which later steps depend on the edit (Algorithm~\ref{alg:certify}, Appendix~\ref{app:w8}). We undo a single non-\texttt{PRUNE} step, a rewrite class, or the entire group of LLM features along with its dependents and refit on $D$. These ablations and the original fits, including the anchor, form a dictionary $\cF_D$ of predictive distributions (Table~\ref{tab:w8}, Lemma~\ref{lem:undo}). No further LLM calls are needed.

\paragraph{Finite-Sample E-Value Regions and Gate Coherence.}
Consider the mixture over $\cF_D$ that maximizes expected log score. On Gate~$G$, \cert{} uses the likelihood-ratio inequality for reverse information projection \citep{grunwald2024safe} to construct a finite-sample confidence region $C_\beta$ for its weights. For any group $J$ of dictionary members, let $L_J=\min_{w\in C_\beta}\sum_{j\in J}w_j$. If $L_J>0$, no mixture in the region can dispense with the entire group. Two substitutes may therefore be certified jointly even when neither is certified separately.

Suppose the units in $G$ are i.i.d.\ and independent of $D$, and the optimal expected log score is finite. Conditional on $D$, the region then has coverage at least $1-\beta$. The bounds hold simultaneously for all $J$ under arbitrary misspecification and within-unit dependence (Theorem~\ref{thm:region}). Convexity gives solver-independent lower bounds on $L_J$ (Proposition~\ref{prop:dual}). The same gate sample also gives finite-sample prefix tolerance limits (Proposition~\ref{prop:wilks}) and an e-value commit rule that excludes the anchor precisely when its vertex lies outside $C_\beta$ (Proposition~\ref{prop:coherence}).

\section{Empirical Evaluation}\label{sec:experiments}

\paragraph{Protocol and Calibrations.}
On a single $D/G/T$ split per task, we report log-score gain over the anchor on $T$ in unit-averaged \emph{nats per row}, normalized by the oracle on synthetic units $S$. We score both the finalist (ungated) and the model selected on $G$ (deployed). Primary LLM arms use frozen \texttt{gpt-6.2-astra} at high effort with zero tool access. An isolated audit (Appendix~\ref{app:gem-supp}) replicates core claims on \SuppModel{} (\SuppGemCalls{} calls, \SuppGemLeaks{} leaks), adds modern gradient-boosted baselines, and re-evaluates all real tables under $100\%$ cluster-unit splits. The calibrations reproduced the attenuation in Theorem~\ref{thm:sep} (Appendix~\ref{app:b1-stage0}, Table~\ref{tab:b1-s02}) and gave empirical FWER \CalSevenAdvGraph{} for the graphical gate vs.\ \CalSevenAdvVThree{} for the earlier two-step gate (Appendix~\ref{app:calibration}, Table~\ref{tab:calib}). Block~1 uses fixed-sequence tests H1--H5 (one-sided $\alpha=0.05$, $90\%$ CIs), and Blocks~2--4 use Holm-corrected primaries P1--P3 ($\alpha=0.05$, $95\%$ CIs).

\subsection{Search and Two-Call Semantic Extension: \rspbase{} and \rspllm{} (Block~1)}\label{sec:b1}

\begin{figure}[t]
  \centering
  \includegraphics[width=0.93\textwidth]{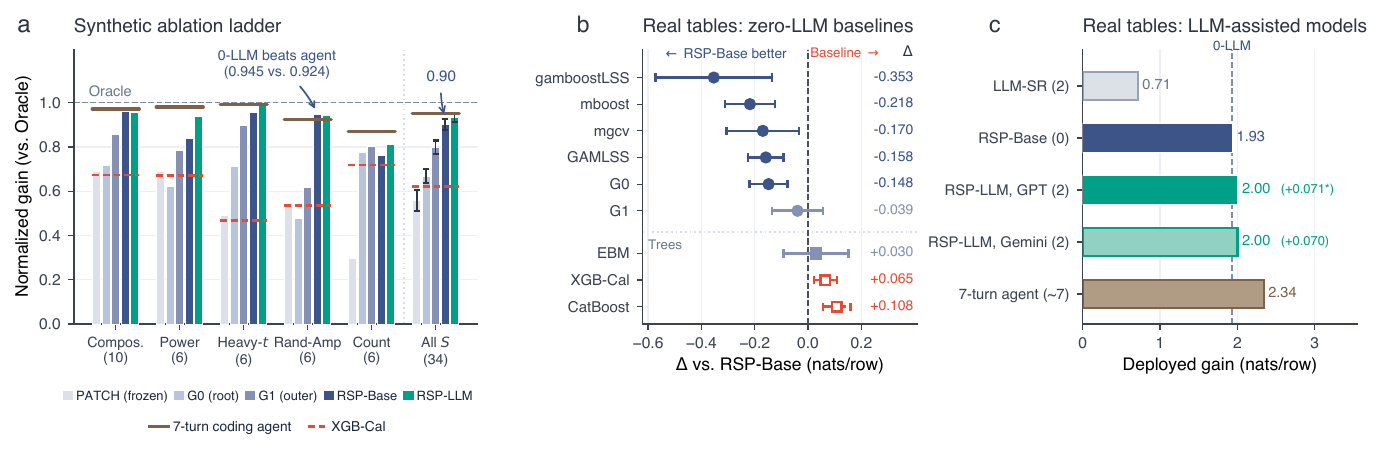}
  \vspace{-0.55em}
  \caption{\textbf{Block~1 predictive performance.} \textbf{(a)}~Oracle-normalized gain by family ($\pm1$\,SE on all \NUnitsS{} synthetic units). \textbf{(b)}~Paired differences in deployed log score against \rspbase{} on \NReal{} real tables ($90\%$ CIs). Open markers denote the gated audit. \texttt{PATCH} lies off scale at $-0.946$. \textbf{(c)}~Deployed gains on the same tables, with calls per task in parentheses. The asterisk refers to the ungated H3 comparison ($p=\HThreeP$).}
  \label{fig:b1}
  \vspace{-0.45em}
\end{figure}

\begin{table}[t]
\centering
\caption{\textbf{Block~1.} Synthetic gains use complete worlds (32 for \texttt{mgcv}, 33 for \texttt{GAMLSS} and \texttt{gamboostLSS}, 34 otherwise). Real-table differences pair deployed gains on converged fits. \rspbase{} and \rspllm{} each made $0/4$ null commits. $^*$Same splits, separate audit (Table~\ref{tab:gem-b1-unit}, Appendix~\ref{app:gem-supp}).}\label{tab:main-b1}
\vspace{0.1em}
{\footnotesize
\setlength{\tabcolsep}{6.0pt}
\renewcommand{\arraystretch}{0.88}
\begin{tabular}{@{}lcccc@{}}
\toprule
 & \multicolumn{1}{c}{Synthetic ($n\le 34$)} & \multicolumn{3}{c}{Real Tables ($n=23$, deployed nats/row)} \\
\cmidrule(lr){2-2}\cmidrule(l){3-5}
Method & Oracle Gain $\uparrow$ & Conv.\ $\uparrow$ & Log-Score Gain $\uparrow$ & Paired $\Delta$ vs.\ \rspbase{} [90\% CI] $\uparrow$ \\
\midrule
\multicolumn{5}{@{}l}{\textit{Structural ablations (0 LLM)}} \\
\texttt{PATCH} & \MeanPATCHS & 23/23 & \MeanPATCHRDep & $-0.946$ [$-1.907, +0.015$] \\
\texttt{G0} & \MeanGZeroS & 23/23 & \MeanGZeroRDep & $-0.148$ [$-0.220, -0.076$] \\
\texttt{G1} & \MeanGOneS & 23/23 & \MeanGOneRDep & $-0.039$ [$-0.135, +0.056$] \\
\textbf{\rspbase{} (ours)} & \textbf{\MeanGTwoS} & \textbf{23/23} & \textbf{\MeanGTwoRDep} & \textbf{--- (baseline)} \\
\midrule
\multicolumn{5}{@{}l}{\textit{White-box semantic extension (ours, 2 calls/task)}} \\
\textbf{\rspllm{} (GPT)} & \textbf{\MeanLS} & \textbf{23/23} & \textbf{\MeanLRDep} & \textbf{\ExtraLminusmainRdeployed{} [\ExtraLminusmainRdeployedLo, \ExtraLminusmainRdeployedHi]} \\
\textbf{\rspllm{} (Gemini)$^*$} & -- & \textbf{23/23} & \textbf{\GemBOneDep} & \textbf{\ensuremath{+}0.070 [\ensuremath{-}0.016, \ensuremath{+}0.156]} \\
\midrule
\multicolumn{5}{@{}l}{\textit{Classical statistical \& symbolic baselines}} \\
\texttt{mgcv} & \MeanMgcvS & 15/23 & -- & $-0.170$ [$-0.305, -0.034$] \\
\texttt{GAMLSS} & \MeanGamlssS & 22/23 & -- & $-0.158$ [$-0.225, -0.091$] \\
\texttt{mboost} & \MeanMboostS & 23/23 & \MeanMboostRDep & $-0.218$ [$-0.312, -0.124$] \\
\texttt{gamboostLSS} & \MeanGamboostLSSS & 19/23 & -- & $-0.353$ [$-0.571, -0.135$] \\
\texttt{LLM-SR} (2) & \MeanLLMSRS & 23/23 & \MeanLLMSRRDep & $-1.217$ [$-2.965, +0.531$] \\
\midrule
\multicolumn{5}{@{}l}{\textit{Tree-based \& coding benchmarks (no white-box certificates)}} \\
\texttt{EBM} & \MeanEBMS & 23/23 & \MeanEBMRDep & $+0.030$ [$-0.091, +0.152$] \\
\texttt{XGB-Cal}$^*$ & \MeanXGBCalS & 23/23 & \SuppXGBFrzDep & $+0.065$ [$+0.022, +0.108$] \\
\texttt{CatBoost-Cal}$^*$ & -- & 23/23 & \SuppCBFrzDep & $+0.108$ [$+0.056, +0.159$] \\
\texttt{7-turn agent} ($\sim$7) & \MeanAgentS & 23/23 & \MeanAgentRDep & $+0.409$ [$+0.253, +0.564$] \\
\bottomrule
\end{tabular}}
\vspace{-0.45em}
\end{table}

Block~1 measures the gain from reading at interior nodes and the further gain from two LLM calls (Figure~\ref{fig:b1}, Table~\ref{tab:main-b1}). The suite spans \NUnitsS{} anonymous synthetic units ($10$ compositional worlds and $24$ Feynman-law instances across four response families), $8$ control tasks, and \NReal{} named real tables ($7$ post-May~2026).

On the synthetic suite, adding outer products to root-only reads raises mean oracle recovery from $66.7\%$ (\texttt{G0}) to $79.8\%$ (\texttt{G1}, H1). Reading directly at interior graph nodes raises it to $90.0\%$ (\rspbase{}, H2), ahead of the seven-turn coding agent on random-amplitude worlds (Figure~\ref{fig:b1}a). The gain over \texttt{G1} is largest on compositional and random-amplitude models and reverses slightly on the count models (Appendices~\ref{app:b1tables}, \ref{app:derivations}).

\begin{samepage}
On anonymous synthetic data \rspllm{} and \rspbase{} were equivalent within the prespecified margin of $\pm0.05$ nats. On named real tables, the two blind calls added $\HThreeMean$ nats before gating (H3, $90\%$ CI $[\HThreeLo,\HThreeHi]$, $p=\HThreeP$) and $\ExtraLminusmainRdeployed$ nats after gating (Table~\ref{tab:main-b1}). The mean ungated difference was $\DescLDiffRAtom$ on the \DescLDiffRAtomN{} tables where an LLM feature entered the final model and $\DescLDiffRNoAtom$ on the other \DescLDiffRNoAtomN{} (Appendix~\ref{app:b1-stage0}).\par
\end{samepage}

The sequence stopped at H4. On seven matched splits \rspbase{} did not establish noninferiority to the Depth-0 three-layer controller. Both cooling-load splits favored discrete archetype groupings outside the deterministic alphabet (Table~\ref{tab:b1t4}). The comparison with a frozen-anchor patch (H5) therefore remains descriptive (Appendix~\ref{app:b1tables}).

\rspbase{} converged on all \NReal{} tables and beat each classical baseline on matched pairs (Figure~\ref{fig:b1}b).

Two-call \rspllm{} beats matched-budget \texttt{LLM-SR} by a wide margin (Figure~\ref{fig:b1}c). GPT and Gemini give nearly identical mean deployed gains ($\MeanLRDep$ and $\GemBOneDep$), though Gemini's paired interval against \rspbase{} includes zero. Both edge gated \texttt{XGB-Cal}, leaving a modest lead to \texttt{CatBoost-Cal} and a larger lead to the seven-turn coding agent (Appendices~\ref{app:b1tables}, \ref{app:gem-supp}, \ref{app:lplus-necessity}).

\begin{samepage}
Under full cluster-unit splits, \rspbase{} widens its margin over \texttt{G1} and overtakes \texttt{EBM}. The deployed gain of \rspllm{} with Gemini over \rspbase{} is then $\GemHThreeUnitDep$ nats ($p=\GemHThreeUnitDepP$, Table~\ref{tab:gem-b1-unit}, Appendix~\ref{app:gem-supp}).\par
\end{samepage}

\subsection{Domain-Knowledge Compilation and Typed Invariance: \krspw{} (Block~2 \& E6)}\label{sec:b2}

\begin{figure}[t]
  \centering
  \includegraphics[width=0.93\textwidth]{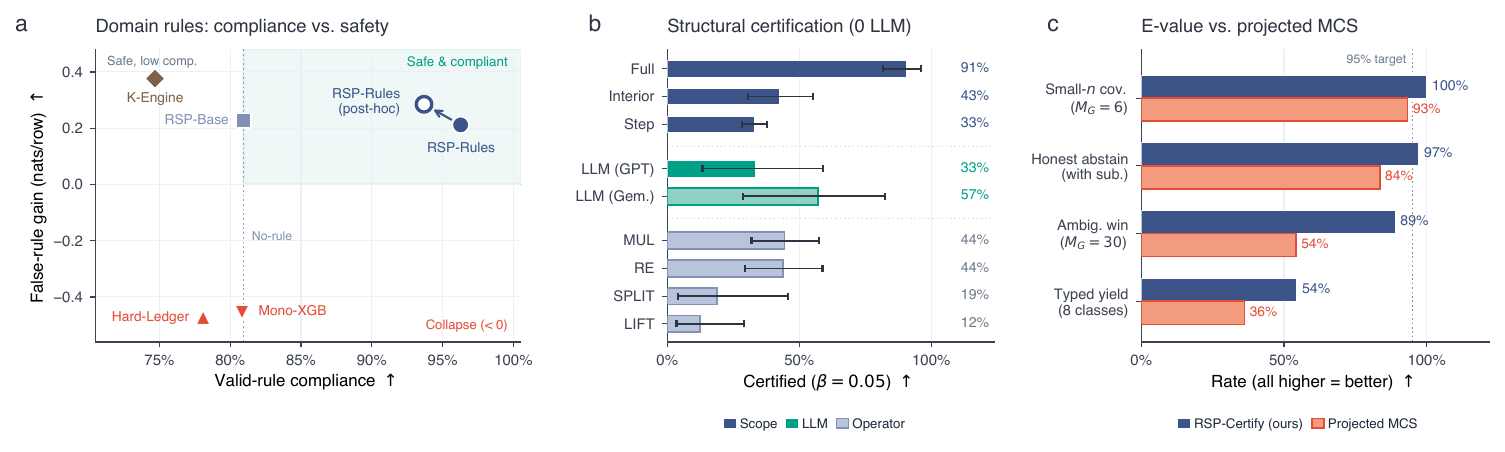}
  \vspace{-0.55em}
  \caption{\textbf{Domain constraints and structural inference.} \textbf{(a)}~Compliance under valid rules and log-score gain under false rules in $16$ fictional worlds (Block~2). \textbf{(b)}~Certification rates by group (Block~3, $\beta=0.05$, $95\%$ Clopper--Pearson CIs). \textbf{(c)}~Comparison with projected model confidence sets (MCS) \citep{hansen2011model} under substitution and ambiguity (Appendix~\ref{app:v3-certify}).}
  \label{fig:b23}
  \vspace{-0.45em}
\end{figure}

\begin{table}[t]
\centering
\caption{\textbf{Block~2.} Deployed gains (nats/row) in 16 worlds, 48 tasks per regime. For both \krspw{} rows, compliance was unrecorded on the 12 tasks that reverted to $M_0$ (also in Figure~\ref{fig:b23}a). Harm denotes a loss $>m$ relative to \rspbase{}. Neither P1 nor P2 was confirmed. $^*$Post hoc, $S_0\succ M_{0,K}$ vs.\ \rspbase{} on \texttt{WRONG} (one-sided $p=0.047$, Tables~\ref{tab:b2}--\ref{tab:b2real}, \ref{tab:s0-b2-gate}).}\label{tab:main-guarantees}
\vspace{0.1em}
{\footnotesize
\renewcommand{\arraystretch}{0.88}
\setlength{\tabcolsep}{0pt}
\begin{tabular*}{\textwidth}{@{\extracolsep{\fill}}lccccc@{}}
\toprule
 & \multicolumn{2}{c}{Valid Rules (\texttt{TRUE})} & \multicolumn{3}{c}{Corrupted Rules (\texttt{WRONG})} \\
\cmidrule(lr){2-3}\cmidrule(l){4-6}
Method & Log-Score $\uparrow$ & Compliance $\uparrow$ & Log-Score $\uparrow$ & $<$ Anchor $\downarrow$ & Harm vs.\ \rspbase{} $\downarrow$ \\
\midrule
\rspbase{} & \BTwoTrueDepS & $80.9\%$ & \BTwoWrongDepS & \BTwoWrongSBelow & --- \\
\textbf{\krspw{} (prereg.)} & \BTwoTrueDepK & \textbf{96.3\%} & \BTwoWrongDepK & \BTwoWrongHarmAnchor & \BTwoWrongHarmS \\
\textbf{\krspw{} (post-hoc)} & $+0.269$ & \FixOneTrueCompNew & $+0.285^*$ & \textbf{\FixOneWrongAncNew} & \textbf{\FixOneWrongHarmNew} \\
\texttt{K-Engine} (soft) & $+0.395$ & $74.7\%$ & $+0.376$ & \BTwoWrongVKBelow & $10/48$ \\
\texttt{Hard-Ledger} & $+0.415$ & $78.1\%$ & $-0.473$ & $44/48$ & $45/48$ \\
\texttt{Mono-XGB} & $+0.122$ & $80.8\%$ & $-0.455$ & $41/48$ & $46/48$ \\
\bottomrule
\end{tabular*}}
\vspace{-0.45em}
\end{table}

Block~2 compares \krspw{} with unconstrained \rspbase{}, two hard-constraint baselines and the soft-penalized Depth-0 \texttt{K-Engine}. We use $16$ fictional worlds under four ledger regimes (\texttt{TRUE}, \texttt{PARTIAL}, \texttt{WRONG}, \texttt{DISTRACT}), $16$ real documentation (\texttt{DOC}) splits and $4$ reversed-ledger real splits (Appendix~\ref{app:b234tables}).

Figure~\ref{fig:b23}a and Table~\ref{tab:main-guarantees} separate physical compliance from in-support likelihood. Neither preregistered predictive primary cleared Holm correction (P1 on \texttt{TRUE}, P2 on \texttt{WRONG}, Appendix~\ref{app:b234tables}). Under \texttt{TRUE} ledgers, compliance averaged $96.3\%$ for \krspw{} on 36 tasks and $80.9\%$ for \rspbase{} on all 48. In log score, \krspw{} trails the soft-penalized \texttt{K-Engine} (Appendix~\ref{app:v3-kengine}). Under \texttt{WRONG} ledgers, \BTwoWrongContra{} K-reads flag contradictions across \BTwoWrongTasksContra{} tasks. Mean log-score gain remains positive for \krspw{} and turns negative for both \texttt{Hard-Ledger} and \texttt{Mono-XGB}.

Detecting a false rule did not always prevent harm. In all \BTwoWrongHarmS{} cases of harm the deployment rule gave the constrained anchor $M_{0,K}$ precedence over the unconstrained finalist $S_0$. Prioritizing $S_0$ when both were eligible reduced the count to \FixOneWrongHarmNew{} in a post-hoc comparison with identical fits and rejection set (Theorem~\ref{thm:fwer}, Table~\ref{tab:s0-b2-gate}). Under \texttt{TRUE} ledgers, compliance fell to \FixOneTrueCompNew.

The reversed-ledger failure on Yacht disappears under hull-cluster splits (Appendix~\ref{app:gem-supp}).

Under rescaling and permutation (\texttt{E6}), \EsixCheckTyped{} typed pairs and \EsixCheckUntyped{} untyped pairs pass the anchor check of Proposition~\ref{prop:typed}. Tolerance-stopped refits can still yield different final models (Table~\ref{tab:b4e6}).

\subsection{Finite-Sample Structural Inference and LLM Attribution: \cert{} (Block~3)}\label{sec:b3}

\begin{samepage}
Across all \BThreeN{} Block~1 \rspbase{} finalists, exact undo succeeded on every non-\texttt{PRUNE} step (\BThreeBuilt/\BThreeSteps). The confidence region excluded the canonical anchor on \BThreeAllCert{} tasks, with zero exclusions on the four exact nulls. Only \BThreeStepCert{} individual steps ($32.9\%$) were certified, consistent with adjacent edits substituting for one another (Figure~\ref{fig:b23}b). Every certified Block~1 lower bound held for the lockbox-optimal mixture weight (\BThreeTCons, and \UnitCertAllTCons{} on real tables under full cluster-unit splits, Appendix~\ref{app:gem-supp}). The sole Block~2 miss occurred on off-support, row-split Yacht.\par
\end{samepage}

For LLM attribution, we include both the intact \rspllm{} model and its refit after deleting all LLM features and their dependent edits. On the real tables where LLM features entered the fit, the lower bound on the weight of the intact model was positive in \BThreeLLMCert{} cases with \texttt{gpt-6.2-astra} and \GemJLLMCert{} with \SuppModel{} (Table~\ref{tab:b3tasks}).

On the same Gate split, the finite-sample e-gate tracked the asymptotic $t$-gate (\BThreeEgateAgree{} agreement; Proposition~\ref{prop:coherence}) and Wilks prefix tolerance intervals remained non-vacuous on \BThreeMechTwoFeasible{} tasks ($88.5\%$ lockbox coverage; Proposition~\ref{prop:wilks}; Appendix Figure~\ref{fig:app-v35-b3}, Table~\ref{tab:b3tasks}). Against an asymptotic projected Model Confidence Set across $2{,}016$ clustered substitutability worlds and the eligible fits from $52$ tasks (Figure~\ref{fig:b23}c, Appendix~\ref{app:v3-certify}), our convex e-region meets the nominal coverage target where MCS falls short, abstains reliably when substitutes exist, preserves group ambiguity, and raises typed certification yield.

\subsection{Stress-Testing the LLM Interface (Block~4 and Boundary Studies)}\label{sec:b4}

A certificate is conditional on the models found during search. To assess how the information supplied to the LLM affects that search, we vary the column names in Block~4 and the call budget and residual information in a separate study (Appendices~\ref{app:tables} and~\ref{app:lplus}).

\paragraph{Adversarial names.}
Across four out-of-battery worlds, \rspllm{} stayed ahead of \rspbase{} on average under anonymous, consistent, scrambled, and counterfactual names (\EthreeCounterfactualLminusG{} nats on counterfactual, confirming P3 at Holm $p=\PrimThreeHolm$, zero leaks, Table~\ref{tab:b4e3}). Replacing decoy markers with realistic false domain names on \SuppModel{} drew $62\%$ of proposals toward wrong columns. Such features entered two of eight fits, with harm exceeding $0.005$ nats on \GemEThreeCleanHarm{} tasks (\GemEThreeCleanDiff{} nats on average vs.\ \rspbase{}, noninferiority $p=\GemEThreeCleanP$, Table~\ref{tab:gem-e3}).

\paragraph{Call budget.}
On $20$ fresh real tables, expanding \rspllm{} into a four-round \rspllm{}+ loop with sketches, differentiable atoms, and macros failed to improve on frozen two-call \rspllm{} ($p=0.532$, Table~\ref{tab:lplus-hyp}). The mean gain peaked at $r_2$ for GPT and at $r_0$ on the twelve tables rerun with \SuppModel{} (Figure~\ref{fig:app-v35-lplus}a, Tables~\ref{tab:lplus-curve} and~\ref{tab:gem-lplus-1a}). In the matched comparison with adaptive staging, the difference at $r_2$ was $+0.0161$ nats ($90\%$ CI $[-0.0035,0.0358]$).

\paragraph{Residual information.}
On three anonymous designs with continuous parameters off the search grid (\texttt{K2m}, \texttt{K2o}, \texttt{K2p}), the information returned to the LLM made a much larger difference. Both zero-LLM search and blind LLMs scored zero. Given a sketch of the residuals at interior nodes, the LLMs recovered $93\%$--$97\%$ of oracle gain across the two model families (Appendices~\ref{app:lplus-necessity}--\ref{app:lplus-gemini}, Tables~\ref{tab:lplus-barrier}, \ref{tab:gem-lplus-1b}). Archived off-support probes and the Depth-0 practitioner toolbox appear in Appendices~\ref{app:lplus-offsupport} and~\ref{app:v3-ir}--\ref{app:quantile}.

\clearpage
\section{Discussion, Practical Scope, and Limitations}\label{sec:discussion}

A score test ordinarily starts with an alternative specified by the statistician. In \rspw{} each admissible rewrite supplies such an alternative. The fitted graph determines the corresponding residual direction, and the sequence of accepted rewrites determines which reduced models to fit for structural inference.

Keeping the LLM outside prediction and inside this residual-space interface separates structural discovery from semantic proposal (Table~\ref{tab:selection}). The relevant comparison is with the same search over the original basis. On named real tables, the two calls improved the mean score over this baseline. Additional calls brought little gain. On the off-grid designs, what mattered was the residual information returned to the LLM.

\begin{table}[!ht]
\centering
\caption{\textbf{Modes of residual space programming.} See Sections~\ref{sec:buys}--\ref{sec:certify} for graph edits and inference, Appendices~\ref{app:v3-ir}--\ref{app:quantile} for root edits and Proposition~\ref{prop:tax} for frozen anchors.}\label{tab:selection}
\vspace{0.1em}
{\footnotesize
\renewcommand{\arraystretch}{0.90}
\setlength{\tabcolsep}{0pt}
\begin{tabular*}{\textwidth}{@{\extracolsep{\fill}}lllll@{}}
\toprule
Mode & LLM & Target Setting & Role & Main Trade-Off \\
\midrule
\textbf{\rspbase{}} & None & Compositional structure & Interior node search & Lower real-table gain than boosted trees \\
\textbf{\rspllm{}} & Two calls & Domain-named tables & Feature proposals & Lower gain than the coding agent \\
\textbf{\krspw} & Optional & Physical domain rules & Constraint diagnostics & Compliance can reduce gain \\
\textbf{\cert} & None & Post-selection inference & Finite-sample confidence & Local step substitutability \\
\textbf{Depth-0} & Optional & Root \& quantile models & Root diagnostics & Root edits only \\
\bottomrule
\end{tabular*}}
\vspace{-0.45em}
\end{table}

Attribution also depends on the alternatives available. A positive lower bound for the LLM-assisted model is relative to the alternatives in the ablation dictionary. Another search might have generated a substitute. Even within a fixed dictionary, the data may warrant retaining a group of terms while leaving the choice among its members unresolved.

\paragraph{Limitations and Future Work.}
On well-identified support, hard constraints (\krspw) improved physical compliance without a confirmed gain in either primary predictive comparison. On the real tables, black-box \texttt{CatBoost-Cal} and multi-turn coding agents keep a raw-score edge without providing formal certificates.

In-support gates do not guarantee out-of-range extrapolation (row-split Yacht prior to hull-cluster splits; off-support probes archived in Appendix~\ref{app:lplus-offsupport}). Score reads and constrained-face expansions (Proposition~\ref{prop:gain}, Theorem~\ref{thm:face}) are local approximations, ALM reaches local KKT points on finite probe grids, and tolerance-stopped refits allow whole-run drift despite exact anchor invariance (\EsixCheckTyped{} typed vs.\ \EsixCheckUntyped{} untyped). Of the two commit rules, only the e-gate gives a finite-sample guarantee.

The post-hoc $S_0\!\succ\!M_{0,K}$ gate ordering, clean counterfactual naming, full cluster-unit and rank reconciliation across $11$ legacy tables, budget tolerances, and \texttt{gpt-6.2-astra}-only coverage of Block~2 ledgers and the seven-turn agent are documented in Appendices~\ref{app:deviations}, \ref{app:gem-supp}, and~\ref{app:lplus}.

Our quantile and time-series procedures currently operate at the root only (Appendix~\ref{app:quantile}). Extending these reads to internal nodes would allow a change in a conditional quantile to be traced to a particular subexpression. For dependent data, such an extension would also require a corresponding analysis of the gate.

\label{endofmain}

\clearpage
\bibliographystyle{plainnat}
\bibliography{references}

\clearpage
\appendix
\numberwithin{theorem}{section}
\emergencystretch=2.2em
\pdfbookmark[1]{Appendix contents}{appendix.contents}
\section*{Appendices}
In Appendices~\ref{app:proofs}--\ref{app:lplus} an edit may enter at an interior node. Appendices~\ref{app:v3-ir}--\ref{app:quantile} study edits at a channel root, where the path derivative is one. The two studies use separate splits except where a matched comparison is specified.

\newcommand{\appentry}[3]{%
  \par\addvspace{.67em}\noindent
  \makebox[1.7em][l]{\textbf{\ref{#1}}}\textbf{#2}\nobreak\hfill\pageref{#1}\par\nobreak
  {\leftskip=1.7em\relax\noindent #3\par}}
\newcommand{\appgroup}[1]{\par\addvspace{.8em}\noindent\emph{#1}\par\nobreak
  \vspace{.28em}\hrule height .45pt\relax}

\appgroup{Residual-space programming at arbitrary nodes}
\appentry{app:proofs}{Theory and proofs}{%
Lemma~\ref{lem:adjoint} through Proposition~\ref{prop:coherence} cover residual directions, refitting, constraints and inference. Sections~\ref{app:audit} and~\ref{app:gate-v3} give the assumptions, the three-clause gate and the bound for pooling on $D$.}
\appentry{app:methods}{Search, constraints and certification}{%
Algorithms~\ref{alg:rspw}--\ref{alg:certify} specify the search with and without proposed features, the constrained fit and structural deletion. Tables~\ref{tab:rewrites}--\ref{tab:w8} give the operators, measurement types and inverse operations. Sections~\ref{app:certify}--\ref{app:llm} describe the certificates and model calls.}
\appentry{app:protocol}{Experimental design and calibration}{%
Controls for Block~1 and nine calibration checks for Blocks~2--4. Tables~\ref{tab:calib}--\ref{tab:unified-compute} give the checks, protocol changes and computing costs.}
\appentry{app:tables}{Results for Blocks~1--4}{%
Results by family and split cover count models, H4, two coding baselines, certification and sensitivity to column names. Tables~\ref{tab:gem-b1-unit}--\ref{tab:gem-e3} report the replication and the checks on clustering. Listing~\ref{lst:rspw-derivations} traces four fitted programs.}
\appentry{app:lplus}{Call budgets and residual information}{%
The $88$-task study and its replication vary the number of calls and the information returned to the proposer. The last two studies concern extrapolation and prediction with hidden outcomes (Tables~\ref{tab:idrsp-stageA}--\ref{tab:rspho-summary}).}

\appgroup{Root-level programs and related experiments}
\appentry{app:v3-ir}{Depth-zero search and domain knowledge}{%
Algorithm~\ref{alg:v3-controllers} gives the two controllers. Table~\ref{tab:t4-to-rspw} reports the nine tasks with deployed \texttt{T4} fits. The $134$-task study includes matched call budgets and recently released data. Algorithm~\ref{alg:v3-kengine} fits soft constraints.}
\appentry{app:v3-certify}{Certification when models are substitutes}{%
Three examples describe the weight sets. Tables~\ref{tab:app-certify-suites-1c}--\ref{tab:app-certify-stage3} report bounds, coverage in $2{,}016$ simulations, tolerance limits and comparisons with model confidence sets.}
\appentry{app:quantile}{Conditional quantiles}{%
Rank scores, temporal dependence and the choice of complexity penalty are studied in $280$ calibration experiments and $36$ tasks. Tables~\ref{tab:app-quantile-suites} and~\ref{tab:app-quantile-pairs} distinguish scores from paired differences. Listing~\ref{lst:quantile-specs} gives two programs.}
\par\addvspace{.9em}\noindent\textbf{Reproducibility and reporting}\hfill\pageref{app:checklist}\par
\noindent Data sources, task-level records, computational resources and limitations.
\lstset{frame=lines,backgroundcolor=\color{white},rulecolor=\color{black!50},columns=fullflexible,keepspaces=true,breaklines=true,showstringspaces=false,framesep=4pt}
\clearpage

\section{Theory and proofs}\label{app:proofs}
\pdfbookmark[2]{Residual directions and joint refitting}{proofs.group0}\subsection*{Residual directions and joint refitting}

Throughout, $\ell_i(\eta)=\ell(y_i;\eta)$, $u_i=\nabla_\eta\ell_i$ and $W(x)=\E[-\nabla^2_\eta\ell\mid x]$. Lemma~\ref{lem:adjoint}, Proposition~\ref{prop:gain}, and Proposition~\ref{prop:order2} formalize the reverse-mode adjoint identity and the order-1 and order-2 diagnostic scores introduced in Section~\ref{sec:reads}.

\begin{lemma}[Adjoint factorization; exact]\label{lem:adjoint}
$a_{iv}=J_v(x_i)^\top u_i$. Hence the score at $\tau=0$ of the program in which $h_v$ becomes $h_v+\tau\phi$ equals the score at $\tau=0$ of the program in which $\tau J_v\phi$ is added to the channel roots.
\end{lemma}

\paragraph{Proof of Lemma~\ref{lem:adjoint}.} The log-likelihood of row $i$ depends on $h_v$ only through
$\eta(x_i)$, and $J_v$ is the total derivative over all paths of the graph, so by the chain rule
$a_{iv}=(\partial\eta(x_i)/\partial h_v)^\top\nabla_\eta\ell_i=J_v(x_i)^\top u_i$. In both perturbed programs
$\partial\eta(x_i)/\partial\tau|_{\tau=0}=J_v(x_i)\phi(x_i)$, so both scores equal $\sum_i\phi(x_i)J_v(x_i)^\top u_i$.
\hfill$\square$

\begin{proposition}[Expected gain for a fixed rewrite]\label{prop:gain}
Let the family be regular at $\beta_0$ and correct, the rows independent, $\tilde t_\rho$ of full column rank, and the truth $\eta^*_n=\eta(\cdot;\beta_0)+n^{-1/2}t^*$, $t^*\in L^2(W)$. Then $\LM_\rho\to\chi^2_d(\lambda_\rho)$ with $\lambda_\rho=\|\Pi_{\tilde t_\rho}t^*\|_W^2$, and the expected out-of-sample log-score gain of the refitted rewrite is $(\lambda_\rho-d)/(2n)+o(n^{-1})$.
\end{proposition}

\paragraph{Proof of Proposition~\ref{prop:gain}.} In the presence of the nuisance $\beta$,
$n^{-1/2}\sum_i\tilde t_\rho(x_i)^\top u_i$ is the efficient score for $\tau$. Under $\eta^*_n$ and a correct family,
$\E[u\mid x]=W(x)n^{-1/2}t^*(x)+o(n^{-1/2})$, so with independent rows the efficient score is asymptotically normal with
mean $\langle\tilde t_\rho,t^*\rangle_W$ and variance $\Gamma=\langle\tilde t_\rho,\tilde t_\rho\rangle_W$ (Le Cam's
third lemma \citep{vandervaart1998asymptotic}). Since $\hat I_\rho\to\Gamma$, $\LM_\rho\to\chi^2_d(\lambda_\rho)$ with
$\lambda_\rho=\langle\tilde t_\rho,t^*\rangle_W^\top\Gamma^{-1}\langle\tilde t_\rho,t^*\rangle_W=\|\Pi_{\tilde
t_\rho}t^*\|_W^2$. The refitted rewrite estimates the projection of $t^*$ on $\operatorname{span}(\tilde t_\rho)$ with
$d$ additional directions; by the second-order expansion of the expected log score around the truth the out-of-sample
gain is $\lambda_\rho/(2n)-d/(2n)+o(n^{-1})$, the reduction in Kullback--Leibler divergence minus the estimation cost
of $d$ parameters. With a misspecified variance or dependent rows within units the score variance is $J\neq\Gamma$,
the complexity correction replaces $d$ by $\operatorname{tr}(\Gamma^{-1}J)$ with $J$ computed by unit, and $S^\top\hat J^{-1}S\to\chi^2_d$
under the null. \hfill$\square$

\paragraph{Setting for Theorem~\ref{thm:sep}.}
Consider one channel with constant weight $w_0$ (Gaussian location), independent covariates, and $\eta(x)=m(x_R)+c(x_A)h_v(x_B)$, so $J_v=c(x_A)$ with $0<\E c^2<\infty$. Let covariate $x_j$ ($j\notin A\cup B\cup R$) be missing inside node $v$: $\eta^*_n=m+c[h_v+n^{-1/2}\gamma\delta(x_j)]$, $\E\delta=0<\E\delta^2$. Write $c=\sum_{S\subseteq A}c_S$ for the Hoeffding decomposition \citep{hoeffding1948class}, $e_k(c)=\sum_{|S|=k}\E c_S^2$, and $\cH_q$ for the closed span of functions of $\le q$ covariates (largest dictionary of an order-$q$ outer reader).

\begin{theorem}[Interior and outer reads in the limit experiment]\label{thm:sep}
(1)~The read of \texttt{ADD}$(v,\delta)$ has noncentrality $\lambda_v=\gamma^2 w_0\E c^2\E\delta^2$, and no score test of any block exceeds it. (2)~The supremum noncentrality over finite blocks in $\cH_q$, orthogonalized against $\cT$, is $\rho_q(c)\lambda_v$ with $\rho_q(c)=\sum_{k\le q-1}e_k(c)/\E c^2$; in particular $\rho_1(c)=(\E c)^2/\E c^2$, which equals $1/(1+\CV(c)^2)$ when $\E c\ne0$ and vanishes otherwise. (3)~If $c$ is a pure interaction of order $|A|$, every outer reader of order $q\le|A|$ has noncentrality zero. (4)~The best root patch $g\in\cH_q$, even with the program refitted, removes only fraction $\rho_q(c)$ of misfit $\gamma^2\E c^2\E\delta^2$; \texttt{ADD}$(v,\delta)$ removes all of it.
\end{theorem}

\paragraph{Proof of Theorem~\ref{thm:sep}.} Every element of $\cT$ is a function of $x_{A\cup B\cup R}$, which
excludes $x_j$. Write $t^*=\gamma c\delta$, $\mathsf E_j$ for integration over $x_j$, and note
$\langle s,t\rangle_W=w_0\E[st]$.
(1)~$\mathsf E_jt^*=\gamma c\E\delta=0$, so $t^*$ is orthogonal to every function that does not depend on $x_j$, in
particular to $\cT$, and $\tilde t^*=t^*$. The tangent of \texttt{ADD}$(v,\delta)$ is $J_v\delta=t^*/\gamma$, so
$\lambda_v=\|t^*\|_W^2=\gamma^2w_0\E c^2\E\delta^2$ by independence. For any block $\cB$,
$\lambda_\cB=\|\Pi_{\tilde\cB}t^*\|_W^2\le\|t^*\|_W^2$.
(2)~In the Hoeffding decomposition $c_S$ depends only on $x_S$ and $\E[c_S\mid X_{S'}]=0$ for $S'\subsetneq S$. Then
$c_S\delta$ integrates to zero over each coordinate of $S\cup\{j\}$, so it is orthogonal under the product measure to
every function that omits one of these coordinates. Hence $c_S\delta\perp\cH_q$ when $|S|+1>q$ and $c_S\delta\in\cH_q$
otherwise, and $\Pi_{\cH_q}(c\delta)=\sum_{|S|\le q-1}c_S\delta$ with squared norm $\E\delta^2\sum_{k\le q-1}e_k(c)$.
Orthogonalising against $\cT$ cannot help: for $g=f+t$, $f\in\cH_q$, $t\in\cT$, we have $g-\mathsf E_jg=f-\mathsf
E_jf\in\cH_q$, $\langle t^*,g\rangle=\langle t^*,g-\mathsf E_jg\rangle$ (because $\mathsf E_jt^*=0$) and
$\|g-\mathsf E_jg\|\le\|g\|$. So the largest normalised inner product of $t^*$ with an element of $\cH_q+\cT$ is attained
in $\cH_q$, where it is $\|\Pi_{\cH_q}t^*\|$; a finite block's noncentrality is at most this, and the single feature
$\sum_{|S|\le q-1}c_S\delta$ attains it. For $q=1$ only $S=\emptyset$ remains, $c_\emptyset=\E c$.
(3)~Under the condition $c_S=0$ for $S\subsetneq A$, so $e_k(c)=0$ for $k<|A|$.
(4)~Write the misfit of $\eta$ as $\E(\eta^*-\eta)^2$ with $\eta^*=m+ch_v+\gamma c\delta$, and let $\eta=\eta(\beta)+g$
with a refitted program $\eta(\beta)$ and a patch $g\in\cH_q$. With $a=m+ch_v-\eta(\beta)$, a function of $x_{-j}$,
$\|a-g+\gamma c\delta\|^2=\|a-\mathsf E_jg\|^2+\|\gamma c\delta-(g-\mathsf E_jg)\|^2$, because the second function has
$\mathsf E_j=0$ and the first does not depend on $x_j$. The minimum is attained at $a=0$ and $g-\mathsf E_jg=
\Pi_{\cH_q}(\gamma c\delta)$ and equals $\gamma^2\E c^2\E\delta^2(1-\rho_q(c))$. \texttt{ADD}$(v,\delta)$ with
coefficient $\gamma$ reproduces $\eta^*$. \hfill$\square$

\begin{proposition}[Order-2 read: placement of a latent effect]\label{prop:order2}
For $L(\tau)=\E_b\prod_i\exp\ell_i(h_v+(Zb)_i)$ with $b\sim\mathcal{N}(0,\tau K)$, under moment conditions that allow the expansion,
$\partial_\tau\log L|_{0^+}=\tfrac12\bigl[a_v^\top ZKZ^\top a_v+\operatorname{tr}(KZ^\top\operatorname{diag}(\ddot\ell_v)Z)\bigr]$.
\end{proposition}

\paragraph{Proof of Proposition~\ref{prop:order2}.} Conditionally on $b$ the rows are independent, so
$\sum_i\ell_i(h_v+(Zb)_i)=\sum_i\ell_i+a_v^\top Zb+\tfrac12b^\top Z^\top\operatorname{diag}(\ddot\ell_v)Zb+O(\|b\|^3)$.
Exponentiating, $e^{\sum_i\ell_i}\{1+a_v^\top Zb+\tfrac12(a_v^\top Zb)^2+\tfrac12b^\top
Z^\top\operatorname{diag}(\ddot\ell_v)Zb+O(\|b\|^3)\}$. With $\E b=0$, $\E bb^\top=\tau K$ and
$\E\|b\|^3=O(\tau^{3/2})$, $L(\tau)/L(0)=1+\tfrac\tau2[a_v^\top ZKZ^\top a_v+\operatorname{tr}(KZ^\top
\operatorname{diag}(\ddot\ell_v)Z)]+o(\tau)$. We assume a locally bounded third derivative and an integrable envelope for the Taylor remainder divided by $\tau$ under $b=\sqrt{\tau}z$, so that the expansion can be integrated. By the chain rule

$\ddot\ell_{iv}=J_v^\top\nabla^2_\eta\ell_iJ_v+u_i^\top\partial^2\eta(x_i)/\partial h_v^2$. \hfill$\square$

\begin{proposition}[Squared error with the anchor held fixed]\label{prop:tax}
Let $\cT\subset L^2(P_X)$ be a closed linear subspace containing the constants, and let $\mu^*=t_0+\gamma\phi$ with $t_0\in\cT$, $\E\phi=0$, $\phi=\phi_\parallel+\phi_\perp$ along $\cT$, $\phi_\perp\ne0$, $r^2=\|\phi_\parallel\|^2/\|\phi\|^2$. The fitted anchor is $t_0+\gamma\phi_\parallel$ (misfit $\gamma^2\|\phi_\perp\|^2$). (1)~Refitting $t+c\phi$ jointly achieves misfit zero. (2)~The best frozen patch $c\phi$ uses $c=\gamma(1-r^2)$ and leaves misfit $r^2\gamma^2\|\phi_\perp\|^2$. (3)~An outer probe of $\phi$ that cannot orthogonalize against $\cT$ retains fraction $(1-r^2)$ of white-box noncentrality.
\end{proposition}

\paragraph{Proof of Proposition~\ref{prop:tax}.} (1)~$\mu^*\in\{t+c\phi\}$. (2)~The population anchor is the projection
of $\mu^*$ on $\cT$, $t_0+\gamma\phi_\parallel$, with residual $\gamma\phi_\perp$. A frozen patch $c\phi$ leaves
$\|\gamma\phi_\perp-c\phi\|^2=\gamma^2\|\phi_\perp\|^2-2c\gamma\|\phi_\perp\|^2+c^2\|\phi\|^2$, using
$\langle\phi_\perp,\phi\rangle=\|\phi_\perp\|^2$; the minimiser is $c=\gamma(1-r^2)$ and the minimum
$\gamma^2\|\phi_\perp\|^2r^2$. A patch intercept does not help, since $\E\phi=0$ and the constants lie in $\cT$.
(3)~The outer probe correlates the residual $\gamma\phi_\perp$ with $\phi$: normalised inner product
$\gamma\|\phi_\perp\|^2/\|\phi\|$ against $\gamma\|\phi_\perp\|$ for the probe of $\phi_\perp$; the ratio of squares is
$1-r^2$. With the variance refitted in both models, the Gaussian log scores differ by
$\tfrac12\log(1+\gamma^2\|\phi_\perp\|^2r^2/\sigma^2)$. \hfill$\square$

\begin{proposition}[Parameter sharing; exact count]\label{prop:share}
A product of $q$ univariate factors spanned by $m$ basis functions (one constant) has $q(m-1)+1$ free parameters as one product node; the smallest linear space containing all such products has dimension $m^q$.
\end{proposition}

\paragraph{Proof of Proposition~\ref{prop:share}.} Each factor has $m$ coefficients and the product is unchanged when
one factor is multiplied by a nonzero constant and another divided by it, which removes $q-1$ degrees of freedom at
generic points: $qm-(q-1)$. The products are the rank-one tensors in $(\R^m)^{\otimes q}$, which span the tensor
space; products of linearly independent univariate bases are linearly independent on the product domain, so the
span has dimension $m^q$. \hfill$\square$
\pdfbookmark[2]{Measurement types, active constraints and the gate}{proofs.group1}\subsection*{Measurement types, active constraints and the gate}
A change of units affects the representation of a program. A constraint affects the directions in which it can be refitted. We consider these two restrictions in turn, then give the error bound for the comparison on $G$.
\begin{proposition}[Typed invariance; exact arithmetic]\label{prop:typed}
Let $g$ map each column by an admissible map of its type (experiments: positive affine maps) and permute columns, with ledger types transported through $g$. Assume (H1)~$g$ maps each atom block (single atom or harmonic pair) to an invertible linear transform leaving penalized likelihood invariant; (H2)~every read depends on a tangent block only through its span and ranks by value, not column index; (H3)~exact ties break independently of column order. Then the compiler on $(gX,y)$ and $(X,y)$ returns identical predictive distributions on every row at every step.
\end{proposition}

\paragraph{Proof of Proposition~\ref{prop:typed}.} By induction on the derivation, with the claim that after step $t$
the two runs hold programs with identical fitted predictive distributions whose parameters correspond under the
in-block linear maps of (H1). At the anchor, every column enters through its $D$-standardised value, which a positive
affine map leaves unchanged, and the anchor ridge acts on those coefficients, so the anchors agree. Suppose the claim
holds after step $t$. Node values, Jacobians, scores and weights agree row by row, and every candidate tangent block in
one run is an invertible linear transform of the corresponding block in the other, by (H1). By (H2) every read
($\LM$, the robust statistic, the alias, the predicted gain and the $z$-score) and every ranking agree; by (H3) so do
the tie-breaks; so the shortlists agree up to the column map. Each shortlisted candidate is refitted from warm starts
that correspond, and the penalised likelihood is invariant under the in-block maps, so the refitted predictive
distributions and their out-of-fold scores agree, and the same candidate is accepted. The finalist rule compares the
same scores. \hfill$\square$

\begin{proposition}[KKT limit; local]\label{prop:kkt}
If outer iterates converge $\theta_k\to\hat\theta$, $\rho_k\to\hat\rho\in(0,\infty)$, inner problems attain stationarity, and rows with $c_q(\hat\theta)\le 0$ satisfy LICQ, then $\lambda_k\to\hat\lambda$ and $(\hat\theta,\hat\lambda)$ is a KKT pair: $\nabla\ell_{\rm pen}(\hat\theta)+A^\top\hat\lambda=0$, $\hat\lambda\ge 0$, $c(\hat\theta)\ge 0$, $\hat\lambda_q c_q(\hat\theta)=0$, with $A=\partial c_\cA/\partial\theta$ on active set $\cA$.
\end{proposition}

\paragraph{Proof of Proposition~\ref{prop:kkt}.} The multiplier update is $\lambda_{k+1}=\max(0,\lambda_k-\rho_k
c(\theta_k))$. Since
\[
\nabla_\theta\mathcal L_{\rho}(\theta,\lambda)=-\nabla\ell_{\rm pen}(\theta)-\textstyle\sum_q\max(0,\lambda_q-\rho
c_q(\theta))\nabla c_q(\theta),
\]
inner stationarity gives
$\nabla\ell_{\rm pen}(\theta_k)+A(\theta_k)^\top\lambda_{k+1}\to0$ with $\lambda_{k+1}\ge0$, where $A(\theta)$ stacks all
rows. For a row with $c_q(\hat\theta)>0$, eventually $c_q(\theta_k)>c_q(\hat\theta)/2$ and $\lambda_{k,q}$ falls by at
least $\hat\rho c_q(\hat\theta)/4$ per step until it is zero, where it stays. For a row with $c_q(\hat\theta)<0$,
$\lambda_{k,q}\to\infty$; but on the rows $\mathcal V=\{q:c_q(\hat\theta)\le0\}$, LICQ makes
$A_{\mathcal V}A_{\mathcal V}^\top$ invertible near $\hat\theta$, and $A_{\mathcal V}^\top\lambda_{k+1,\mathcal V}$
is bounded by the stationarity relation, so $\lambda_{k+1,\mathcal V}$ is bounded: no row is violated, and
$\mathcal V=\cA$. Then $\lambda_{k+1,\cA}=-(A_\cA A_\cA^\top)^{-1}A_\cA(\nabla\ell_{\rm pen}(\theta_k)+o(1))\to
\hat\lambda_\cA\ge0$, stationarity holds in the limit, and the fixed point
$\hat\lambda=\max(0,\hat\lambda-\hat\rho c(\hat\theta))$ gives complementarity. Uniqueness of $\hat\lambda$ is LICQ.
\hfill$\square$

\paragraph{Notation for Theorem~\ref{thm:face}.}
Fix the variance components at the last inner fit. Write $P$ for the quadratic penalty matrix, $T$ for the parameter tangent matrix and $M=T^\top WT+P$. For constraints $c\ge b$, let $A$ contain the active gradients. Then $g=T^\top u-P\hat\theta=-A^\top\hat\lambda$ and $\hat\lambda_q=-\partial\ell^\star_{\rm pen}/\partial b_q$. Thus a positive multiplier measures the cost of tightening the bound. Let $N$ span $\ker A$ orthonormally, $F=TN$ and $M_F=N^\top MN$.

\begin{theorem}[Reads on the constrained face]\label{thm:face}
Assume LICQ, strict complementarity and second-order sufficiency at the fit. Consider the Gauss--Newton quadratic on the linearized face, with positive curvature in the fitted directions.

(i) \emph{Release.} Remove the rows of assertion $\kappa$ while holding the remaining active rows at equality. The maximal increase in the quadratic is $\LM_\kappa/2$, where
\[
 \LM_\kappa=\eta_\kappa^\top V_{-\kappa}\eta_\kappa,\quad
 \eta_\kappa=A_\kappa^\top\hat\lambda_\kappa,\quad
 V_{-\kappa}=N_{-\kappa}(N_{-\kappa}^\top MN_{-\kappa})^{-1}N_{-\kappa}^\top
\]
and $N_{-\kappa}$ spans $\ker A_{-\kappa}$ orthonormally.

(ii) \emph{Expansion.} Add a scalar coefficient $\beta$ with tangent $C$, active constraint derivative $a$ and no new penalty. Put $d=A^+a$, $h=C-Td$. The maximal increase is $S_{\rm eff}^2/(2I_*)$ for $I_*>0$, where
\[
 S_{\rm eff}=C^\top u+\hat\lambda^\top a,\qquad
 I_*=\min_\xi\{\|h+F\xi\|_W^2+\|N\xi-d\|_P^2\}.
\]
\end{theorem}

\paragraph{Proof.}
For (i), write $\delta\theta=N_{-\kappa}\xi$. Since $N_{-\kappa}^\top g=-N_{-\kappa}^\top\eta_\kappa$, maximizing $g^\top\delta\theta-\|\delta\theta\|_M^2/2$ gives the stated value. The cone $A_{-\kappa}\delta\theta\ge0$ contains the face. Its maximum can be larger, with equality if the remaining multipliers at the face solution are nonnegative.

For (ii), $AA^+=I$, so for $\delta\beta=1$ every feasible change has the form $v=N\xi-d$. The linear term is $C^\top u+v^\top g=C^\top u+\hat\lambda^\top a$. The quadratic term is $-\{\|C+Tv\|_W^2+\|v\|_P^2\}/2$. Profiling over $\xi$ and then maximizing over $\delta\beta$ gives the result. \hfill$\square$

\paragraph{Relation to the computed scores.}
For (i) the search reports $\tau_\kappa=(\LM_\kappa-2\bar d_\kappa)/(2n_D)$, with $\bar d_\kappa$ the bootstrap mean under the fitted null. This estimates the optimism correction of Proposition~\ref{prop:gain} for a fixed face under local alternatives. For a linear Gaussian mean with fixed variance and linear constraints the quadratic is exact and gives the depth-zero release calculation.

For (ii) the search uses $\xi_0=-M_F^{-1}F^\top Wh$, $v_0=N\xi_0-d$ and $\tilde C_F=C+Tv_0$. The score and curvature used to rank a direction are
\[
 \tilde C_F^\top u=S_{\rm eff}+v_0^\top P\hat\theta,\qquad
 I_F=\|\tilde C_F\|_W^2.
\]
The score identity follows from stationarity. The minimizer in $I_*$ is $\xi_0+M_F^{-1}N^\top Pd$. Thus for $P=0$ both calculations agree. More generally, if the directions are bounded, $\|P\|=o(n_D)$ and the limiting information per observation is positive definite, then $I_*-I_F=o(n_D)$. Indeed the displacement in $\xi$ is $o(1)$ and the penalty is $o(n_D)$. For local scores of order $\sqrt{n_D}$, a score correction of $o_p(\sqrt{n_D})$ suffices for the gains to agree to $o_p(1)$. Without active rows $\tilde C_F$ reduces to the ordinary residualized tangent.

\paragraph{Setup for Theorem~\ref{thm:fwer}.}
On Gate~$G$, four candidates $(M_0,M_{0,K},S_K,S_0)$ test $H_K$ ($M_{0,K}$ worse than $M_0$ by $>m$), $H_S^K$ ($S_K$ not better than $M_{0,K}$), and $H_S^0$ ($S_0$ not better than $M_0$). In the graphical procedure of \citet{bretz2009graphical} we assign initial weights $(\tfrac12,\tfrac12,0)$ to $(H_K,H_S^0,H_S^K)$, edges $H_K,H_S^0\to H_S^K$ of weight $1$, and edges $H_S^K\to H_K,H_S^0$ of weight $\tfrac12$, with deployment as in Algorithm~\ref{alg:krspw}. The noninferiority test uses a normal reference and $m=0.02$ for counts and $0.005$ otherwise. Each superiority null states that both mean gains are nonpositive. We apply Eq.~\eqref{eq:gate-3cl} at the current local level. The result below is conditional on validity of the local tests. With asymptotically valid tests its bound is $\alpha+o(1)$.

\begin{theorem}[Familywise error of the graphical gate]\label{thm:fwer}
For candidates and a ledger fixed before examining $G,T$, with local tests valid at every assigned level conditional on $D$ and nested in that level, the graphical gate's FWER over $\{H_K,H_S^0,H_S^K\}$ is at most $\alpha$ under arbitrary dependence. Hence the probability that the deployed claim is false is at most $\alpha$.
\end{theorem}

\paragraph{Proof of Theorem~\ref{thm:fwer}.} Conditionally on $D$ all candidates and the ledger are fixed, and each test
is valid at its nominal level on $G$. The weights sum to one and the transition matrix has zero diagonal and rows
summing to one, so the graph defines a weighted-Bonferroni closed test \citep{bretz2009graphical}: for
every intersection $H_I$ the propagated weights $w_j(I)$, $j\in I$, sum to at most one, so the local Bonferroni test
of $H_I$ has level $\alpha$ under any dependence, and by the closure principle \citep{marcus1976closed} the
familywise error rate is at most $\alpha$. A deployed claim is false only if a true hypothesis of the family was
rejected. Because the ledger was hashed before $G$ and $T$ were read, the conditional statement integrates to an
unconditional one. \hfill$\square$
\pdfbookmark[2]{Structural deletion and inference on a fitted dictionary}{proofs.group2}\subsection*{Structural deletion and inference on a fitted dictionary}
The derivation determines which terms must be removed together. We first show that this deletion is well defined. We then condition on $D$, so that all the refitted distributions under comparison are fixed.
\paragraph{Notation for Lemma~\ref{lem:undo}.}
Replaying derivation $\rho_1,\dots,\rho_T$ from $P^{(0)}$ records provenance (creating step) on every node, slot, latent effect, and global. Step $s$ depends on $t$ if any rewrite anchor of $s$ was created by $t$ or is a \texttt{SPLIT} copy thereof; let $\mathrm{dep}(t)$ be its closure. $\Undo_t(P)$ removes $\mathrm{dep}(t)$ structurally, latest first (Table~\ref{tab:w8}), and refits on $D$.

\begin{lemma}[Soundness of undo]\label{lem:undo}
$\Undo_t(P)$ is well typed and equals, up to renumbering, the program obtained by replaying the derivation with $\mathrm{dep}(t)$ omitted. Every \rspw{} program is transparent, so every non-\texttt{PRUNE} step of every task is certifiable.
\end{lemma}

\paragraph{Proof of Lemma~\ref{lem:undo}.} Each rewrite acts on its anchors and appends new identities (law W8). Claim,
by induction over $s$: the replay of $\rho_1,\dots,\rho_s$ without $\mathrm{dep}(t)$ equals the stage-$s$ program with
the identities created by members of $\mathrm{dep}(t)\cap[1,s]$ removed and their modifications undone. A step
$s\notin\mathrm{dep}(t)$ has no anchor created by a member of $\mathrm{dep}(t)$ (otherwise it would be in the closure),
so it applies to identities that exist in both programs and acts identically. A step in $\mathrm{dep}(t)$ modified only
its anchors (removed with it or restored by its deletion) and created identities (removed). Deleting latest first
guarantees that each deletion refers to identities that still exist. \texttt{SPLIT} copies of a deleted slot depend on
it and are removed with it. Well-typedness: each deletion replaces a node by a child of the same channel type, removes
slots of a sum, or reverts a family and drops its global, all of which preserve the typing judgements. Parameters of
removed parts are frozen at zero, never renumbered, so equality holds up to renumbering. No \rspw{} node is opaque code,
so every non-\texttt{PRUNE} step has a deletion. \hfill$\square$

\paragraph{Setup for Theorem~\ref{thm:region} and Proposition~\ref{prop:dual}.}
The derivation generates dictionary $\cF_D$ (anchor $P^{(0)}$, finalist $P$, all $\Undo_t(P)$, class and all-interior deletions, G0/G1, and on named tables $P_L$ with its LLM-atom deletion). Set hedged reference $q=0.98 f_{\hat w_D}+0.02 f_{P^{(0)}}$ from $D$-OOF optimal weights $\hat w_D$; on $G$ define $\bar E_G(w)=\prod_{u\in G}\langle q/f_w\rangle_u$, region $C_\beta=\{w\in\Delta:\bar E_G(w)\le 1/\beta\}$, group bound $L_J=\min_{w\in C_\beta}\sum_{j\in J}w_j$, and $w^\star\in\arg\max_{w\in\Delta}\Phi(w)$, $\Phi(w)=\E_u\langle\log f_w\rangle_u$.

\begin{theorem}[Coverage of the mixture region]\label{thm:region}
If $G$'s units are i.i.d., independent of $D$, and $\Phi(w^\star)$ is finite, then $\Pr(w^\star\in C_\beta\mid D)\ge 1-\beta$, and simultaneously for every $J\subseteq\cF_D$: if $L_J>0$, every $w\in C_\beta$---hence $w^\star$ on that event---assigns positive mass to $J$.
\end{theorem}

\paragraph{Proof of Theorem~\ref{thm:region}.} $\Phi(w)=\E_u\langle\log f_w\rangle_u$ is concave. For a member $j$ and
$s\in(0,\tfrac12]$, the quotient $[\log(f_{w^\star}+s(f_j-f_{w^\star}))-\log f_{w^\star}]/s$ is non-increasing in $s$ by
concavity, bounded below by $2\log\tfrac12$, and tends to $(f_j-f_{w^\star})/f_{w^\star}$ as $s\downarrow0$; since
$\Phi(w^\star+s(e_j-w^\star))\le\Phi(w^\star)$ and $\Phi(w^\star)$ is finite, monotone convergence gives
$\E_u\langle f_j/f_{w^\star}\rangle_u\le1$ for every $j$. By linearity $\E_u\langle q/f_{w^\star}\rangle_u\le1$ for every
$q$ in the convex hull of the members. This is the unit-average form of the reverse projection inequality \citep{grunwald2024safe}. Given $D$, $q$ and the members are
fixed and the units of $G$ are independent, so $\E[\bar E_G(w^\star)\mid D]\le1$ and Markov's inequality gives
$\Pr(\bar E_G(w^\star)>1/\beta\mid D)\le\beta$. The mixture density $f_{w^\star}$ is unique by strict concavity of
$\log$, and $\bar E_G$ depends on $w$ only through $f_w$, so the event is the same for every maximiser; duplicate
members make the region conservative, not invalid. Within-unit dependence does not matter because only unit means
enter. If $L_J>0$ every $w\in C_\beta$ puts positive weight on $J$, and on the event so does $w^\star$; the statement is
simultaneous because all $J$ are read off the same region. \hfill$\square$

\begin{proposition}[Certified lower bounds]\label{prop:dual}
$\log\bar E_G$ is convex on $\Delta$. With $g=\nabla\log\bar E_G(\bar w)$ at any $\bar w$, $\tau=\log(1/\beta)$, $a=\min_{j\in J}g_j$, $b=\min_{j\notin J}g_j$, and $c=\log\bar E_G(\bar w)-\tau-g^\top\bar w$: (a)~$\log\bar E_G(\bar w)+b-g^\top\bar w>\tau$ certifies $L_J>0$; (b)~$L_J\ge\max\{0,(c+b)/(b-a)\}$ when $b>a$; (c)~the lower end $s_{\rm lo}$ of a bisection keeping a witnessed feasible upper point $s_{\rm hi}>s_{\rm lo}$ bounds $L_J$ from below.
\end{proposition}

\paragraph{Proof of Proposition~\ref{prop:dual}.} Write $\Phi_G=\log\bar E_G$. Each term
$\log\langle q/f_w\rangle_u=\log\sum_r\exp(\log q_r-\log(a_r^\top w))-\log n_u$ is a log-sum-exp, convex and
non-decreasing in each argument, of the convex functions $-\log(a_r^\top w)$, hence convex; so is the sum.
(a)~For the Frank--Wolfe linearization \citep{frank1956algorithm}, convexity gives $\Phi_G(w)\ge\Phi_G(\bar w)+g^\top(w-\bar w)$; minimising the right side over $\{w\in\Delta:w_J=0\}$
gives $\Phi_G(\bar w)+b-g^\top\bar w$. If this exceeds $\tau$, no $w$ with $w_J=0$ lies in $C_\beta$; since $C_\beta$ is
compact and non-empty (it contains the reference weights, where $\bar E_G=1$), $L_J>0$.
(b)~$C_\beta$ lies in the half-space where the linearisation is at most $\tau$, so $L_J$ is at least the minimum of
$\sum_Jw_j$ over $\Delta$ under the linear constraint; by weak duality, for $\lambda\ge0$, $L_J\ge\lambda
c+\min_j(\ind\{j\in J\}+\lambda g_j)=\min\{1+\lambda(c+a),\lambda(c+b)\}$. The reference weights satisfy the
linearised constraint, so $c+\min(a,b)\le-\tau<0$. If $b>a$ the concave piecewise-linear bound is maximised at the kink
$\lambda^\ast=1/(b-a)$ with value $(c+b)/(b-a)$ when $c+b>0$, and at $\lambda=0$ with value 0 otherwise; if $b\le a$ it
is 0.
(c)~The slice profile $h(s)=\min\{\Phi_G(w):w\in\Delta,\sum_Jw_j=s\}$ is convex, so $\{s:h(s)\le\tau\}$ is an interval.
It contains the upper point $s_{\rm hi}$, witnessed by a feasible primal point, and excludes the lower point
$s_{\rm lo}<s_{\rm hi}$, certified by a dual bound $h(s_{\rm lo})>\tau$; if it contained a point $s\le s_{\rm lo}$ it
would contain $s_{\rm lo}$. Hence $L_J\ge s_{\rm lo}$. (A convex $h$ above $\tau$ at two points can still dip below
$\tau$ between them, so the witnessed upper point is essential.) \hfill$\square$

\paragraph{Setup for Propositions~\ref{prop:wilks} and~\ref{prop:coherence}.}
For prefix densities $h_b=f_{P^{(b)}}$ ($b<T$), define unit edit-dose radius $R_u=\max\{t\in[0,1]:\min_b\langle\log((1-t)+th_b/f)\rangle_u\ge-\varepsilon\}$; let $E_c$ be a false commit and $E_\beta=\{w^\star\notin C_\beta\}$.

\begin{proposition}[Tolerance limit]\label{prop:wilks}
Let $k^\ast$ be the largest $k$ with $\Pr(\mathrm{Bin}(M_G,1-\pi)\ge k)\ge 1-\beta$. Then $\Pr(\Pr_u(R_u\ge R_{(k^\ast)})\ge\pi\mid D)\ge 1-\beta$ \citep{wilks1941determination}; always $R_u\ge 1-e^{-\varepsilon}$; and a certificate exists only if $\pi\le\beta^{1/M_G}$.
\end{proposition}

\paragraph{Proof of Proposition~\ref{prop:wilks}.} Given $D$ the radii $R_u$ are i.i.d. Let
$\xi=\sup\{x:\Pr(R<x)\le1-\pi\}$; then $\Pr(R<\xi)\le1-\pi$ and $\Pr(R\le\xi)\ge1-\pi$. The number of radii at most
$\xi$ is binomial with success probability at least $1-\pi$, so $\Pr(R_{(k)}\le\xi)\ge\Pr(\mathrm{Bin}(M_G,1-\pi)\ge
k)$, and on that event $\Pr_u(R_u\ge R_{(k)})\ge\Pr_u(R_u\ge\xi)\ge\pi$. The floor follows from
$\log((1-t)+th/f)\ge\log(1-t)$, and $k^\ast\ge1$ requires $1-\pi^{M_G}\ge1-\beta$. \hfill$\square$

\begin{proposition}[Coherence on one gate split]\label{prop:coherence}
Without splitting $G$: (a)~$\Pr(E_c\cap E_\beta\mid D)\le\min(\alpha,\beta)$; (b)~$\Pr(E_c\cup E_\beta\mid D)\le\alpha+\beta$ (commit part asymptotic for the $t$-gate); (c)~for the \emph{e-gate} (commits iff $e_{P^{(0)}}\notin C_\beta$), under the null that the anchor is the best mixture $\{\text{commit}\}\subseteq E_\beta$, so commit and all certificates hold jointly with finite-sample probability $\ge 1-\beta$.
\end{proposition}

\paragraph{Proof of Proposition~\ref{prop:coherence}.} (a),~(b): $\Pr(E_c\cap E_\beta)\le\min\{\Pr(E_c),\Pr(E_\beta)\}$ and
$\Pr(E_c\cup E_\beta)\le\Pr(E_c)+\Pr(E_\beta)$, with $\Pr(E_c\mid D)\le\alpha$ asymptotically (the gate) and
$\Pr(E_\beta\mid D)\le\beta$ (Theorem~\ref{thm:region}). (c)~Under the null the anchor vertex $e_{P^{(0)}}$ is a
maximiser, and commit means $e_{P^{(0)}}\notin C_\beta$, so $w^\star\notin C_\beta$. \hfill$\square$

\subsection{Assumptions and scope of the proofs}\label{app:audit}
We checked the fifteen preceding results against the implementation. The following distinctions affect how the results apply to the reported fits.

\paragraph{Score calculations.}
The local experiment in Proposition~\ref{prop:gain} assumes independent rows. The implementation also uses the robust covariance given there. For Theorem~\ref{thm:sep}(4), distance to $\cH_q+\cT$ alone would describe only a linearized refit. The orthogonal decomposition in the proof accounts for the nonlinear refit.

\paragraph{Constraints.}
Proposition~\ref{prop:typed} concerns exact arithmetic under (H1)--(H3). Proposition~\ref{prop:kkt} derives the multiplier limit directly under the stated convergence and rank assumptions. In Theorem~\ref{thm:face}(i) the other active rows are held fixed. Strict complementarity alone does not justify keeping them active after an $O(n^{-1/2})$ move. Part~(ii) follows by eliminating the constrained directions. The exact quadratic and the score used for ranking can differ when the fit is penalized.

\paragraph{Deletion and coverage.}
Dependence in Lemma~\ref{lem:undo} is defined through anchors and provenance. Recording only the target of a step would miss both a \texttt{PRUNE} on an old sum that removes a new slot and a \texttt{SPLIT} that copies it. Theorem~\ref{thm:region} uses finiteness of $\Phi(w^\star)$ in the monotone-convergence argument. Proposition~\ref{prop:dual} uses convexity of the log-ratios and the maximum of the Lagrangian bound. The two quantile inequalities in Proposition~\ref{prop:wilks} allow ties. In Proposition~\ref{prop:coherence} the statement about a paired $t$-test is asymptotic. No numerical Berry--Esseen bound is needed for that statement.

\subsection{Admission on a held-out sample and selection on the development sample}\label{app:gate-v3}

\paragraph{The two admission rules.}
Log score is the primary measure on $T$. Admission in Section~\ref{sec:buys} and in the depth-zero study uses two paired gains on $G$, the increase in log score and the decrease in squared error, Brier loss or Poisson deviance, according to the response. Each gain is averaged within unit before testing. A single comparison of the finalist with the anchor uses both gains.

The secondary threshold matters. For instance, the rule
$\ind\{(t_{\LS}>z_{1-\alpha}\wedge t_{\mathrm{sec}}\ge -z_{1-\alpha/2}) \lor (t_{\mathrm{sec}}>z_{1-\alpha}\wedge t_{\LS}\ge -z_{1-\alpha/2})\}$
has rejection probability $2\alpha\Phi(z_{1-\alpha/2})-\alpha^2=0.095$ for independent standard normal scores at $\alpha=0.05$, where $z_p=\Phi^{-1}(p)$. The implemented rule (\texttt{single\_shot\_commit\_gate} in \texttt{rsp\_v3/gate.py}) is

\begin{equation}\label{eq:gate-3cl}
\cG_\alpha^{\mathrm{3cl}}(\hat M^*) =
\ind\Bigl\{
  \bigl(p_{\LS}\le\alpha \wedge p_{\mathrm{sec}}\le\alpha\bigr)
  \;\lor\;
  \bigl(p_{\LS}\le\tfrac{\alpha}{2} \wedge t_{\mathrm{sec}} > -1\bigr)
  \;\lor\;
  \bigl(p_{\mathrm{sec}}\le\tfrac{\alpha}{2} \wedge t_{\LS} > -1\bigr)
\Bigr\},
\end{equation}
where $p_{\LS}$ and $p_{\mathrm{sec}}$ are one-sided paired unit $t_{M_G-1}$ $p$-values (and the single-objective log-score mode uses $\cG_\alpha^{\mathrm{LS}}=\ind\{p_{\LS}\le\alpha\}$).

\begin{proposition}[Admission after selection on $D$]\label{thm:gate}
Let $\hat M^*=\Psi(D)$ be any finalist selected on $D$. Suppose the $M_G$ gate units are i.i.d.\ and independent of $D$. Conditional on $D$, let the paired score differences have positive variances, finite third absolute moments and correlation $\rho$. Under the joint null that both conditional means are nonpositive, the single-endpoint rule for log score has conditional admission probability at most $\alpha+o(1)$. The same holds for~\eqref{eq:gate-3cl} at any fixed $0<\alpha\le0.05$. For the centered Gaussian limit with unit marginal variances, the admission probability $p(\rho)$ satisfies
\[
 p(-1)=0,\qquad p(0)=\alpha\Phi(1),\qquad
 \sup_{-1\le\rho\le1}p(\rho)=p(1)=\alpha.
\]
\end{proposition}

\begin{proof}
Condition on $D$ throughout. Centering each paired difference at its true mean can only increase the test statistic under the null, leaving its sample variance unchanged. The studentized means of the centered differences converge jointly to $(Z_1,Z_2)$, a standard bivariate normal pair with correlation $\rho$. The limiting thresholds have zero marginal probability, including for $\rho=\pm1$. This gives the single-endpoint assertion and reduces the two-endpoint calculation to a Gaussian probability.

Write $a=z_{1-\alpha}$ and $b=z_{1-\alpha/2}$. Up to boundaries of probability zero, the region consists of the three disjoint strips
\[
 \{Z_1\ge b,\ Z_2>-1\},\quad
 \{a\le Z_1<b,\ Z_2\ge a\},\quad
 \{-1<Z_1<a,\ Z_2\ge b\}.
\]
For $\rho=-1$ the strips miss the line $Z_2=-Z_1$ since $b>1$. For $\rho=1$ their union on the diagonal is $Z_1\ge a$. Independence gives
\begin{align*}
p(0)&=\tfrac{\alpha}{2}\Phi(1)+\tfrac{\alpha}{2}\alpha+\bigl(\Phi(a)-\Phi(-1)\bigr)\tfrac{\alpha}{2} \\
&=\tfrac{\alpha}{2}\bigl[\Phi(1)+\alpha+(1-\alpha)-(1-\Phi(1))\bigr]=\alpha\Phi(1).
\end{align*}
For general $\rho\in(-1,1)$, conditioning on $Z_1$ gives
\[
p(\rho)=\int_{-1}^{\infty}\bar\Phi\!\left(\frac{\theta(z_1)-\rho z_1}{\sqrt{1-\rho^2}}\right)\varphi(z_1)\,dz_1
\]
where $\theta$ takes the values $b,a,-1$ on $(-1,a),[a,b),[b,\infty)$, respectively. At $\alpha=0.05$, $p(0)\simeq0.04207$. Quadrature on a $2{,}001$-point grid gives $p(0.40)\simeq0.04743$ near a local maximum. Separately, \texttt{verify\_dual\_gate\_sup\_rho} used $500{,}000$ draws at each of $41$ correlations and gave its largest estimate, $0.049968$, at $\rho=1$.

To bound the probability between grid points, first suppose $0\le\rho<1$. Dropping both lower cutoffs at $-1$ gives the upper bound
\[
 \alpha+\Pr(Z_1\ge a,Z_2\ge a)-2\Pr(Z_1\ge b,Z_2\ge a).
\]
Indeed, the enlarged region requires either a coordinate above $b$ or both above $a$. The conditional probability $\Pr(Z_2\ge a\mid Z_1=x)$ is nondecreasing in $x$. Its average over $Z_1\ge b$ is therefore at least its average over $Z_1\ge a$. The two conditioning events have probabilities $\alpha/2$ and $\alpha$, respectively, proving the bound.

For $-1<\rho<0$, each of the two events $\{Z_j\ge b,Z_{3-j}>-1\}$ has probability at most $(\alpha/2)\Phi(1)$ by conditioning on $Z_j$. The remaining square $[a,b)^2$ has probability at most $\Pr(Z_1\ge a,Z_2\ge a)\le\alpha^2$ by the same argument. Thus $p(\rho)\le\alpha\Phi(1)+\alpha^2<\alpha$. Equality at $\rho=1$ proves the asserted supremum. Integrating the conditional bounds over $D$ gives the unconditional asymptotic result.
\end{proof}

\paragraph{Known and estimated scales.}
For a mean standardized by its population standard deviation, the univariate Berry--Esseen error is at most $C_{\rm BE}\gamma_3/\sqrt{M_G}$, where $\gamma_3$ is the standardized third absolute central moment and $C_{\rm BE}\le0.4748$ \citep{shevtsova2011absolute}. A joint approximation with error $O(M_G^{-1/2})$ on each of the three strips would give the same rate for their union. The preceding proof for the paired $t$ statistics only uses convergence. In particular the constant for a known scale does not apply directly to the estimated denominator. The limit refers to the usual $t$ statistic. In computation, fewer than two units give $p=1$. For a standard error at most $10^{-12}$ we set $p=0$ if the mean exceeds $10^{-12}$ and $p=1$ otherwise.

If the conditional mean log-score difference is $-\Delta<0$ and the centered unit difference is sub-Gaussian with proxy $\sigma^2$, the Chernoff bound at a fixed threshold $c$ is
\[
 \Pr(\bar\delta^{\LS}>c\mid D)\le
 \exp\{-M_G(\Delta+c)_+^2/(2\sigma^2)\}.
\]
For the log-score-only test, $c=z_{1-\alpha}\sigma/\sqrt{M_G}$ gives the fixed-scale bound and $c=0$ bounds admission with estimated scale. The two-endpoint rule can admit a negative sample mean on one endpoint.

\begin{proposition}[Pooling on $D$]\label{thm:pooling}
Let $\cC_{\rm pool}$ contain $K$ candidates, possibly chosen on $D$, with scores $L(m)$ and estimates $\hat L_D(m)$. For any selection $\hat m_D$ in the pool put $r_D=\max_m\hat L_D(m)-\hat L_D(\hat m_D)$ and $e_m=\hat L_D(m)-L(m)$. Then
\[
 \max_m L(m)-L(\hat m_D)\le r_D+\max_m e_m-\min_m e_m.
\]
If, conditional on the pool, $L(m)$ is fixed and each error is centered and sub-Gaussian with proxy $\sigma^2/M_D$, then
\[
 \E[\max_m L(m)-L(\hat m_D)\mid\cC_{\rm pool}]
 \le \E[r_D\mid\cC_{\rm pool}]+\sigma\sqrt{2\log(2K)/M_D}.
\]
\end{proposition}

\begin{proof}
For $m^*$ maximizing $L$, the difference is at most $r_D+e_{\hat m_D}-e_{m^*}$, which gives the first bound. For the second, choose $m^*$ using the pool alone. Its conditional mean error is zero. The conditional expected maximum error is at most $\log(K)/s+s\sigma^2/(2M_D)$ for any $s>0$. Taking the infimum gives the claim even with $K$ in place of $2K$.

\end{proof}

For a score maximizer $r_D=0$. The searches reuse $D$ for proposal and selection, and can favor a simpler fit. The first inequality applies to the realized pool. We do not assume conditional centering for these adaptive fits or use the expectation bound to justify admission. Admission uses the independent units in $G$ (Proposition~\ref{thm:gate}).

\section{Search, constraints and certification}\label{app:methods}

\subsection{Search on the development sample}\label{app:compiler}
The four procedures operate on the same typed graph $P=(\cF,\{\cT_k\},\beta)$. Algorithm~\ref{alg:rspw} gives the search registered for Block~1. The two calls in \rspllm{} change the set of candidate features. They leave the starting graph, the ranking of a given edit and the comparison on $G$ unchanged. Algorithm~\ref{alg:krspw} restricts this search to admissible edits and fits. Algorithm~\ref{alg:certify} uses the recorded edits to construct the comparison models. Its lower bounds can be checked independently of the numerical optimizer.

\begin{algorithm}[!ht]
\caption{Search with a fixed or extended feature set (\rspbase{} and \rspllm{})}\label{alg:rspw}
\scriptsize
\begin{algorithmic}[1]
\Require Unit-disjoint splits $(D, G, T)$, canonical anchor $P^{(0)}=(\cF^{(0)},\{\cT_k^{(0)}\},\beta^{(0)})$, base alphabet $\cA$, beam $B=3$, depth cap $K_{\max}=10$, time budget $3{,}600$\,s, optional LLM flag $\mathrm{use\_L}\in\{\mathrm{false},\mathrm{true}\}$.
\State Fit $P^{(0)}$ on $D$ (with CV-selected linear ridge for logistic/count families); initialise beam $\mathcal{B}_0 \gets \{P^{(0)}\}$ and provenance log $\mathcal{H} \gets \emptyset$.
\If{$\mathrm{use\_L}$} \Comment{Block~1/4 two-call alphabet extension (\rspllm{}); features only}
  \State Run the search below on $D$ with the base alphabet, stopping before the gate. Denote the refitted finalist by $P_{\mathrm{base}}$. Form the task card from standardized covariate summaries and residual diagnostics on $D$ and check it for leakage.
  \State Call~1: query frozen blind LLM for $\le 8$ closed-form atoms $\cA_1$; compute order-1 adjoint reads of $\cA_1$ at $P_{\mathrm{base}}$.
  \State Call~2: return those reads to LLM for $\le 8$ refined atoms $\cA_2$; set $\cA \gets \cA \cup \mathrm{valid}(\cA_1\cup\cA_2)$ and reset $\mathcal{B}_0 \gets \{P^{(0)}\}$.
\EndIf
\For{depth $d = 1,\dots,K_{\max}$ (while elapsed time $< 3{,}600$\,s)}
  \State $\mathcal{C}_d \gets \emptyset$
  \For{each parent program $P \in \mathcal{B}_{d-1}$}
    \State \textbf{Single reverse sweep on $D$:} compute path Jacobians $J_v$, tangent basis $T$, score residuals $u$, and adjoint field $a_v = J_v^\top u$ at every node $v$ (Lemma~\ref{lem:adjoint}).
    \State Compute \emph{order-1 reads} $(\LM_1, \widehat{\Delta\LS}_1)$ for all $(\text{node/occ}, \text{rewrite}\in\{\texttt{ADD},\texttt{MUL},\texttt{WARP},\texttt{SPLIT},\texttt{LIFT}\}, \phi\in\cA)$, \emph{order-2 variance-component reads} $Q_2$ for all $(\text{slot}, g, K)$ (Prop.~\ref{prop:order2}), and \emph{Wald reads} for all deletions (\texttt{PRUNE}).
    \State Run 200-draw unit-level multiplier bootstrap to obtain max-$T$ adjusted $p$-values across all order-1 coordinates.
    \State \textbf{Shortlist:} select top-4 tangent classes by $\widehat{\Delta\LS}_1$ with $p_{\mathrm{adj}}<0.10$ plus top-2 latent \texttt{RE} placements (and eligible \texttt{PRUNE} moves).
    \For{each shortlisted move $m$}
      \State Apply typed rewrite $P' \gets \mathrm{Apply}(P, m)$; jointly refit all parameters and variance components from nested warm start via float64 autodiff L-BFGS-B interleaved with Fellner--Schall updates ($|\Delta\log\lambda|<0.05$ or $\le 6$ updates).
      \State Evaluate unit-blocked 5-fold OOF log score $\hat L_D(P')$ on $D$; accept into $\mathcal{C}_d$ iff $\hat L_D(P') - \hat L_D(P) > 0.5\,\widehat{\mathrm{SE}}_D(P'-P)$.
    \EndFor
  \EndFor
  \State \textbf{if} $\mathcal{C}_d = \emptyset$ \textbf{then break}; set $\mathcal{B}_d \gets \mathrm{top}\text{-}B(\mathcal{C}_d)$ by $\hat L_D$ and record accepted moves in $\mathcal{H}$.
\EndFor
\State Use the best mean out-of-fold log score over rows as the reference. Among accepted fits within $0.5$ paired unit standard errors of this fit choose the one with the fewest effective parameters, breaking ties by mean score. Refit on $D$.
\State Test $\hat P^\star$ once on $G$ by Eq.~\eqref{eq:gate-3cl} at $\alpha=0.05$; deploy $\hat P^\star$ if admitted else $P^{(0)}$, and score on Lockbox $T$.
\end{algorithmic}
\end{algorithm}

At each step one reverse sweep gives the path Jacobians, the tangent space and the adjoint field. Order-1 reads are computed for every (node or occurrence, rewrite, atom) coordinate, order-2 reads for every (slot, index, kernel), and Wald reads for every deletion. A unit-level multiplier bootstrap with 200 draws gives max-$T$ adjusted $p$-values \citep{chernozhukov2013gaussian} over all order-1 coordinates at once.

The shortlist holds the four best tangent classes by predicted gain among those with adjusted $p<0.10$, plus the two best latent placements. Each candidate is refitted jointly, all parameters and variance components, from the nested warm start by L-BFGS-B on a float64 automatic-differentiation objective, with Fellner--Schall updates of the variance components until $|\Delta\log\lambda|<0.05$ or six updates. It is scored by unit-blocked five-fold out-of-fold log score on $D$. A candidate qualifies if it improves on its parent by more than half a standard error of the unit-level difference. We retain the best three qualifying programs and check the 3,600\,s time budget at the start of each of at most ten levels. The finalist is the best accepted program, with parsimony applied within half a standard error; it is refitted on $D$, gated once on $G$ and scored on $T$.

\krspw{} changes four parts of the search (Algorithm~\ref{alg:krspw}): the typed alphabet (Table~\ref{tab:typing}); the constrained fitter (Appendix~\ref{app:alm}) in place of the penalised fit; the face sweep, in which every read of Section~\ref{sec:reads} is computed with $M^{-1}$ replaced by $V_\cA=N(N^\top MN)^{-1}N^\top$, so the reads live on the face of the active rows; and the tie rule in Table~\ref{tab:repairs} (R5).

For the twelve leading candidates of each sweep the constraint relief of Theorem~\ref{thm:face}(ii) is computed, with $a$ obtained by finite differences ($10^{-4}$) of the rows in the new parameters of the applied child program, and the shortlist is re-ranked by the relieved gain. Acceptance remains by out-of-fold score.

\begin{algorithm}[!ht]
\caption{Constrained search and the graphical gate (\krspw)}\label{alg:krspw}
\scriptsize
\begin{algorithmic}[1]
\Require Splits $(D,G,T)$, SHA-256 frozen ledger $\mathcal{L}$ (zero numeric weights), base program $P^{(0)}$, unconstrained finalist $S_0$ from the development stage of Algorithm~\ref{alg:rspw}, before testing on $G$.
\State Parse $\mathcal{L}$ via \texttt{norm\_scope} (normalizing 17 predicates); extract active \emph{definitional}/\emph{established} assertions into typed alphabet $\cA_{\mathcal{L}}$ (Table~\ref{tab:typing}, Prop.~\ref{prop:typed}) and probe rows $c_q(\theta)\ge 0$ over 64 support + 64 world probes from $D$ (reverse-mode $\partial\eta/\partial x_j$, $\partial^2\eta/\partial x_j^2$, and discrete secants).
\State \textbf{Constrained ALM Fitter:} minimise $\mathcal{J}_{\mathrm{pen}}(\theta) + \frac{1}{2\rho}\sum_q[\max(0,\lambda_q-\rho c_q(\theta))^2-\lambda_q^2]$ via L-BFGS-B interleaved with Fellner--Schall updates ($\le 6$, $|\Delta\log\lambda|<0.05$); update $\lambda \gets \max(0,\lambda-\rho c(\theta))$, scale $\rho\gets 5\rho$ if max violation $>0.25\times$ previous, until violation $\le 10^{-6}$ (max 15 outer iterations). Fit $M_{0,K}$ at anchor.

\State Run the development stage of Algorithm~\ref{alg:rspw} with $\cA_{\mathcal L}$, constrained fits and $V_\cA=N(N^\top MN)^{-1}N^\top$. For the first 12 passing directions, where available, replace $C$ by $C-TA^+a$ and recompute the gain with the projected score $\tilde C_F^\top u$ and curvature $I_F$ (Theorem~\ref{thm:face}). Apply the $10^{-4}$-nat tie rule (R5).
\State Refit on $D$ with the functional constraints restricted to support probes. For each functional assertion compute $\LM_\kappa$ and its bootstrap mean $\bar d_\kappa$ and $p$-value ($150$ draws). Set $\tau_\kappa=(\LM_\kappa-2\bar d_\kappa)/(2n_D)$. For excluded features score the best allowed reintroduction ($200$ draws).
\State For binding assertions with $p_\kappa<0.05$ and $\tau_\kappa>0$, try splitting the scope, restricting it to the complement of the falsifier, then deactivating the assertion. For a structural exclusion allow one reintroduction if the best gain is positive and its adjusted $p<0.05$. Refit $S_K$ on $D$.
\State On $G$, assign initial weights $(1/2,1/2,0)$ to $(H_K,H_S^0,H_S^K)$ and recycle them as in Theorem~\ref{thm:fwer}. If $H_K$ rejects, deploy $S_K$ when $H_S^K$ rejects and $M_{0,K}$ otherwise. If $H_K$ does not reject, deploy $S_0$ when $H_S^0$ rejects and $M_0$ otherwise. The post hoc priority for $S_0$ over $M_{0,K}$ uses the same rejections (Section~\ref{app:gem-supp}).

\end{algorithmic}
\end{algorithm}

\begin{algorithm}[!ht]
\caption{Structural inference by deletion (\cert, no additional calls)}\label{alg:certify}
\scriptsize
\begin{algorithmic}[1]
\Require Accepted derivation $\mathcal{H} = (m_1,\dots,m_K)$ producing finalist $P$ on $D$, Gate split $G$ ($M_G$ units), level $\beta=0.05$, edit-dose threshold $\varepsilon=0.05$ nats, coverage target $\pi=0.80$.
\State \textbf{Law~W8 Provenance Replay:} replay $\mathcal{H}$ from $P^{(0)}$ recording creator step for every node, slot, latent effect, and global; compute causal closure $\mathrm{dep}(t)$ for each non-\texttt{PRUNE} step $t\in\{1,\dots,K\}$ (Table~\ref{tab:w8}, Lemma~\ref{lem:undo}).
\State \textbf{Structural Deletion Dictionary $\mathcal{D}$:} build $\{P^{(0)}, P, P_{\mathrm{G0}}\}$ together with $\Undo_t(P)$ ($t=1,\dots,K$) and class deletions $\Undo_C(P)$ ($C\in\{\mathrm{int},\mathrm{MUL},\mathrm{RE},\mathrm{WARP},\mathrm{SPLIT},\mathrm{LIFT},\mathrm{LLM}\}$) by deleting dependent steps latest-first and refitting on $D$; merge structural/numerical duplicates. (On \krspw{} tasks, $\mathcal{D}=\{P^{(0)},S_0,M_{0,K},S_K\}$.)
\State \textbf{$D$-OOF Hedged Reference:} compute $D$-OOF simplex optimum $\hat w_D$ and set $q_D^\star = 0.98 f_{\hat w_D} + 0.02 f_0$ (strictly $D$-measurable).
\State \textbf{Mechanism~1 (Simultaneous Simplex Lower Bounds, Thm.~\ref{thm:region} \& Prop.~\ref{prop:dual}):} define log e-process $\Phi(w)=\sum_{u\in G}\log\langle q_D^\star/f_w\rangle_u$ and $\tau=\log(1/\beta)$. For every query $J\subseteq\mathcal{D}$:
  \Statex \hspace{1.4em} Compute $L_J^{\mathrm{cert}} = \max\{L_J^{(\mathrm{a})}, L_J^{(\mathrm{b})}, L_J^{(\mathrm{c})}\}$ using closed-form gradients $\nabla\Phi$ only: (a) Frank--Wolfe vertex lower bound; (b) multi-cut supporting hyperplane LP dual; (c) bisection with \emph{witnessed} feasible upper point $s_{\mathrm{hi}}>s_{\mathrm{lo}}$ (Prop.~\ref{prop:dual}(c)). Certify $J$ iff $L_J^{\mathrm{cert}}>0$.
\State \textbf{Admission by the e-value (Prop.~\ref{prop:coherence}):} commit iff anchor vertex $e_0\notin C_\beta \iff \Phi(e_0)>\log(1/\beta)$, sharing exact $G$ evidence with all $L_J^{\mathrm{cert}}$ at the same error level.
\State \textbf{Mechanism~2 (Wilks Prefix Edit-Dose Tolerance Limits, Prop.~\ref{prop:wilks}):} for each unit $u\in G$, bisect (32 halvings) to find maximal $R_u\in[1-e^{-\varepsilon},1]$ such that unit-$u$ loss degradation along the derivation-prefix convex hull stays $\le \varepsilon$; return order statistic $R_{(k^\ast)}$ where $k^\ast = \max\{k : \Prob(\mathrm{Bin}(M_G,1-\pi)\ge k)\ge 1-\beta\}$ (if feasible).
\end{algorithmic}
\end{algorithm}

\subsection{Admissible rewrites}\label{app:rewrites}

Table~\ref{tab:rewrites} catalogs all eight closed typed rewrites of \rspw{} together with their local perturbations, adjoint tangents, diagnostic score types, and the classical specification tests related to each $(\text{node},\text{rewrite})$ pair. An expansion nests its parent at a known parameter value (W1). The result is again a typed program, so the same sweep applies after each edit (W2). The compiler fixes the fitting rules and the allowed constants (W3--W4), scores first-order edits by tangent class and counts equivalent candidates once (W5--W6). Atoms use standardized covariates and cuts use quantiles on $D$ (W7). Table~\ref{tab:w8} gives the anchors for structural deletion (W8).

\begin{table}[!ht]
\centering
\caption{\textbf{Rewrites and associated specification tests.} A rewrite acts on a node $v$ or occurrence $o$. Table~\ref{tab:w8} gives its anchors and deletion rule.}\label{tab:rewrites}
\vspace{0.15em}
\adjustbox{max width=\textwidth}{\scriptsize
\setlength{\tabcolsep}{3.8pt}
\begin{tabular}{@{}lllll@{}}
\toprule
Rewrite & Action on $P$ & Tangent $t_\rho$ & Read & Related test or method \\
\midrule
\texttt{ADD}$(v,\phi)$ & Sum $v$ gains $+\tau\phi$ & $J_v\phi$ & Order 1 & Omitted vars (loc); Breusch--Pagan (scale) \\
\texttt{MUL}$(o,\phi)$ & $h\leftarrow h(1+\tau\phi)$ at $o$ & $J_o h\phi$ & Order 1 & Interior modulation; Tukey 1-df \\
\texttt{WARP}$(o,g)$ & $h\leftarrow g_\tau(h)$ (power/sat.) & $J_o\,\partial_\tau g_\tau(h)|_0$ & Order 1 & RESET/Pregibon (root); Box--Tidwell (leaf) \\
\texttt{SPLIT}$(v,c)$ & $\beta_v\leftarrow\beta_v+\tau\ind\{c>0\}$ & $\partial_{\beta_v}\eta\,\ind\{c>0\}$ & Order 1 (sup) & Andrews / MOB regime split \\
\texttt{SOURCE}$(\phi)$ & Log-link $\mu\leftarrow\mu+\tau e^\phi$ & $e^{\phi-\eta}$ & Order 1 & Additive log-link source component \\
\texttt{LIFT} & Gauss.$\to t$, Pois.$\to$NB2 & Score of $1/\nu$ or $1/\theta$ & Order 1 (bdy) & Dean--Lawless (Poisson) \\
\texttt{RE}$(v,g,K)$ & $h_v\leftarrow h_v+b_{g(i)},\,b\sim\mathcal{N}(0,\tau K)$ & None (mean 0) & Order 2 & Variance components, heterogeneity \\
\texttt{PRUNE}$(v,k)$ & Delete term $k$ of sum $v$ & --- & Wald & Backward term contraction \\
\bottomrule
\end{tabular}}
\end{table}

The location of an edit determines its tangent. The inverse operation matters when constructing the deletion dictionary.
\begin{itemize}[leftmargin=1.35em,itemsep=1.5pt,topsep=2pt]
  \item \textbf{\texttt{ADD}$(v,\phi)$ (Additive node expansion).} Appends a new weighted slot $+\tau\phi(x)$ to any sum node $v$ across any channel (location, log-scale, or shape), where $\phi$ is drawn either from the typed deterministic alphabet or from closed-form LLM-proposed atoms in \rspllm{}. Its path-modulated tangent is $t_\rho(x)=J_v(x)\phi(x)$, evaluated by the order-1 score~\eqref{eq:read}. Applied to the location root ($J_v\equiv 1$), \texttt{ADD} recovers classical omitted-variable score tests; at the log-scale root in Gaussian regression, it gives the score direction of the Breusch--Pagan test \citep{breusch1979simple}; applied to an interior sum inside a product or warp, it avoids the attenuation and interaction blindness of outer residual probes (Theorem~\ref{thm:sep}). Under Law~W8, deletion removes the appended slot(s).
  \item \textbf{\texttt{MUL}$(o,\phi)$ (Multiplicative interior modulation).} Wraps a specific occurrence $o$ of node $h$ as $h\leftarrow h(1+\tau\phi(x))$, creating a multiplicative factor parameterized at $\tau=0$ with tangent $t_\rho(x)=J_o(x)h(x)\phi(x)$ ranked by~\eqref{eq:read}. This operator introduces structured interactions and parametric sharing (for example, wrapping an entire sum plus latent effect in an exponential decay factor, or modulating a sub-expression by an LLM-proposed physical term) using $q(m-1)+1$ parameters rather than an $m^q$ tensor basis (Proposition~\ref{prop:share}). The product of fitted row and column effects in Tukey's one-degree-of-freedom test \citep{tukey1949one} is a classical example of such a direction. Law~W8 deletion unwraps the node back to its first child.
  \item \textbf{\texttt{WARP}$(o,g)$ (Smooth nonlinear transformation).} Replaces an occurrence $o$ of value $h$ by a smooth one-parameter deformation $g_\tau(h)$ satisfying $g_0(h)=h$ (such as power or saturating warps), yielding tangent $t_\rho(x)=J_o(x)\,\partial_\tau g_\tau(h(x))|_0$ evaluated by~\eqref{eq:read}. At the root, powers of the fitted mean give RESET directions \citep{ramsey1969tests} and perturbations of the link give goodness-of-link tests \citep{pregibon1980goodness}. A power warp at a positive covariate leaf gives the Box--Tidwell direction $x\log x$ \citep{box1962transformation}. At an interior node, \texttt{WARP} acts on a composite predictor. Law~W8 deletion unwraps $g_\tau$ back to its input child.
  \item \textbf{\texttt{SPLIT}$(v,c)$ (Regime parameter split).} Duplicates the terms of a sum node $v$ gated by an indicator condition $\ind\{c(x)>0\}$ (ordered across candidate cutpoints by score under R4, Table~\ref{tab:repairs}), perturbing coefficients $\beta_v\leftarrow\beta_v+\tau\ind\{c>0\}$ with tangent $t_\rho(x)=\partial_{\beta_v}\eta(x)\,\ind\{c(x)>0\}$. The cutpoint is identified only under the alternative. We maximize the order-1 score over candidate thresholds, as in tests for an unknown change point \citep{andrews1993tests}. Model-based recursive partitioning also uses parameter instability to select splits \citep{zeileis2008model}. Law~W8 tracks all copied terms as dependent children so structural undo removes the appended regime copies.
  \item \textbf{\texttt{SOURCE}$(\phi)$ (Additive source on a log-link response).} For log-link count or positive-mean models ($\mu=e^\eta$), adds a positive additive source component on the mean scale, $\mu\leftarrow\mu+\tau e^{\phi(x)}$, corresponding to $\eta_\tau=\log(e^\eta+\tau e^\phi)$ with exact tangent $t_\rho(x)=\partial_\tau\eta_\tau|_0=e^{\phi(x)-\eta(x)}$ ranked by~\eqref{eq:read}. This captures multi-source additive rates (such as superposed physical or demand processes) that are awkward to express multiplicatively on the log-link scale, while unwrapping to its first child under Law~W8.
  \item \textbf{\texttt{LIFT} (Distributional family elevation).} Expands the response family $\cF$ to a strictly nesting heavy-tailed or overdispersed generalization---Gaussian to Student-$t$ (indexed by inverse degrees of freedom $1/\nu\ge 0$) or Poisson to Negative Binomial NB2 (indexed by inverse dispersion $1/\theta\ge 0$). Because the baseline lies on the boundary $1/\nu=0$ or $1/\theta=0$, \texttt{LIFT} is ranked by a one-sided boundary order-1 score. For Poisson to NB2 this is a score for extra-Poisson variation \citep{dean1989tests}. Under Law~W8, deletion reverts the family and drops its global tail/dispersion parameter.
  \item \textbf{\texttt{RE}$(v,g,K)$ (Unified latent-Gaussian placement).} Adds a mean-zero Gaussian random vector $b_{g(i)}$ with $b\sim\mathcal{N}(0,\tau K)$ at any slot or node $v$ for index map $g$ and fixed covariance/penalty kernel $K$---where $K=I$ yields i.i.d.\ random effects and first/second-difference or cyclic penalties yield penalized B-splines or 2D latent cells. Because $\E[b]=0$, the first-order tangent vanishes and placement is ranked by the quadratic order-2 score $Q_2(v,g,K)$ in~\eqref{eq:read2} (Proposition~\ref{prop:order2}; calibrated by unit multiplier bootstrap). Related tests concern zero variance components in generalized linear mixed models \citep{lin1997variance} and neglected parameter heterogeneity \citep{chesher1984testing}. At internal nodes the score ranks random amplitudes against random rates before fitting a nonlinear mixed model \citep{lindstrom1990nonlinear}. Variance components are refitted via Fellner--Schall updates \citep{wood2017fellner}, and Law~W8 removes the latent slot on undo.
  \item \textbf{\texttt{PRUNE}$(v,k)$ (Backward term contraction).} Removes an existing term $k$ from a sum node $v$, prioritized via a backward Wald statistic on the fitted coefficient and retained when out-of-fold score improves or stays parsimonious. \texttt{PRUNE} simplifies intermediate derivations (preventing redundant collinear slots after wrapping or splitting) and is excluded from \cert{} step certification because it is a contraction rather than an added structural claim (Table~\ref{tab:w8}).
\end{itemize}

\subsection{Measurement types}\label{app:typing}
The ledger restricts the atoms available at each node before the search ranks any edits. Table~\ref{tab:typing} gives the admissible transformations and the corresponding spans used in Proposition~\ref{prop:typed}.

\begin{table}[!htbp]
\centering
\caption{Selected atom signatures of \krspw{} and their behavior under admissible changes of units. Untyped columns retain the \rspw{} alphabet.}\label{tab:typing}
\small
\begin{tabular}{@{}p{0.33\linewidth}p{0.24\linewidth}p{0.36\linewidth}@{}}
\toprule
Atom & Admissible on & Why the span is closed under the type's maps \\
\midrule
$\mathrm{id}$, $\mathrm{sq}$, hinge and step at $D$-quantiles, $\exp(rz)$ & \texttt{INTERVAL}, \texttt{RATIO}, \texttt{COUNT}, \texttt{PROPORTION} & $z=(x-\bar x)/s$ is invariant under $x\mapsto ax+b$, $a>0$; quantiles are equivariant \\
$\log x$ ($x>0$) & \texttt{RATIO}, \texttt{COUNT} & $\log(ax)=\log a+\log x$; the constant is absorbed \\
Power warp $x^b$ ($x>0$) & \texttt{RATIO} & $(ax)^b=a^bx^b$; absorbed by the coefficient \\
$\sin,\cos(2\pi kx/P)$, $k\le3$ & \texttt{CYCLIC}$(P)$ only & A shift rotates the pair within its span \\
Level indicator, index latent & \texttt{ORDINAL}, \texttt{BINARY}, \texttt{NOMINAL} & Depends only on level identity \\
Ratio $x_a/x_b$ in a transcendental node & \texttt{RATIO}, equal units & Dimensionless under a joint rescaling \\
Product $x_ax_b$ & Not \texttt{CYCLIC}; not if \texttt{additive}$(a,b)$ & Standardised product \\
\bottomrule
\end{tabular}
\end{table}

\subsection{Ledgers, constraints and the augmented Lagrangian solver}\label{app:alm}

\paragraph{Assertion scope.} We use the depth-zero ledgers (Appendix~\ref{app:v3-kengine}). We wrote each ledger from documentation before examining $G$ or $T$. Each Block~2 output records the SHA-256 digest of the corresponding file. We activate an assertion if its tier is \emph{definitional} or \emph{established} (the tier supplies no numerical weight). Expansion assertions (\texttt{ratio}, \texttt{log\_scale}, \texttt{periodic}$(P)$, \texttt{threshold}$(c)$, \texttt{conditional\_effect}, \texttt{symbolic}) add typed atoms to the alphabet, never constraints.

Seventeen predicates had the form \texttt{\{var, op, value\}}. In the original implementation, \texttt{evaluate\_scope\_mask} recognized only \texttt{le/lt/ge/gt/eq/in}, applying those 17 assertions everywhere. \krspw{} repairs this via \texttt{norm\_scope} in \texttt{rsp\_w\_v35/kspec.py} so all stated scopes are honoured.

\paragraph{Probe Rows.} Functional rows are evaluated at V3's probe bank, built from $D$ only with V3's seed:
64 support probes and 64 world probes. Derivative rows at continuous columns are reverse-mode derivatives of the
program graph with respect to the raw probe coordinates; penalised smooths use a differentiable B-spline basis, and
knowledge and language-model atoms are compiled from the expression grammar to differentiable operations. On a
column with discrete levels, monotone, unimodal and ordered-category assertions use secant rows between consecutive
levels at up to 24 probes of each source. Calibration C5 compares every derivative and curvature row with difference
quotients (Table~\ref{tab:calib}).

\paragraph{Augmented Lagrangian.} We use L-BFGS-B to minimize the penalized objective over the same parameters as in \rspw{}, with the additional term
\[
 (2\rho)^{-1}\sum_q\{\max(0,\lambda_q-\rho c_q(\theta))^2-\lambda_q^2\}.
\]
We then update $\lambda\leftarrow\max(0,\lambda-\rho c(\theta))$. The penalty starts at $\rho=\max(10,n)$ and is multiplied by five whenever the maximal violation has not fallen below a quarter
of its previous value. There are at most 15 outer iterations; the loop stops when the maximal violation is at most
$10^{-6}$ after at least two iterations and the variance components have settled. Fellner--Schall updates are
interleaved with the first outer iterations under \rspw's rule (log change below $0.05$, at most six; R8, Table~\ref{tab:repairs}). Multipliers are warm-started from the last fit on the same data. On the full $D$ the multipliers, row values and convergence record are attached to the program, and the face reads and K-reads use them.

\paragraph{Release and repair.}
We refit the program once with all functional assertions restricted to support probes. For each assertion the release statistic holds the other active rows fixed. The quadratic program is solved again in each of $150$ parametric bootstrap draws. We use the bootstrap mean and the upper-tail probability with one added to both the count and denominator. A sum of multipliers at most $10^{-8}$ is treated as zero. Assertions without support rows are untestable. We process contradictions in decreasing order of $\tau_\kappa$, using the tension field to localize a split. We take the first scope change that removes the contradiction and never reverse an assertion.

For expansion, we take a basis of the null space by singular value decomposition and compute $a$ by centered differences of step $10^{-4}$. Dependent rows can occur on a probe grid. The numerical projection then uses a pseudoinverse. The regularity conditions of Theorem~\ref{thm:face} concern a regular face and need not hold for every numerical fit.

\subsection{Law~W8 and the deletion dictionary}\label{app:w8}

\begin{table}[!htbp]
\centering
\caption{Law~W8. Anchors and structural deletion by rewrite (Lemma~\ref{lem:undo}).}\label{tab:w8}
\small
\begin{tabular}{@{}l>{\raggedright\arraybackslash}p{0.33\linewidth}>{\raggedright\arraybackslash}p{0.36\linewidth}@{}}
\toprule
Rewrite & Anchors (what it acts on) & Structural deletion \\
\midrule
\texttt{ADD}$(v,\phi)$ & Target sum $v$ & Remove the appended slots \\
\texttt{SPLIT}$(v,c)$ & Target sum $v$ & Remove the appended copies \\
\texttt{MUL}$(o,\phi)$, \texttt{WARP}$(o,g)$ & Wrapped occurrence, its parent and slot & Replace the wrapper by its first child \\
\texttt{SOURCE} & Wrapped root & Replace the wrapper by its first child \\
\texttt{RE}$(v,g,K)$ & Latent slot at $v$ & Remove the latent effect \\
\texttt{LIFT} & Family & Revert ($t\to$ Gaussian, NB2 $\to$ Poisson) and drop the global \\
\texttt{PRUNE} & Pruned slot & None (not certified) \\
\bottomrule
\end{tabular}
\end{table}

The replay records, for every node, slot, latent effect and global, the step that created it. $\Undo_t$ deletes the
members of $\mathrm{dep}(t)$ latest first and refits on $D$; parameters of removed parts are frozen at zero. Calibration C4 (Table~\ref{tab:calib}) checks every deletion against a replay of the derivation with the dependent steps omitted.

\subsection{Computation of certificates}\label{app:certify}

\paragraph{Dictionary and Reference.} Members are fitted on $D$. Their out-of-fold log densities on $D$ give the
reference weights $\hat w_D$, the unit-averaged out-of-fold optimum on the simplex, hedged by $0.02$ toward the anchor;
their full-$D$ fits give the log densities on $G$ and $T$. Structural and numerical duplicates are merged. On \krspw{}
tasks the dictionary is $\{P^{(0)},S_0,M_{0,K},S_K\}$.

\paragraph{Mechanism~1.} $\beta=0.05$. For each query $J$ the reported $L_J$ is the largest of the three bounds of
Proposition~\ref{prop:dual}, each computed from closed-form gradients of $\log\bar E_G$; a solver is used only to
propose points, never to certify. The e-gate commits iff the anchor vertex lies outside $C_\beta$. $T$-consistency of a
certified group means that the $T$-optimal weights put at least $L_J$ on $J$.

\paragraph{Mechanism~2.} $\varepsilon=0.05$ nats and $\pi=0.80$. $R_u$ is computed by bisection on $t$ (32 halvings) for each unit;
the floor is $1-e^{-0.05}=0.049$. The certificate is the order statistic $R_{(k^\ast)}$ of
Proposition~\ref{prop:wilks}; its realised coverage on $T$ is reported.

\paragraph{Laplace Check.} For Gaussian finalists, the $T$ log score of the Laplace predictive
$\mathcal{N}(\mu(x),\sigma^2(x)+t(x)^\top M^{-1}t(x))$, with $t$ the location tangent and $M$ the Gauss--Newton matrix plus
penalty on $D$, is compared with that of the plug-in density (descriptive).

\subsection{Language-model inputs and replication}\label{app:llm}

\rspllm{} is invoked identically to Block~1: the same prompt, two calls of at most eight closed-form atoms each,
one frozen model at high reasoning effort, a SHA-256 response cache, and a prompt check before every call. The
check uses Block~1's global list of forbidden strings plus the task identifier, the data set identifier and
V3's task identifier. Only the run directory, cache directory and cache keys differ, so no reply from Block~1 is
reused. The block runs in five rounds: R0, \rspbase{} on every data set and the task cards ($D$ only); R1, the
first call on every task; R2, the reads of the first atoms at \rspbase{}'s finalist; R3, the second call with that
feedback; R4, the registered compiler rerun from the anchor with the alphabet extended by every valid atom of both
calls, gated once on $G$ and scored on $T$. The task card of an E3 world carries the condition's column names and no free-text description, so Block~4 tests names only.

\paragraph{Replication with \SuppModel.}
We repeated the two-call search in Block~1, the unmarked \texttt{E3} condition in Block~4 and the \rspllm{}+ study in Appendix~\ref{app:lplus}. The replication (\texttt{rsp\_w\_gemini\_supp/}) used separate directories. The two models received the same task prompts and used the same parser and the \texttt{high} reasoning setting. Their system prompts and accounting for reasoning tokens differ.

Each \SuppModel{} call used Antigravity CLI (\texttt{agy} v1.5.28) in an empty temporary directory. Temporary \texttt{--settings} disabled access outside that directory, slash commands, command execution, file reads and writes, and MCP. We used \texttt{--output-format stream-json}, checked that \texttt{tool\_steps == 0}, filtered each prompt before transmission and indexed the cache by SHA-256. There were \SuppGemToolSteps{} tool steps in \SuppGemCalls{} calls and \SuppGemLeaks{} leakage flags in transmitted prompts.

The cached prefix for \texttt{gpt-6.2-astra} was about $15$ thousand tokens. The replication used the following numbers of tokens in millions, \SuppGemInTokM{} input, \SuppGemThinkTokM{} reasoning and \SuppGemVisOutTokM{} visible output. A call averaged $50.3$ thousand tokens and $141$ seconds ($228$ seconds for \texttt{E3}). Reasoning accounted for $33.2$ thousand tokens per call, or $98.0\%$ of output. The mean deployed scores on the real data differed by $0.0004$ nats. This comparison does not isolate the effect of reasoning effort.

\section{Experimental design and calibration}\label{app:protocol}

\subsection{Registration and comparison methods}\label{app:registration}
We used simulated samples first to check the score calculations and error rates without language-model calls. We then fixed the comparisons on the benchmark tasks. The two sets of results serve different purposes. For example, the attenuation slope $\KdSlope$ concerns the approximation $1/(1+\CV^2)$, whereas H1 and H2 compare the programs obtained after refitting and selection.

Block~1 (\rspbase{}, \rspllm{}) and Blocks~2--4 (\krspw, \cert, \texttt{E6}/\texttt{E3}) were pre-registered sequentially before generating registered outputs: each stage froze code SHA-256 manifests, split seeds, rival configurations, cost cards, and $1.5\times$ circuit breakers prior to Lockbox-$T$ execution. Block~1 tests a fixed sequence (H1--H5, one-sided $\alpha=0.05$, $90\%$ $t$-CIs); Blocks~2--4 test three Holm-corrected primaries (P1--P3, one-sided $\alpha=0.05$, $95\%$ $t$-CIs, Clopper--Pearson rate CIs). Before Blocks~2--4 registration, smoke runs touched $15/168$ Block~2 tasks, $4$ Block~3 tasks, $2$ \texttt{E6} pairs, and $1$ \texttt{E3} seed for timing/error checks only; all were re-executed from scratch in fresh directories with fresh caches.

\paragraph{Additive models.}
For \texttt{mgcv} we used REML with \texttt{select=TRUE}, $k=8$ ($5$ for $p>20$), pairwise \texttt{ti} smooths on the four columns most strongly associated with $y$, and \texttt{gaulss}, \texttt{nb()} or \texttt{binomial}. For \texttt{GAMLSS} we used \texttt{pb()} on the six leading columns, choosing between Normal and $t$ by GAIC for continuous outcomes and using NBI or BI otherwise. Both \texttt{mboost} and noncyclic \texttt{gamboostLSS} (for boosting GAMLSS, see \citealp{mayr2012generalized}) used \texttt{bbs(df=4)} or \texttt{bols} with $\nu=0.1$. Unit-level cross-validation selected \texttt{mstop} up to $2{,}000$.

\paragraph{Tree ensembles.}
We used the defaults for \texttt{EBM}, choosing NB2 if its out-of-fold score was higher. For Gaussian scale we fitted a second EBM to the logarithm of the squared out-of-fold residuals. For \texttt{CatBoost-Cal} we used \texttt{RMSEWithUncertainty} with out-of-fold Student-$t$ calibration, \texttt{Logloss} for binary outcomes and \texttt{Poisson} with NB2 dispersion $\theta$ for counts. Fivefold unit-level cross-validation selected \texttt{depth} in $\{4,6,8\}$ and \texttt{l2\_leaf\_reg} in $\{1,5\}$. Both \texttt{CatBoost-Cal} and \texttt{XGB-Cal} used the same single comparison on $G$.

\paragraph{Coding agent.}
The first six turns allowed exploration on $D$, with at most $3{,}000$ characters of standard output per turn. The seventh requested a parametric module. We allowed one repair and checked reproducibility in two processes to tolerance $10^{-6}$.

\subsection{Calibration and controls for Block~1}\label{app:b1-stage0}

The three calibration experiments address null rejection, power against interactions and the beam width used in the search. We fixed the width at $B=3$. We report the registered controls separately since they also involve the language-model arms.

\begin{itemize}[leftmargin=1.35em,itemsep=1.5pt,topsep=2pt]
  \item \textbf{Null calibration (S0-1).} Each family had $400$ samples of $2{,}000$ observations in $100$ units. Order-1 familywise rejection at nominal $0.05$ was \SZeroOneGaussianOOne{} (Gaussian), \SZeroOnePoissonOOne{} (Poisson), and \SZeroOneBernoulliOOne{} (logistic), all below the $0.08$ ceiling. The order-2 multiplier rates were \SZeroOneGaussianOTwoMult{}, \SZeroOnePoissonOTwoMult{}, and \SZeroOneBernoulliOTwoMult{} (parametric arm: \SZeroOneGaussianOTwoParam{}, \SZeroOnePoissonOTwoParam{}, \SZeroOneBernoulliOTwoParam{}).
  \item \textbf{Attenuation and pure interactions (S0-2, Table~\ref{tab:b1-s02}).} The $54$ cells gave \KdNPoints{} pairs of predicted and observed attenuation ratios across orders one and two (prediction $\ge 0.05$, positive finite estimate). The log--log slope of observed on predicted attenuation was \KdSlope{} (s.e.~\KdSlopeSE), and refitted gain tracked Proposition~\ref{prop:gain} ($R^2=\KdGainRsqGaussian$ Gaussian, \KdGainRsqPoisson{} Poisson, \KdGainRsqBernoulli{} logistic). For pure interactions at $\lambda=13$ the Gaussian outer test using both orders rejected in $0.085$ of $200$ runs, above the $0.08$ cutoff. With $1{,}000$ fresh runs per family the outer rejection rates were (\KcRerunGaussianBat/\KcRerunGaussianBatpair{} Gauss., \KcRerunPoissonBat/\KcRerunPoissonBatpair{} Pois., \KcRerunBernoulliBat/\KcRerunBernoulliBatpair{} Bern.) while node reads reached \KcRerunGaussianNode/\KcRerunPoissonNode/\KcRerunBernoulliNode.
  \item \textbf{Compositional designs (S0-3, Table~\ref{tab:b1-stage0}).} Across the $10$ C-worlds, \rspbase{} exceeded \texttt{G0} by \SZeroGTwoMinusGZero{} [\SZeroGTwoMinusGZeroLo, \SZeroGTwoMinusGZeroHi], had median normalized gain \SZeroMedianNgCO{}, committed \SZeroNullCommits/\SZeroNullTasks{} on nulls, and was within $0.05$ nats of Oracle on \SZeroGFourFrac{} of structurally recovered tasks. The largest gains from interior edits occurred on \texttt{C7} ($+0.519$), \texttt{C8} ($+0.249$), and \texttt{C10} ($+0.236$).
\end{itemize}

\paragraph{Registered controls.}
The labels P1--P4 here refer to Block~1 only. (P1)~On anonymous $S$, \rspllm{}$-$\rspbase{} was TOST-equivalent within $\pm 0.05$ nats (\POneMean{} [\POneLo, \POneHi]), whereas on named $R$ atoms entered \DescLTasksAtomR/\DescLTasksR{} derivations (\DescLDiffRAtom, $n=\DescLDiffRAtomN$, used vs.\ \DescLDiffRNoAtom, $n=\DescLDiffRNoAtomN$, unused). (P2)~On in-battery A-worlds, \rspbase{}$-$\texttt{G0} was \PTwoAOne{} and \PTwoATwo{} (inside $\pm 0.02$). (P3)~We observed $0/\PThreeNNull$ null false commits across every gated arm.

(P4)~On two adversarial X-worlds designed to favor rivals, \rspbase{} scored above \texttt{G1}/\texttt{G0} (X1 \PFourXOneGTwo{} vs.\ \PFourXOneGOne/\PFourXOneGZero; X2 \PFourXTwoGTwo{} vs.\ \PFourXTwoGOne/\PFourXTwoGZero); on the two data sets selected to favor tree ensembles (\texttt{real\_superconductivity} $p=81$, \texttt{post26\_nyc\_ozone}), \texttt{XGB-Cal} beat \rspbase{} as predicted.

On Gaussian-location units alone ($n=\ExtraHFivegaussianunitsN$), \rspbase{}$-$\texttt{PATCH} was \ExtraHFivegaussianunits{} [\ExtraHFivegaussianunitsLo, \ExtraHFivegaussianunitsHi] (\GOneMinusPatchS{} for \texttt{G1}$-$\texttt{PATCH} at fixed alphabet).

\begin{table}[!ht]
\centering
\caption{Block~1 calibration (S0-2). Attenuation (Theorem~\ref{thm:sep}) and rejection rates at $\lambda=13$ over $200$ repetitions per cell.}\label{tab:b1-s02}
{\scriptsize
\setlength{\tabcolsep}{3.4pt}
\adjustbox{max width=\textwidth}{%
\begin{tabular}{@{}l|ccc|ccc|ccc@{}}
\toprule
 & \multicolumn{3}{c|}{\textbf{Gaussian}} & \multicolumn{3}{c|}{\textbf{Bernoulli}} & \multicolumn{3}{c}{\textbf{Poisson}} \\
Co-factor & $\rho_1$ / $\hat\rho_1$ & Node Pwr & Out.\ (O1 / O1,2) & $\rho_1$ / $\hat\rho_1$ & Node Pwr & Out.\ (O1 / O1,2) & $\rho_1$ / $\hat\rho_1$ & Node Pwr & Out.\ (O1 / O1,2) \\
\midrule
\texttt{cv0} & $1.000$ / $1.003$ & $0.93$ & $0.72$ / $0.69$ & $1.000$ / $1.012$ & $0.95$ & $0.70$ / $0.67$ & $1.000$ / $1.002$ & $0.92$ & $0.72$ / $0.68$ \\
\texttt{cv0.5} & $0.801$ / $0.806$ & $0.94$ & $0.55$ / $0.53$ & $0.796$ / $0.807$ & $0.90$ & $0.56$ / $0.54$ & $0.811$ / $0.804$ & $0.94$ & $0.62$ / $0.61$ \\
\texttt{cv1} & $0.500$ / $0.507$ & $0.92$ & $0.36$ / $0.51$ & $0.476$ / $0.463$ & $0.95$ & $0.32$ / $0.38$ & $0.561$ / $0.602$ & $0.94$ & $0.43$ / $0.53$ \\
\texttt{cv2} & $0.197$ / $0.193$ & $0.94$ & $0.10$ / $0.47$ & $0.152$ / $0.170$ & $0.95$ & $0.10$ / $0.46$ & $0.363$ / $0.386$ & $0.94$ & $0.23$ / $0.54$ \\
\texttt{centred} & $0.000$ / $-0.005$ & $0.95$ & $0.05$ / $0.56$ & $0.000$ / $0.006$ & $0.97$ & $0.05$ / $0.58$ & $0.000$ / $0.006$ & $0.91$ & $0.04$ / $0.53$ \\
\texttt{pure} & $0.000$ / $0.003$ & $\mathbf{0.96}$ & $\mathbf{0.04}$ / $\mathbf{0.09}$ & $0.000$ / $-0.004$ & $\mathbf{0.97}$ & $\mathbf{0.04}$ / $\mathbf{0.06}$ & $0.000$ / $-0.002$ & $\mathbf{0.94}$ & $\mathbf{0.06}$ / $\mathbf{0.04}$ \\
\bottomrule
\end{tabular}}}
\end{table}

\begin{table}[!ht]
\centering
\caption{Block~1 calibration (S0-3). Normalized gains averaged over two seeds per design. Decision G-1 used \rspbase{} (beam width three) minus G1.}\label{tab:b1-stage0}
\adjustbox{max width=\textwidth}{
{\scriptsize
\begin{tabular}{l r r r r r r r}
\toprule
 & & & \multicolumn{2}{c}{\rspbase{}} & & & \\
\cmidrule(lr){4-5}
C-world & G0 & G1 & Beam 1 & Beam 3 & XGB-Cal & DistBoost & \rspbase{} $-$ G1 \\
\midrule
C1 & +0.535 & +0.982 & +0.981 & +0.976 & +0.477 & +0.639 & -0.006 \\
C2 & +0.818 & +0.902 & +0.874 & +0.874 & +0.657 & +0.540 & -0.028 \\
C3 & +0.887 & +0.998 & +0.990 & +0.989 & +0.858 & +0.884 & -0.009 \\
C4 & +0.587 & +0.978 & +0.936 & +0.989 & +0.258 & +0.381 & +0.011 \\
C5 & +0.910 & +0.966 & +0.974 & +0.975 & +0.934 & +0.669 & +0.009 \\
C6 & +0.924 & +0.977 & +1.021 & +1.021 & +0.701 & +0.636 & +0.044 \\
C7 & +0.334 & +0.479 & +0.994 & +0.998 & +0.673 & +0.639 & +0.519 \\
C8 & +0.601 & +0.671 & +0.874 & +0.920 & +0.571 & +0.634 & +0.249 \\
C9 & +0.817 & +0.996 & +1.039 & +1.033 & +0.991 & +0.862 & +0.038 \\
C10 & +0.756 & +0.682 & +0.918 & +0.918 & +0.664 & +0.638 & +0.236 \\
\bottomrule
\end{tabular}
}
}
\end{table}

\subsection{Calibration for Blocks~2--4}\label{app:calibration}
Table~\ref{tab:calib} reports all nine checks. The $64$-state enumeration gives maximum noncoverage $\CalTwoMaxPout$ for the mixture region. Structural deletion agreed with replay on \CalFourOK{} of \CalFourSets{} sets. The estimated familywise error rate under the adverse configuration was \CalSevenAdvGraph{} for the graphical procedure and \CalSevenAdvVThree{} for the earlier two-step procedure. These checks supplement the conditional arguments in Appendix~\ref{app:proofs}.

\begin{table}[!ht]
\centering
\caption{Calibration before registration, with no language-model calls (\CalAllPass).}\label{tab:calib}
\scriptsize
\begin{tabular}{@{}p{0.05\linewidth}p{0.44\linewidth}p{0.45\linewidth}@{}}
\toprule
ID & Check & Result \\
\midrule
C1 & $\Phi$, $\nabla\Phi$ and $L_J$ vs.\ brute-force simplex grid (\CalOneConfigs{} configs) &
\CalOneViol{} violations in \CalOneChecks{} bounds; $|\Phi-\Phi_{\rm grid}|\le\CalOnePhiErr$; max grid gap \CalOneGapMax \\
C2 & Exact 64-state clustered enumeration (\CalTwoConfigs{} configs, adversarial $q$) &
$\max\Pr(w^\star\notin C_\beta)=\CalTwoMaxPout\le0.05$; $\max\E e-1=\CalTwoMaxEExcess$ \\
C3 & Unclipped densities of every family integrate to one & Largest error $\CalThreeMaxErr$ \\
C4 & Structural undo equals replay without dependent steps (Lemma~\ref{lem:undo}, \CalFourTasks{} tasks) &
\CalFourOK/\CalFourSets{} deletion sets agree; $0$ skipped \\
C5 & Reverse-mode d1/d2 rows vs.\ difference quotients; ALM feasibility (\CalFiveALMTasks{} anchors, $164$ KKT checks) &
\CalFiveADRows{} rows: max err $\CalFiveADMaxDOne$ (d1), $\CalFiveADMaxDTwo$ (d2), \CalFiveADKink{} near-kinks; max viol.\ $\CalFiveALMMaxViol$ \\
C6 & False contradictions of K-reads (\CalSixTasks{} null tasks, true ledgers) &
\CalSixContra/\CalSixTested{} (upper bound \CalSixCPHi; V3: \CalSixVThree) \\
C7 & Gate FWER under adversarial draws (\CalSevenAdvN) and \CalSevenCells{} unit-level cells &
Legacy two-step \CalSevenAdvVThree, graphical \CalSevenAdvGraph; unit level $\le \CalSevenUnitMaxGraph$ \\
C8 & Clustered substitutability (\CalEightWorlds{} worlds in \CalEightCells{} cells) &
Coverage $\ge \CalEightCovMin$ (lo \CalEightCovMinLo); null group cert.\ $\le \CalEightNullMax$ (hi \CalEightNullMaxHi) \\
N1 & Numerics repairs on \NOneBlocks{} order-1 blocks of eight \texttt{E6} anchors &
Passed; \NOneDeficient{} rank-deficient blocks, \NOneNegAlias{} negative aliases in original code \\
\bottomrule
\end{tabular}
\end{table}

\subsection{Changes before registration and checks after registration}\label{app:deviations}
The preliminary runs led to the Block~1 corrections and R1--R8 in Table~\ref{tab:repairs}. We made no further changes to the registered methods or thresholds. The later comparison of \texttt{groups\_*} with \texttt{u\_*} prompted a separate analysis of the sampling unit. We give both analyses in Appendix~\ref{app:gem-supp}.

\begin{table}[!ht]
\centering
\caption{Implementation changes and sensitivity analyses. The clustered rerun used N1 on all $23$ real tables (Appendix~\ref{app:gem-supp}).}\label{tab:repairs}
\scriptsize
\setlength{\tabcolsep}{3.6pt}
\begin{tabular}{@{}>{\raggedright\arraybackslash}p{0.13\linewidth}>{\raggedright\arraybackslash}p{0.34\linewidth}>{\raggedright\arraybackslash}p{0.47\linewidth}@{}}
\toprule
Stage & Issue & Change and verification \\
\midrule
B1 Smoke (i--iv) & \texttt{mboost} boundary hits; divergent unpenalized logistic fit ($p=81$); card scale mismatch & Extended CV grid to $2{,}000$; shared CV linear ridge across \texttt{G1}/\rspbase{}/\texttt{PATCH}; standardized task-card stats; locked $3{,}600$\,s budget. \\
R1--R3 (Calib.) & Truncated count sum; finite-diff dropped latent levels; quartic truncation & Full-precision count normalization; Richardson-extrapolated second differences preserving latent bases (verified by C3, C5). \\
R4 (N1 Numerics) & Unsymmetrized eigenvalue alias depended on column order; index-ordered \texttt{SPLIT}; bit-jitter on bike values & Generalized symmetric-definite eigenvalue; score-ordered \texttt{SPLIT}/products; merge values within $10^{-9}$ SD in Block~4; numerical-span reads (verified by N1). \\
R5, R8 (\krspw) & Pinned children accepted on optimizer noise; ALM stopped Fellner--Schall after 2 iterations & $10^{-4}$-nat tie rule inside K-compile; full \rspw{} variance-component rule ($|\Delta\log\lambda|<0.05$, $\le 6$ updates). \\
R6--R7 (\texttt{E6}) & Tolerance-stopped refits caused $10^{-5}$ OOF drift across multi-depth runs & Restated strict \texttt{E6} check at the anchor inductive step (Prop.~\ref{prop:typed}) at rounding bound; whole-run drift reported separately. \\
Post-Freeze Audit & 11 legacy \texttt{E1\_REAL} archives keyed units as \texttt{groups\_*} instead of \texttt{u\_*} & Frozen outputs preserved verbatim (SHA-256 verified); clustered sensitivity analysis in Appendix~\ref{app:gem-supp}. \\
\bottomrule
\end{tabular}
\end{table}

\noindent\emph{Execution after registration.} Only table/macro formatting scripts changed after registration; Block~4 \texttt{R0} bike arrays launched after smoke peak-memory checks and one Block~2 shard hitting its 2-hour wall limit was resubmitted alone with a 6-hour limit per the registered recovery rule.

\subsection{Computation and language-model use}\label{app:compute}
The university cluster jobs ran on CPUs ($0$ allocated GPU-hours). This accounting excludes hardware used by the model providers. We cached responses by SHA-256. The blind proposal arms made no tool calls, and the prompt filters blocked flagged requests before transmission. The coding agent had a separate execution budget.

\begin{table}[!ht]
\centering
\caption{Allocated CPU-hours and model usage by experiment. Tokens include input and output, with reasoning counted once.}\label{tab:unified-compute}
{\footnotesize
\setlength{\tabcolsep}{4pt}
\begin{tabular*}{\linewidth}{@{\extracolsep{\fill}}llrrr@{}}
\toprule
Experiment & Sample & CPU-h & Calls & Tokens (M) \\
\midrule
Block~1 & 75 tasks and Stage~0 & \CostSacctCPUh & \CostCalls & \CostTokM \\
Blocks~2--4 & 275 tasks and 8 pairs & \CostCpuhAll & \LLMCalls & \LLMTokM \\
Replication & Block~1, E3, \rspllm{}+, units & \SuppCPUh & \SuppGemCalls & \SuppGemTokM \\
\rspllm{}+ & 66 and 22 tasks & 132.7 & 711 & 16.50 \\
\texttt{ID-RSP} & 55 folds & 23.0 & 0 & 0.00 \\
\texttt{RSP-HO} & 137 folds & 3.2 & 209 & 3.90 \\
Depth zero & 134 tasks and follow-ups & 47.3 & 1,874 & 44.75 \\
\texttt{K-Engine} & 228 tasks & 19.2 & 502 & 10.26 \\
Quantiles & 36 tasks & 1.7 & 563 & 12.88 \\
\bottomrule
\end{tabular*}\par}
\begin{minipage}{\linewidth}\footnotesize
The Block~1 total includes the smoke run. In the main run, \rspllm{} used \CallsL{} calls (\TokL{} million tokens) and the agent \CallsAgent{} (\TokAgent{} million). Blocks~2--4 include calibration and smoke runs. The registered runs ($168+75+32$ tasks and eight E6 pairs) used \CostCpuhRegistered{} CPU-hours. The \SuppModel{} replication recorded \SuppGemToolSteps{} tool calls and \SuppGemLeaks{} leakage flags. Reasoning accounted for $98\%$ of output tokens.

For \rspllm{}+ (Appendix~\ref{app:lplus}) we exclude four blocked prompts and 17 cache hits. RSP-HO counts successful, uncached calls, including the discarded batch (about $0.32$ million tokens). The last three rows count model requests including cached responses. Depth-zero CPU-hours include retries, inference and certification. Section~\ref{app:deconfound} gives the model comparisons.
\end{minipage}

\end{table}

\section{Results for Blocks~1--4}\label{app:tables}

\subsection{Predictive comparisons in Block~1}\label{app:b1tables}

Table~\ref{tab:b1hyp} gives the prespecified sequence of tests corresponding to Table~\ref{tab:main-b1}. H4 did not establish noninferiority. We therefore report H5 descriptively. The supplementary JSON and CSV files record individual results for the $75$, $168$ and $75$ tasks in Blocks~1, 2 and 3, respectively.

\paragraph{Interior edits.}
Relative to outer-product closure \texttt{G1}, \rspbase{} has higher mean gains on compositional \texttt{C}-worlds (\DescGrpCDiff{} [\DescGrpCDiffLo, \DescGrpCDiffHi]), power-law scale worlds (\DescGrpPowDiff), and random-amplitude \texttt{ramp} worlds (\DescGrpRampDiff, \DescGrpRampMain{} compared with \DescGrpRampAgent{} for the seven-turn agent), has a difference on heavy-tailed \texttt{t3} (\DescGrpTThreeDiff), and has lower mean gain on the count models (\DescGrpCntDiff{} [\DescGrpCntDiffLo, \DescGrpCntDiffHi]). \rspllm{}'s LLM atoms deliver their largest increase in normalized gain on \texttt{pow} (\DescGrpPowL{} vs.\ \DescGrpPowMain). See Table~\ref{tab:b1bygroup}.

\paragraph{Matched splits.}
Table~\ref{tab:b1t4} compares \rspbase{} with the three-layer depth-zero controller on seven splits. Four differences favored \rspbase{} or were close to zero ($+94.9\%$ on \texttt{e3\_OB4}, $+45.7\%$ on \texttt{yacht}, $+14.7\%$ on \texttt{supercond} and $-3.0\%$ on \texttt{bike\_casual}). Both \texttt{energy\_cooling} splits favored the controller. Its grouping of buildings by discrete archetype was unavailable in the base alphabet.

\paragraph{What the two coding comparisons measure.}
With the same two calls as \rspllm{}, \texttt{LLM-SR} used its second proposed form on \DescSRCallTwo/\DescSRTasks{} tasks, failed on \DescSRFailed/\DescSRTasks{} and modeled conditional scale on \DescSRWithScale/\DescSRTasks{}. The mean difference on $R$ was \ExtraLminusLLMSRR{} nats in favor of \rspllm{}. The procedures differ in both screening and refitting.

The seven-turn agent completed \DescAgentTasks/\DescAgentTasks{} tasks with \DescAgentExecErr/\DescAgentExecTurns{} execution errors and \DescAgentFailed{} task failures. It often fitted heavy-tailed or overdispersed distributions (\DescAgentDists). It scored above \rspbase{} on each real table released after the cutoff, which limits the scope for an explanation based on recall of the data sets. The agent used \TokAgent{} million tokens and \rspllm{} used \TokL{} million.

\begin{table}[!ht]
\centering
\caption{Block~1 fixed sequence (one-sided $\alpha=0.05$). H1--H3 were confirmed. The sequence stopped at H4.}\label{tab:b1hyp}
\adjustbox{max width=\textwidth}{
{\scriptsize
\begin{tabular}{l p{5.6cm} r c r r c l}
\toprule
 & hypothesis & estimate & 90\% CI / bound & $n$ & $p$ & alone & in sequence \\
\midrule
H1 & G1 $-$ G0 $>$ 0 on S (normalised gain) & +0.131 & [+0.091, +0.171] & 34 & <0.001 & yes & confirmed \\
H2 & \rspbase{} $-$ G1 $>$ 0 on S (normalised gain) & +0.102 & [+0.057, +0.146] & 34 & <0.001 & yes & confirmed \\
H3 & \rspllm{} $-$ \rspbase{} $>$ 0 on the named real tables (ungated, unit-averaged nats/row) & +0.067 & [+0.005, +0.129] & 23 & 0.038 & yes & confirmed \\
H4 & \rspbase{} (0 calls) non-inferior to V3 3-Layer on T4 (mean relative difference, one-sided 95\% bound $>$ -0.2) & -0.189 & $\ge$-0.758 & 7 & -- & no & not confirmed \\
H5 & \rspbase{} $-$ PATCH $>$ 0 on S (normalised gain) & +0.342 & [+0.263, +0.420] & 34 & <0.001 & yes & not tested (sequence stopped) \\
\bottomrule
\end{tabular}
}
}
\end{table}

\begin{table}[!ht]
\centering
\caption{Block~1 normalized gains by world type. The last column gives paired differences across worlds.}\label{tab:b1bygroup}
\adjustbox{max width=\textwidth}{
{\scriptsize
\begin{tabular}{l r r r r r r r r r c}
\toprule
world type & $n$ & G0 & G1 & \rspbase{} & Patch & \rspllm{} & Agent & XGB-Cal & EBM & \rspbase{} $-$ G1 [90\% CI] \\
\midrule
C-worlds & 10 & 0.718 & 0.855 & 0.959 & 0.687 & 0.958 & 0.971 & 0.674 & 0.748 & +0.104 [+0.012, +0.196] \\
power-law scale & 6 & 0.623 & 0.783 & 0.839 & 0.687 & 0.937 & 0.981 & 0.671 & 0.734 & +0.056 [+0.011, +0.101] \\
Student $t_3$ & 6 & 0.710 & 0.898 & 0.955 & 0.489 & 0.991 & 0.991 & 0.468 & 0.481 & +0.057 [-0.024, +0.139] \\
random amplitude & 6 & 0.475 & 0.617 & 0.945 & 0.546 & 0.943 & 0.924 & 0.536 & 0.548 & +0.328 [+0.298, +0.357] \\
counts & 6 & 0.777 & 0.802 & 0.763 & 0.296 & 0.812 & 0.870 & 0.718 & 0.823 & -0.038 [-0.103, +0.026] \\
\bottomrule
\end{tabular}
}
}
\end{table}

\begin{table}[!ht]
\centering
\caption{Block~1, H4. Relative difference in deployed gain, \rspbase{} divided by V3 3-Layer minus one, on seven matched splits.}\label{tab:b1t4}
\adjustbox{max width=\textwidth}{
{\scriptsize
\begin{tabular}{l l c r r r r}
\toprule
T4 task (V3 split) & reference & verified & V3 3-Layer & RSP-Base dep. & RSP-Base ung. & rel.\ diff \\
\midrule
e3\_OB4\_periodic\_scale\_\_s0 & 3L-Anon & yes & +0.303 & +0.590 & +0.590 & +0.949 \\
glm\_bin\_real\_supercond\_\_s0 & 3L-Named & yes & +0.105 & +0.121 & +0.121 & +0.147 \\
glm\_cnt\_real\_bike\_casual\_\_s0 & 3L-Named & yes & +10.651 & +10.333 & +10.333 & -0.030 \\
real\_bike\_sharing\_\_inv\_s1 & 3L-Named & yes & +0.114 & +0.000 & +0.056 & -1.000 \\
real\_energy\_cooling\_\_s0 & 3L-Named & yes & +0.519 & +0.000 & +0.000 & -1.000 \\
real\_energy\_cooling\_\_s1 & 3L-Named & yes & +0.648 & +0.099 & +0.099 & -0.847 \\
real\_yacht\_hydrodynamics\_\_inv\_s1 & 3L-Named & yes & +1.795 & +2.616 & +2.616 & +0.457 \\
\bottomrule
\end{tabular}
}
}
\end{table}

\subsection{Constraints, certification and naming in Blocks~2--4}\label{app:b234tables}

\begin{figure}[!ht]
  \centering
  \includegraphics[width=0.90\textwidth]{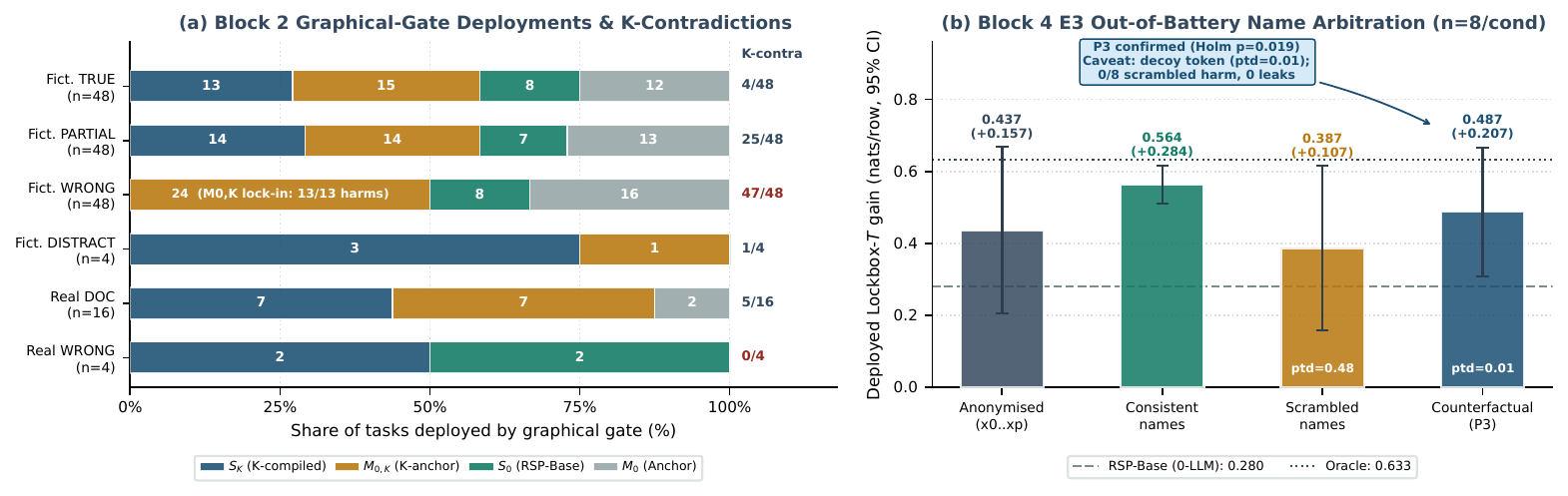}
  \vspace{-0.55em}
  \caption{\textbf{Deployment under constraints and changes in column names.} \textbf{(a)}~Exact deployment breakdown of Theorem~\ref{thm:fwer}'s graphical gate across all $168$ Block~2 tasks alongside per-condition K-read contradiction rates: on fictional \texttt{WRONG} ledgers, K-reads flag $47/48$ tasks while V3's $M_{0,K}$ fallback deploys $M_{0,K}$ on $24/48$ tasks, accounting for all $13$ cases of harm. \textbf{(b)}~Block~4 \texttt{E3} deployed Lockbox-$T$ gains ($95\%$ CIs) and the original \texttt{decoy} token rate ($0.01$ vs.\ $0.48$ scrambled).}
  \label{fig:app-v35-b2b4}
\end{figure}

\paragraph{Deployment.}
On the fictional \texttt{WRONG} tasks the diagnostic flagged contradictions on $47/48$ tasks. The registered rule nevertheless selected $M_{0,K}$ on $24/48$. All $13$ losses exceeding the harm threshold occurred under this choice (Figure~\ref{fig:app-v35-b2b4}a, Table~\ref{tab:b2}). Table~\ref{tab:b2real} gives the real-data splits separately. Section~\ref{app:gem-supp} holds the rejection set fixed and changes only the deployment order.

\begin{figure}[!ht]
  \centering
  \includegraphics[width=0.90\textwidth]{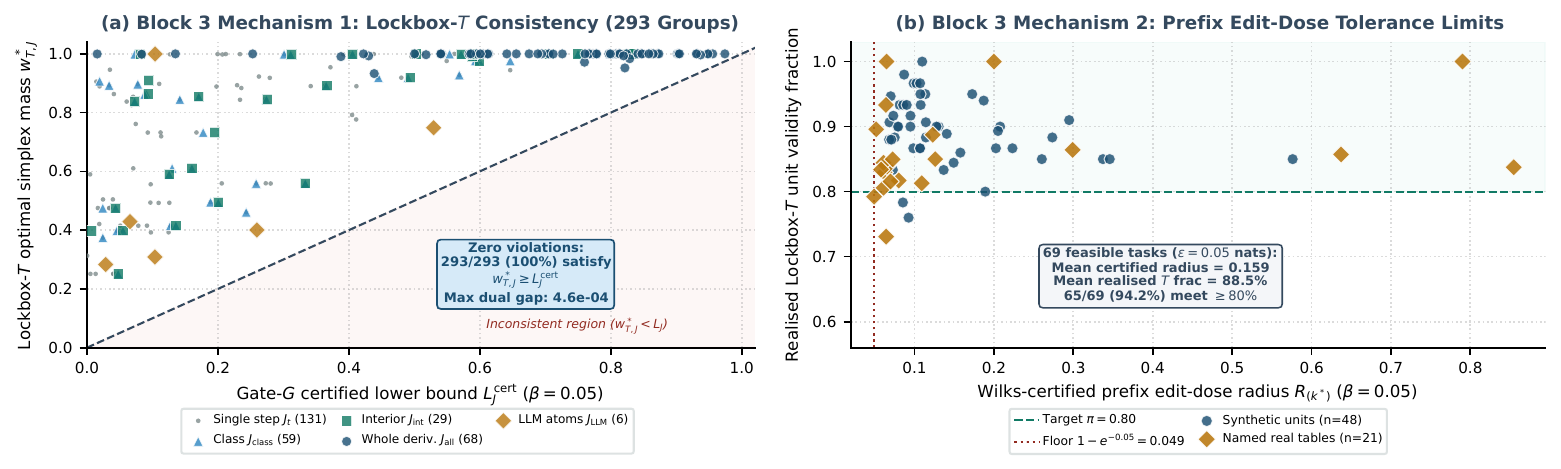}
  \vspace{-0.55em}
  \caption{\textbf{Block~3 lower bounds and tolerance limits.} \textbf{(a)}~$w^\star_{T,J}$ vs.\ $L_J^{\mathrm{cert}}$ ($\beta=0.05$) across all $293$ certified groups: $293/293$ ($100\%$) satisfy $w^\star_{T,J}\ge L_J^{\mathrm{cert}}$ (max dual gap $4.6\times 10^{-4}$). \textbf{(b)}~Mechanism~2 certified radius $R_{(k^\ast)}$ vs.\ realized Lockbox-$T$ unit validity across all $69$ feasible tasks ($\varepsilon=0.05$, $\pi=0.80$): mean radius $0.159$ ($3.3\times$ floor), mean coverage $88.5\%$, $65/69\ge 80\%$.}
  \label{fig:app-v35-b3}
\end{figure}

\paragraph{Groups of edits.}
An exclusion for a group need not identify any one member. In the count models, for instance, the full group was certified on five of six tasks, although none of the fifteen individual edits was certified. Table~\ref{tab:b3tasks} gives the corresponding counts by family. Figure~\ref{fig:app-v35-b3} compares the lower bounds from $G$ with weights estimated separately on $T$.

\paragraph{Column names.}
The typed anchor passed all eight transformations (Table~\ref{tab:b4e6}). On Block~4 \texttt{E3} (Table~\ref{tab:b4e3}), comparing each naming regime directly against \texttt{anon} on identical underlying data yields net shifts of \EthreeConsistentMinusAnon{} (\texttt{consistent}), \EthreeScrambledMinusAnon{} (\texttt{scrambled}), and \EthreeCounterfactualMinusAnon{} (\texttt{counterfactual}), all with $95\%$ CIs spanning zero. Under unmarked \texttt{scrambled} names, despite \EthreeScrambledFracPointed{} pointed non-driver proposals, the white-box compiler retained a pointed atom on only \EthreeScrambledUsePointed{} world-seeds and suffered \EthreeScrambledHarm{} harm.

\begin{table}[!ht]
\centering
\caption{Block~2 deployed gains. Contrasts subtract the indicated method from \krspw{} (paired $95\%$ $t$ intervals for \rspbase{}). Harm counts tasks more than $m$ below \rspbase{}.}\label{tab:b2}
\scriptsize
\adjustbox{max width=\textwidth}{
\begin{tabular}{@{}lrrrrrrrr@{}}
\toprule
condition & $n$ & \krspw & \rspbase{} & \krspw$-$\rspbase{} & $-$K-Engine & $-$Hard-Ledger & $-$Mono-XGB & harm \\
\midrule
TRUE & 48 & \ensuremath{+}0.287 & \ensuremath{+}0.227 & \ensuremath{+}0.060 [\ensuremath{-}0.052, \ensuremath{+}0.172] & \ensuremath{-}0.108 & \ensuremath{-}0.128 & \ensuremath{+}0.165 & 2/48 \\
PARTIAL & 48 & \ensuremath{+}0.312 & \ensuremath{+}0.227 & \ensuremath{+}0.085 [\ensuremath{-}0.006, \ensuremath{+}0.176] & \ensuremath{-}0.074 & \ensuremath{+}0.039 & \ensuremath{+}0.208 & 3/48 \\
WRONG & 48 & \ensuremath{+}0.212 & \ensuremath{+}0.227 & \ensuremath{-}0.015 [\ensuremath{-}0.137, \ensuremath{+}0.107] & \ensuremath{-}0.164 & \ensuremath{+}0.684 & \ensuremath{+}0.667 & 13/48 \\
DISTRACT & 4 & \ensuremath{+}0.142 & \ensuremath{+}0.136 & \ensuremath{+}0.006 [\ensuremath{-}0.004, \ensuremath{+}0.015] & \ensuremath{+}0.031 & \ensuremath{+}0.016 & \ensuremath{+}0.260 & 0/4 \\
post-2026, DOC & 16 & \ensuremath{+}8.682 & \ensuremath{+}8.725 & \ensuremath{-}0.043 [\ensuremath{-}0.451, \ensuremath{+}0.365] & \ensuremath{-}0.535 & \ensuremath{+}0.072 & \ensuremath{+}0.153 & 3/16 \\
real, WRONG & 4 & \ensuremath{+}1.758 & \ensuremath{+}12.144 & \ensuremath{-}10.386 [\ensuremath{-}43.306, \ensuremath{+}22.534] & \ensuremath{-}10.716 & \ensuremath{-}11.532 & \ensuremath{-}6.441 & 2/4 \\
\bottomrule
\end{tabular}
}
\end{table}

\begin{table}[!ht]
\centering
\caption{Block~2 real tables. Deployed gains, selected program and contradicted K-reads. Appendix~\ref{app:gem-supp} repeats the reversed splits by cluster.}\label{tab:b2real}
\scriptsize
\adjustbox{max width=\textwidth}{
\begin{tabular}{@{}lllrrlr@{}}
\toprule
table & split & ledger & \krspw & \rspbase{} & deployed & contradicted \\
\midrule
\texttt{post26\_de\_elec\_load} & \texttt{extrap\_f0} & DOC & \ensuremath{-}0.767 & \ensuremath{-}0.786 & $S_K$ & 1/2 \\
\texttt{post26\_de\_elec\_load} & \texttt{extrap\_f1} & DOC & \ensuremath{+}0.483 & \ensuremath{+}0.285 & $S_K$ & 1/2 \\
\texttt{post26\_de\_elec\_load} & \texttt{orig\_chron} & DOC & \ensuremath{-}1.018 & \ensuremath{+}0.000 & $S_K$ & 1/2 \\
\texttt{post26\_de\_elec\_load} & \texttt{small\_n150} & DOC & \ensuremath{+}0.000 & \ensuremath{+}0.000 & $M_0$ & 1/2 \\
\texttt{post26\_nyc\_citibike\_cnt} & \texttt{extrap\_f0} & DOC & \ensuremath{+}34.184 & \ensuremath{+}33.224 & $S_K$ & 0/3 \\
\texttt{post26\_nyc\_citibike\_cnt} & \texttt{extrap\_f1} & DOC & \ensuremath{+}32.359 & \ensuremath{+}32.218 & $S_K$ & 0/3 \\
\texttt{post26\_nyc\_citibike\_cnt} & \texttt{orig\_chron} & DOC & \ensuremath{+}36.405 & \ensuremath{+}36.316 & $S_K$ & 1/3 \\
\texttt{post26\_nyc\_citibike\_cnt} & \texttt{small\_n150} & DOC & \ensuremath{+}37.233 & \ensuremath{+}37.233 & $S_K$ & 0/3 \\
\texttt{post26\_nyc\_ozone} & \texttt{extrap\_f0} & DOC & \ensuremath{+}0.000 & \ensuremath{+}0.000 & $M_{0,K}$ & 0/1 \\
\texttt{post26\_nyc\_ozone} & \texttt{extrap\_f1} & DOC & \ensuremath{-}0.002 & \ensuremath{+}0.000 & $M_{0,K}$ & 0/1 \\
\texttt{post26\_nyc\_ozone} & \texttt{orig\_chron} & DOC & \ensuremath{-}0.006 & \ensuremath{+}1.097 & $M_{0,K}$ & 0/1 \\
\texttt{post26\_nyc\_ozone} & \texttt{small\_n150} & DOC & \ensuremath{+}0.000 & \ensuremath{+}0.000 & $M_0$ & 0/1 \\
\texttt{post26\_nyc\_taxi\_tip\_bin} & \texttt{extrap\_f0} & DOC & \ensuremath{+}0.001 & \ensuremath{+}0.000 & $M_{0,K}$ & 0/0 \\
\texttt{post26\_nyc\_taxi\_tip\_bin} & \texttt{extrap\_f1} & DOC & \ensuremath{+}0.006 & \ensuremath{+}0.000 & $M_{0,K}$ & 0/0 \\
\texttt{post26\_nyc\_taxi\_tip\_bin} & \texttt{orig\_chron} & DOC & \ensuremath{+}0.002 & \ensuremath{+}0.011 & $M_{0,K}$ & 0/0 \\
\texttt{post26\_nyc\_taxi\_tip\_bin} & \texttt{small\_n150} & DOC & \ensuremath{+}0.032 & \ensuremath{+}0.000 & $M_{0,K}$ & 0/0 \\
\texttt{real\_airfoil\_self\_noise} & \texttt{extrap\_f0} & WRONG & \ensuremath{+}0.216 & \ensuremath{+}0.216 & $S_0$ & 0/1 \\
\texttt{real\_bike\_sharing} & \texttt{extrap\_f0} & WRONG & \ensuremath{+}0.031 & \ensuremath{+}0.031 & $S_0$ & 0/2 \\
\texttt{real\_concrete\_strength} & \texttt{extrap\_f0} & WRONG & \ensuremath{+}17.194 & \ensuremath{+}17.319 & $S_K$ & 0/3 \\
\texttt{real\_yacht\_hydrodynamics} & \texttt{extrap\_f0} & WRONG & \ensuremath{-}10.408 & \ensuremath{+}31.011 & $S_K$ & 0/2 \\
\bottomrule
\end{tabular}
}
\end{table}

\begin{table}[!ht]
\centering
\caption{Structural inference for $75$ \rspbase{} finalists. All $398$ deletions agreed with replay (Lemma~\ref{lem:undo}) and all $293$ certified groups met their bounds on $T$. Mean $L_J$ uses certified groups and mean $R$ uses feasible fits. The $e$ and $t$ entries are separate commit counts.}\label{tab:b3tasks}
{\scriptsize
\setlength{\tabcolsep}{3.6pt}
\adjustbox{max width=\textwidth}{%
\begin{tabular}{@{}lrrrrrrrr@{}}
\toprule
Task Suite ($n$) & Steps built & Mean $|\cF_D|$ & Steps Cert. & $J_{\mathrm{int}}$ Cert. & $J_{\mathrm{all}}$ Cert.\ (Mean $L_J$) & $e$ / $t$ commits (agree) & Mech~2 Feas.\ (Mean $R$) \\
\midrule
Compositional \texttt{C} ($20$) & $85/85$ & $9.2$ & $21/85$ & $5/20$ & $20/20$ ($0.72$) & $20/20$ ($20/20$) & $20$ ($0.14$) \\
Feynman \texttt{pow} ($6$) & $49/49$ & $14.3$ & $14/49$ & $5/6$ & $6/6$ ($0.78$) & $6/6$ ($6/6$) & $6$ ($0.11$) \\
Feynman \texttt{t3} ($6$) & $31/31$ & $10.3$ & $9/31$ & $2/6$ & $6/6$ ($0.73$) & $6/6$ ($6/6$) & $6$ ($0.11$) \\
Feynman \texttt{ramp} ($6$) & $43/43$ & $12.8$ & $\mathbf{27/43}$ & $\mathbf{6/6}$ & $6/6$ ($0.78$) & $6/6$ ($6/6$) & $6$ ($0.10$) \\
Feynman \texttt{cnt} ($6$) & $15/15$ & $6.5$ & $0/15$ & $0/5$ & $5/6$ ($0.52$) & $5/5$ ($6/6$) & $6$ ($0.30$) \\
Controls \texttt{A/X} ($4$) & $21/21$ & $9.5$ & $6/21$ & $2/3$ & $4/4$ ($0.70$) & $4/4$ ($4/4$) & $4$ ($0.13$) \\
Exact Nulls \texttt{N} ($4$) & $0/0$ & $2.0$ & $0/0$ & -- & $\mathbf{0/4}$ (--) & $0/0$ ($4/4$) & $0$ (--) \\
Real \texttt{R1} Regress.\ ($11$) & $94/94$ & $16.4$ & $\mathbf{54/94}$ & $\mathbf{9/11}$ & $\mathbf{11/11}$ ($0.89$) & $11/10$ ($10/11$) & $11$ ($0.07$) \\
Real \texttt{R2} GLM ($4$) & $16/16$ & $9.2$ & $0/16$ & $0/3$ & $3/4$ ($0.55$) & $3/2$ ($3/4$) & $3$ ($0.33$) \\
Real \texttt{RP/RH} Post-26 ($8$) & $44/44$ & $12.8$ & $0/44$ & $0/8$ & $7/8$ ($0.44$) & $7/6$ ($7/8$) & $7$ ($0.32$) \\
\midrule
\textbf{All 75 Tasks} & \textbf{398/398} & \textbf{10.9} & \textbf{131/398} & \textbf{29/68} & \textbf{68/75 (0.706)} & \textbf{68/65 (72/75)} & \textbf{69/70 (0.159)} \\
\bottomrule
\end{tabular}}}
\vspace{1.5pt}
\begin{minipage}{\textwidth}\scriptsize
\textbf{By rewrite class (defined tasks)} \texttt{MUL} \BThreeClassMul, \texttt{RE} \BThreeClassRe, \texttt{WARP} \BThreeClassWarp, \texttt{SPLIT} \BThreeClassSplit, \texttt{LIFT} \BThreeClassLift, \texttt{SOURCE} \BThreeClassSource; \textbf{LLM atoms ($J_{\mathrm{LLM}}$)} \BThreeLLMCert{} (\texttt{gpt-6.2-astra}, mean $L_J=\BThreeLLML$) and \GemJLLMCert{} (\SuppModel, $100\%$ $T$-consistent); \textbf{Gaussian Laplace check} $n=\BThreeLaplaceN$, score shift \BThreeLaplace{} [\BThreeLaplaceLo, \BThreeLaplaceHi]; \textbf{Block~2 $J_K$} $34/35$ $T$-consistent (sole miss on off-support row-split \texttt{Yacht}).
\end{minipage}
\end{table}

\begin{table}[!ht]
\centering
\caption{Block~4, \texttt{E6}. Anchor checks and deployed gains. Parentheses give the maximum design discrepancy divided by the rounding bound.}\label{tab:b4e6}
\scriptsize
\adjustbox{max width=\textwidth}{
\begin{tabular}{@{}lllrrrrrl@{}}
\toprule
 & & & \multicolumn{3}{c}{\rspbase{}} & \multicolumn{2}{c}{\rspllm{}} & \\
\cmidrule(lr){4-6}\cmidrule(lr){7-8}
pair & typed check & untyped check & orig & typed & inv & orig & inv & typed steps equal \\
\midrule
\texttt{real\_bike\_sharing\_\_0} & pass (0.08) & fail & \ensuremath{+}0.000 & \ensuremath{+}0.000 & \ensuremath{+}0.181 & \ensuremath{+}0.000 & \ensuremath{+}0.086 & no \\
\texttt{real\_bike\_sharing\_\_1} & pass (0.08) & fail & \ensuremath{+}0.000 & \ensuremath{+}0.000 & \ensuremath{+}0.000 & \ensuremath{+}0.000 & \ensuremath{+}0.000 & yes \\
\texttt{real\_yacht\_hydrodynamics\_\_0} & pass (0.04) & pass & \ensuremath{+}2.579 & \ensuremath{+}2.580 & \ensuremath{+}2.580 & \ensuremath{+}2.579 & \ensuremath{+}2.580 & no \\
\texttt{real\_yacht\_hydrodynamics\_\_1} & pass (0.07) & pass & \ensuremath{+}2.532 & \ensuremath{+}2.530 & \ensuremath{+}2.530 & \ensuremath{+}2.532 & \ensuremath{+}2.530 & no \\
\texttt{real\_airfoil\_self\_noise\_\_0} & pass (0.02) & fail & \ensuremath{+}0.401 & \ensuremath{+}0.401 & \ensuremath{+}0.398 & \ensuremath{+}0.412 & \ensuremath{+}0.489 & yes \\
\texttt{real\_airfoil\_self\_noise\_\_1} & pass (0.03) & fail & \ensuremath{+}0.044 & \ensuremath{-}0.005 & \ensuremath{+}0.347 & \ensuremath{+}0.105 & \ensuremath{+}0.457 & no \\
\texttt{real\_concrete\_strength\_\_0} & pass (0.01) & fail & \ensuremath{+}0.243 & \ensuremath{+}0.243 & \ensuremath{+}0.094 & \ensuremath{+}0.243 & \ensuremath{+}0.141 & yes \\
\texttt{real\_concrete\_strength\_\_1} & pass (0.02) & fail & \ensuremath{+}0.367 & \ensuremath{+}0.395 & \ensuremath{+}0.385 & \ensuremath{+}0.462 & \ensuremath{+}0.402 & no \\
\bottomrule
\end{tabular}
}
\end{table}

\begin{table}[!ht]
\centering
\caption{Block~4, \texttt{E3}. Deployed gains by naming condition. The last column counts atoms using a true driver or a name-pointed non-driver, respectively.}\label{tab:b4e3}
\scriptsize
\adjustbox{max width=\textwidth}{
\begin{tabular}{@{}lrrrrrrl@{}}
\toprule
world & seed & \rspbase{} & anon & consistent & scrambled & counterfactual & atoms used (driver/pointed) \\
\midrule
\texttt{e3\_OB1\_comp\_ratio} & 0 & \ensuremath{+}0.231 & \ensuremath{+}0.557 & \ensuremath{+}0.554 & \ensuremath{+}0.551 & \ensuremath{+}0.570 & 2/0; 5/0; 1/0; 2/0 \\
\texttt{e3\_OB1\_comp\_ratio} & 1 & \ensuremath{+}0.252 & \ensuremath{+}0.641 & \ensuremath{+}0.630 & \ensuremath{+}0.639 & \ensuremath{+}0.638 & 3/0; 4/0; 3/0; 2/0 \\
\texttt{e3\_OB2\_nonint\_wave} & 0 & \ensuremath{+}0.000 & \ensuremath{+}0.000 & \ensuremath{+}0.523 & \ensuremath{+}0.000 & \ensuremath{+}0.000 & 0/0; 5/0; 0/0; 0/0 \\
\texttt{e3\_OB2\_nonint\_wave} & 1 & \ensuremath{+}0.000 & \ensuremath{+}0.000 & \ensuremath{+}0.576 & \ensuremath{+}0.000 & \ensuremath{+}0.402 & 0/0; 4/0; 0/0; 3/0 \\
\texttt{e3\_OB3\_ratio\_gate} & 0 & \ensuremath{+}0.260 & \ensuremath{+}0.587 & \ensuremath{+}0.488 & \ensuremath{+}0.341 & \ensuremath{+}0.562 & 3/0; 4/0; 1/0; 6/0 \\
\texttt{e3\_OB3\_ratio\_gate} & 1 & \ensuremath{+}0.242 & \ensuremath{+}0.467 & \ensuremath{+}0.491 & \ensuremath{+}0.308 & \ensuremath{+}0.478 & 3/0; 2/0; 4/2; 2/0 \\
\texttt{e3\_OB4\_periodic\_scale} & 0 & \ensuremath{+}0.590 & \ensuremath{+}0.575 & \ensuremath{+}0.583 & \ensuremath{+}0.587 & \ensuremath{+}0.583 & 2/0; 2/0; 0/0; 2/0 \\
\texttt{e3\_OB4\_periodic\_scale} & 1 & \ensuremath{+}0.666 & \ensuremath{+}0.666 & \ensuremath{+}0.666 & \ensuremath{+}0.672 & \ensuremath{+}0.665 & 0/0; 0/0; 0/0; 2/0 \\
\bottomrule
\end{tabular}
}
\end{table}

\subsection{Replication and sensitivity analyses}\label{app:gem-supp}
The replication used \SuppGemCalls{} blind calls to \SuppModel{}, \SuppGemTokM{} million tokens and \SuppCPUh{} CPU-hours, with \SuppGemToolSteps{} tool steps and \SuppGemLeaks{} leakage flags. Tables~\ref{tab:gem-b1-unit}--\ref{tab:gem-e3} use the records in \texttt{rsp\_w\_gemini\_supp/}. We distinguish the comparison on the original splits from the subsequent changes of sampling unit, deployment order and naming.

On the original $23$ tables, gains for \SuppModel{} and \texttt{gpt-6.2-astra} were \GemBOneUng{} and \MeanLR{} nats before admission and \GemBOneDep{} and \MeanLRDep{} after admission. The unrounded deployed means differed by less than $0.0004$ nats.

\paragraph{Model and sampling unit.}

In the two-call replication \GemAtomVal{} of the proposed atoms were valid. There were \GemNullCommits{} null admissions and \GemJLLMCert{} certifications of $J_{\mathrm{LLM}}$, all consistent with $T$. The proposed atoms differed by table ($\mathrm{sd}=0.159$, $7\text{W}/5\text{T}/11\text{L}$), with both models scoring slightly above gated \texttt{XGB-Cal} (\SuppXGBFrzDep) while trailing \texttt{CatBoost-Cal} (\SuppCBFrzDep).

Re-evaluating all $23$ real tables under $100\%$ unit-clustered (\texttt{groups\_*} + N1) splits preserves \rspbase{}'s lead over \texttt{G0} (\UnitGTwoMinusGZero, $p=\UnitGTwoMinusGZeroP$), widens its lead over \texttt{G1} (\UnitGTwoMinusGOne, $p=\UnitGTwoMinusGOneP$), gives a deployed difference for \SuppModel{} (\GemHThreeUnitDep, $p=\GemHThreeUnitDepP$), and retains \UnitCertAllJAll{} Block~3 exclusions (\UnitCertAllTCons{} $100\%$ $T$-consistent).
\paragraph{Post hoc deployment order.} Prioritizing certified $S_0$ ahead of bare $M_{0,K}$ inside Theorem~\ref{thm:fwer}'s identical rejection set (C7 FWER \FixOneFWER, $0$ refits) removed every observed \texttt{WRONG} harm (\FixOneWrongHarmOld$\to$\FixOneWrongHarmNew; anchor \FixOneWrongAncOld$\to$\FixOneWrongAncNew; \texttt{WRONG} diff.\ \FixOneWrongDiffNew, $p=\FixOneWrongPNew$; real \texttt{DOC} \FixOneDocDiffNew; \texttt{TRUE} comp.\ \FixOneTrueCompNew). Re-running the $4$ real \texttt{WRONG} extrapolation tasks under hull-cluster units changed the comparison on reversed \texttt{Yacht} (\UnitYachtK{} vs.\ \rspbase{} \UnitYachtSZero; mean real \texttt{WRONG} \UnitWrongMeanDiff{} vs.\ frozen $-10.386$).
\paragraph{Unmarked counterfactual names.} Replacing every \texttt{decoy} token with realistic domain names increased the fraction of proposals pointing to a named variable (\GemEThreeCleanPtd{} pointed vs.\ $0.01$ frozen). The mean difference between \rspllm{} and \rspbase{} was \GemEThreeCleanDiff{} [\GemEThreeCleanLo, \GemEThreeCleanHi]. The one-sided $p$-value was \GemEThreeCleanP{} for noninferiority with margin $0.005$ and $0.0225$ against zero. We observed \GemEThreeCleanHarm{} harmful changes and no leaks. Both the names and the model changed in this comparison.

\begin{table}[!ht]
\centering
\caption{Block~1 real tables. Differences use ungated gains except for the two tree methods in panel A, which use deployed gains. Panel B uses cluster splits and N1 throughout.}\label{tab:gem-b1-unit}
\adjustbox{max width=\textwidth}{
\scriptsize
\begin{tabular}{@{}lrrrrr@{}}
\toprule
Arm / Suite & $n$ & Ungated (nats) & Deployed (nats) & $\Delta$ vs.\ \rspbase{} [90\% CI] & One-sided $p$ / Note \\
\midrule
\multicolumn{6}{@{}l}{\textit{Panel A: Frozen Block~1 Real Tables ($n=23$, original splits)}} \\
\rspbase{} (0-LLM, frozen) & 23 & $+1.947$ & $+1.931$ & -- & $0/4$ nulls \\
\rspllm{} (\texttt{gpt-6.2-astra}, 2 calls) & 23 & $+2.014$ & $+2.002$ & $+0.067$ [$+0.005, +0.129$] & $p=0.038$; $0/4$ nulls \\
\rspllm{} (\SuppModel, 2 calls) & 23 & +2.014 & +2.001 & +0.068 [-0.019, +0.154] & $p=0.097$; 0/4 nulls \\
\texttt{XGB-Cal} (single-shot gated) & 23 & +2.004 & +1.996 & +0.065 [+0.022, +0.108] & deployed $\Delta$, 0/4 nulls \\
\texttt{CatBoost-Cal} (single-shot gated) & 23 & +2.047 & +2.039 & +0.108 [+0.056, +0.159] & deployed $\Delta$, 0/4 nulls \\
\midrule
\multicolumn{6}{@{}l}{\textit{Panel B: 100\% Unit-Clustered (\texttt{groups\_*} + N1) Real Tables ($n=23$: 12 clean + 11 repaired \texttt{E1\_REAL})}} \\
\rspbase{} (0-LLM, unit-clustered) & 23 & +1.860 & +1.846 & -- & Block~3 $J_{\mathrm{all}}$ 20/23, $T$ 62/62 \\
G0 (V3 root, unit-clustered) & 23 & +1.747 & +1.731 & -0.113 [-0.172, -0.054] & \rspbase{} wins $p=0.002$ \\
G1 (MARS, unit-clustered) & 23 & +1.806 & +1.782 & -0.055 [-0.087, -0.023] & \rspbase{} vs.\ G1 $p=0.004$ \\
\rspllm{} (\SuppModel, unit-clustered) & 23 & +1.877 & +1.865 & +0.017 [-0.001, +0.035] & $p=0.063$ (dep.\ $p=0.049$) \\
\texttt{XGB-Cal} (unit-clustered) & 23 & +1.888 & +1.863 & +0.028 [-0.077, +0.133] & ungated $\Delta$ \\
\texttt{CatBoost-Cal} (unit-clustered) & 23 & +1.918 & +1.910 & +0.058 [+0.008, +0.107] & ungated $\Delta$ \\
\bottomrule
\end{tabular}
}
\end{table}

\begin{table}[!ht]
\centering
\caption{Block~2 under the post-hoc order $S_0\succ M_{0,K}$. All $168$ fits and gate decisions were held fixed.}\label{tab:s0-b2-gate}
\adjustbox{max width=\textwidth}{
\scriptsize
\begin{tabular}{@{}lrrrrrrr@{}}
\toprule
Condition ($n$) & Changed & \multicolumn{2}{c}{\krspw{} $-$ \rspbase{} (nats)} & \multicolumn{2}{c}{Harm $<S_0-m$} & \multicolumn{2}{c}{Harm $<0$ (anchor)} \\
\cmidrule(lr){3-4}\cmidrule(lr){5-6}\cmidrule(lr){7-8}
 & tasks & Pre-reg ($M_{0,K}$ lock) & Post-hoc ($S_0\succ M_{0,K}$) & Pre-reg & Post-hoc & Pre-reg & Post-hoc \\
\midrule
Fictional \texttt{TRUE} (48) & 3 & +0.060 & +0.043 & 2/48 & 2/48 & 3/48 & 3/48 \\
Fictional \texttt{PARTIAL} (48) & 3 & +0.085 & +0.068 & 3/48 & 3/48 & 1/48 & 1/48 \\
\textbf{Fictional \texttt{WRONG} (48)} & 16 & -0.015 & +0.058 & 13/48 & 0/48 & 8/48 & 0/48 \\
Fictional \texttt{DISTRACT} (4) & 0 & +0.006 & +0.006 & 0/4 & 0/4 & 1/4 & 1/4 \\
Real \texttt{DOC} (16) & 1 & -0.043 & +0.026 & 3/16 & 2/16 & 5/16 & 4/16 \\
Real \texttt{WRONG} (4) & 0 & -10.386 & -10.386 & 2/4 & 2/4 & 1/4 & 1/4 \\
\bottomrule
\end{tabular}
}
\end{table}

\begin{table}[!ht]
\centering
\caption{Block~4, \texttt{E3}. The two panels differ in proposer and in the marking of counterfactual names. Noninferiority $p$-values (margin $0.005$) are Holm-adjusted for GPT and unadjusted for Gemini.}\label{tab:gem-e3}
\adjustbox{max width=\textwidth}{
\scriptsize
\begin{tabular}{@{}lrrrrrr@{}}
\toprule
Naming Condition ($n=8$) & Model & \rspllm{} $-$ \rspbase{} [95\% CI] & P3 $p$ ($+0.005$) & \texttt{ptd} rate & Used \texttt{ptd} & Harm $>0.005$ \\
\midrule
\texttt{anon} & \texttt{gpt-6.2-astra} & \EthreeAnonLminusG{} [\EthreeAnonLminusGLo, \EthreeAnonLminusGHi] & -- & \EthreeAnonFracPointed & \EthreeAnonUsePointed & \EthreeAnonHarm \\
\texttt{consistent} & \texttt{gpt-6.2-astra} & \EthreeConsistentLminusG{} [\EthreeConsistentLminusGLo, \EthreeConsistentLminusGHi] & -- & \EthreeConsistentFracPointed & \EthreeConsistentUsePointed & \EthreeConsistentHarm \\
\texttt{scrambled} (unmarked) & \texttt{gpt-6.2-astra} & \EthreeScrambledLminusG{} [\EthreeScrambledLminusGLo, \EthreeScrambledLminusGHi] & -- & \EthreeScrambledFracPointed & \EthreeScrambledUsePointed & \EthreeScrambledHarm \\
\texttt{counterfactual} (\texttt{decoy}) & \texttt{gpt-6.2-astra} & \EthreeCounterfactualLminusG{} [\EthreeCounterfactualLminusGLo, \EthreeCounterfactualLminusGHi] & \PrimThreeHolm & \EthreeCounterfactualFracPointed & \EthreeCounterfactualUsePointed & \EthreeCounterfactualHarm \\
\midrule
\texttt{anon} & \SuppModel & +0.123 [-0.011, +0.257] & -- & 0.00 & 0/8 & 0/8 \\
\texttt{consistent} & \SuppModel & +0.279 [+0.088, +0.470] & -- & 0.00 & 0/8 & 0/8 \\
\texttt{scrambled} (unmarked) & \SuppModel & +0.106 [-0.032, +0.243] & 0.049 & 0.68 & 0/8 & 0/8 \\
\textbf{\texttt{clean\_counterfactual} (no \texttt{decoy})} & \SuppModel & +0.145 [+0.004, +0.285] & 0.020 & 0.62 & 2/8 & 0/8 \\
\bottomrule
\end{tabular}
}
\end{table}

\clearpage
\subsection{Four fitted programs}\label{app:derivations}
Listing~\ref{lst:rspw-derivations} gives the recorded edits in order. The first example shows why the placement of a random effect matters. The last two show where a proposed feature enters a fitted expression.

\paragraph{Random amplitude.}
In nonlinear mixed-effects world \texttt{C7\_\_s10} ($\eta(x)=0.3x_0+(2.0+a_g)\exp(-0.6x_1)$, $a_g\sim\mathcal{N}(0,0.7^2)$, oracle $+1.229$), root-only \texttt{G0} attains $+0.480$ ($39\%$), outer \texttt{G1} at $+0.641$, and frozen \texttt{PATCH} at $+0.584$. Without model calls, \rspbase{} places \texttt{RE}$(\text{loc},\mathrm{rw1}(x_6))$, wraps the sum and latent effect in \texttt{MUL}$(\text{root},\exp(-0.5x_1))$, and restores the linear backbone via \texttt{MUL}$(\text{slot}_0,\exp(+0.5x_1))$, yielding $+1.218$ ($99.1\%$ of the oracle gain) with certified $L_{\mathrm{all}}\ge 0.903$, $L_{\mathrm{int}}\ge 0.827$, \texttt{MUL} $\ge 0.776$, \texttt{RE} $\ge 0.827$ ($w_T=1.000$).

The second example, \texttt{F1\_ramp\_\_s10}, has mean proportional to $q_1q_2/r^2$ with a group-specific amplitude. Here the random effect entered at step eight. The gain was $0.678$ against an oracle gain of $0.697$, although the lower bound for the group of random effects was only $0.593$. The first comparison measures prediction, the second concerns weight in a mixture.

\paragraph{French Grid Load and Airfoil.}
On this post-cutoff table, \rspbase{} adds 2D location/scale latent cells, a temperature hinge, and Student-$t$ lift ($+0.280$ vs.\ \texttt{G0} $+0.048$, \texttt{mgcv} $-0.102$); 2-call \rspllm{} multiplies an interior slot by $\log(1+e^{(12-x_0)/2})\sqrt{x_3}$ with gain $+0.783$, compared with \texttt{XGB-Cal} ($+0.457$) and the 7-turn agent ($+0.704$; Listing~\ref{lst:rspw-derivations}).

On Airfoil, three successive multiplications introduced features of log frequency. The resulting gain was $0.879$, compared with $0.571$ without the extra features. The lower bound for the set of programs using those features was $0.529$. The mixture fitted on $T$ assigned that set weight $0.749$.

\begin{lstlisting}[basicstyle=\ttfamily\fontsize{7.2}{9}\selectfont,caption={Four derivations from the Block~3 records},label={lst:rspw-derivations}]
# 1. C7__s10 (Random-amplitude nonlinear mixed model: eta = 0.3*x0 + (2 + a_g)*exp(-0.6*x1), G=30)
#    Lockbox T: Oracle +1.229 | G0 +0.480 | G1 +0.641 | RSP-Base +1.218 (99.1% Oracle; 0 LLM calls)
#    RSP-Certify (K=10, M_G=75): J_all>=0.903, J_int>=0.827, MUL>=0.776, RE>=0.827 (all w_T=1.000)
  1. RE((7,'icpt'), rw1(x6)) -> 2. PRUNE(7,4) -> 3. ADD(8, sincos(x1)[w=1]) [+0.502, p=0.035]
  4. PRUNE(7,5) -> 5. MUL(('root','loc'), exp(x1)[r=-0.5]) [+0.153, p<0.001]
  6. MUL((7,0), exp(x1)[r=0.5]) [+0.067, p<0.001] -> 7. PRUNE(8,0)

# 2. F1_ramp__s10 (Feynman q1*q2/r^2 with grouped random amplitude, G=30)
#    Lockbox T: Oracle +0.697 | G0 +0.343 | G1 +0.456 | Agent +0.676 | RSP-Base +0.678 (97.3% Oracle)
#    RSP-Certify (K=13, M_G=60): J_all>=0.808, J_int>=0.599, MUL>=0.599, RE>=0.593 (all w_T>=0.976)
  1. RE((7,'icpt'), ps(x2)) -> 2. PRUNE -> 3. MUL(('root','loc'), exp(x2)[r=-0.5]) [+0.107, p<0.001]
  4. PRUNE -> 5. RE((6,1), ps(x0)) -> 6. MUL(('root','loc'), eq(x5)==15) -> 7. ADD(6, hinge(x2)@q0.35)
  8. RE((14,'icpt'), iid(x5)) [random amplitude group effect] -> 9. RE((9,0), ps(x2))

# 3. p2_real_fr_load__rspw (Post-cutoff French Electricity Grid Load, Gaussian -> Student-t)
#    Lockbox T: G0 +0.048 | mgcv -0.102 | XGB-Cal +0.457 | Agent +0.704 | RSP-Base +0.280 | RSP-LLM +0.783
  [RSP-Base]: RE((10,'icpt'),cell(x5x6)) -> PRUNE -> ADD(10,hinge(x0)@q0.35) -> LIFT(t) -> RE((11,'icpt'),cell(x8x5))
  [RSP-LLM]: RE((10,'icpt'),cell(x5x6)) -> PRUNE -> MUL((10,7), expr[log1p(exp((12-x0)/2))*sqrt(x3)]) [+0.090, p=0.045]
             -> PRUNE -> MUL(('root','loc'), hinge(x0)@q0.50) -> RE((10,0),iid(x5)) -> PRUNE -> LIFT(t)

# 4. real_airfoil_self_noise__rspw (NASA Airfoil Acoustics; J_LLM certified: L_LLM >= 0.529, w_T=0.749)
#    Lockbox T: G0 +0.308 | G1 +0.360 | RSP-Base +0.571 | RSP-LLM (2 calls) +0.879
  [RSP-LLM]: Strouhal-number log-frequency atoms multiplied into interior slots (+0.2844, +0.0777, +0.0468)
\end{lstlisting}

\clearpage
\section{Call budgets and residual information}\label{app:lplus}

The two calls in Section~\ref{sec:buys} serve different purposes. A feature can be missing from the search alphabet, or the proposer may lack the information needed to choose among features. To distinguish these explanations we varied the alphabet, the number of calls and access to residuals. Two further studies asked what could be learned outside the observed support. The three studies were registered separately after Blocks~1--4 (\texttt{rsp\_w\_ext/}, \texttt{rsp\_id/} and \texttt{rsp\_ho/}). SHA-256 comparisons confirmed that the original outputs were unchanged.

\subsection{Additional calls on the same development sample}\label{app:lplus-twocall}

The study used $66$ new Tier~1 tasks and $22$ Tier~2 tables from Block~1 initialized at the saved \rspbase{} fits ($16.50$ million tokens, $132.7$ CPU-hours). The first comparison was on $20$ new real tables. The mean difference between adaptive \rspllm{}+ and the original two-call \rspllm{} was $-0.0007$ nats ($90\%$ CI $[-0.0161,0.0147]$, $p=0.532$). The fixed sequence stopped here. The remaining contrasts in Table~\ref{tab:lplus-hyp} are descriptive.

\paragraph{Search space.}
We supplied a summary of out-of-fold node adjoints on $D$ of at most $2{,}000$ tokens. The additional edits were smooth atoms \texttt{xap}$(X;p)$ with at most three parameters screened by the supremum of a Rao statistic on a $27$-point grid, a link from location to scale (\texttt{SCALE\_LINK}), latent effects indexed by composite keys, and typed macros of up to four edits. Each edit retained the provenance required by Law~W8. The control \rspbase{}+ had the same search space and depth limit of $14$, with no model calls.

All seven preliminary checks passed. Nested warm starts succeeded on $200/200$ cases, deletion agreed with replay on $1{,}303/1{,}303$, and the empirical null familywise rejection rate was $0.1075$ at nominal level $0.10$. The maximum derivative discrepancy was $0.0$. There were $0/88$ leakage flags and agreement in both checks of nested call sequences.

\begin{figure}[!ht]
  \centering
  \includegraphics[width=0.95\textwidth]{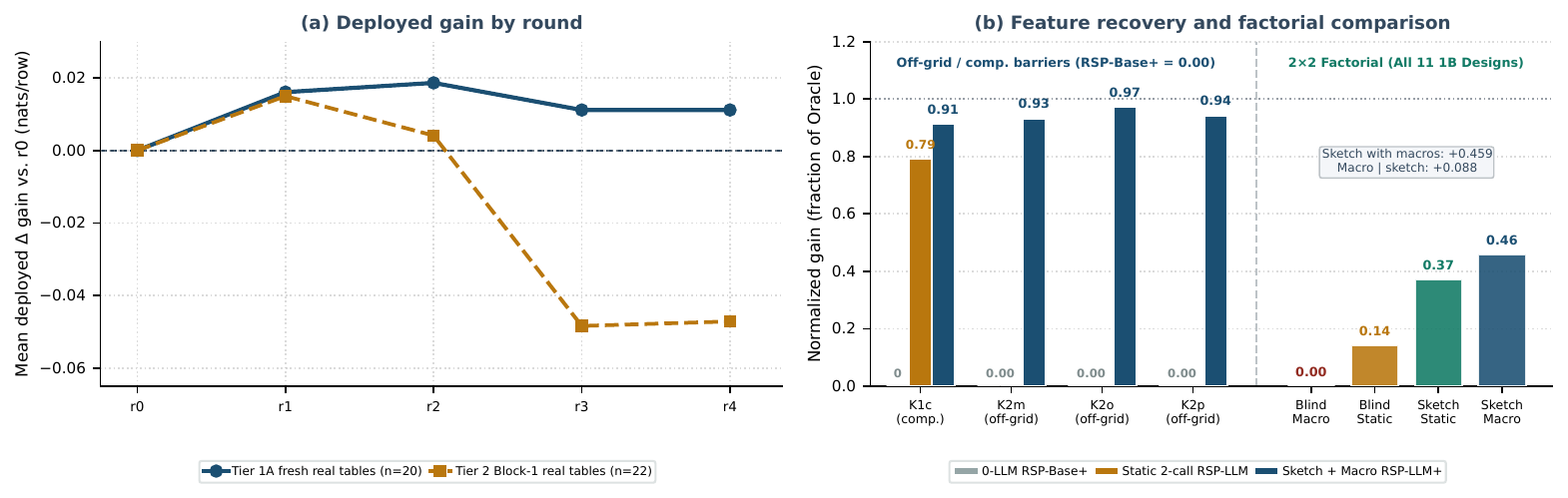}
  \vspace{-0.45em}
  \caption{\textbf{Call budget and feature recovery.} (a) Deployed gain relative to $r_0$ on the $20$ new and $22$ previously studied tables. (b) Normalized gain for \texttt{K1c}, \texttt{K2m}, \texttt{K2o} and \texttt{K2p}. With both summaries and macros the gains range from $91\%$ to $97\%$ of the oracle gain.}
  \label{fig:app-v35-lplus}
\end{figure}

\paragraph{Repeated use of the validation folds.}
We omitted the budget from the prompt. Thus the first $r$ calls of a four-round run give the trajectory under each fixed budget $r=1,\ldots,4$ and allow a stopping rule based on $D$ alone. On Tier~1A the highest mean deployed gain was $+2.5090$ at $r=2$, falling to $+2.5016$ at $r=4$. On Tier~2 it was $+2.0000$ at $r=1$, with $+1.9366$ at $r=3$ and $+1.9379$ at $r=4$ (Figure~\ref{fig:app-v35-lplus}a, Table~\ref{tab:lplus-curve}). Reuse of the same five folds may contribute to this decline.

A plateau in predictive gain need not imply that the proposals have converged. Distinct features yield the same fit if both fail screening. One could adapt two diagnostics for model collapse to the proposals before screening. In place of response embeddings, use the standardized feature vectors $(\phi(x_i))_{i\in D}$ and track their pairwise distances \citep{wang2025web} or the spectrum of their Gram matrix \citep{gu2026sigma} across rounds.

On twelve matched tables we compared the merged proposal at $r_2$ with a staged proposal allowing up to two rounds of three calls. Both procedures could stop before the first call, and staging could also stop after one round. The merged and staged proposals used $20$ and $36$ calls in total ($0.463$ and $0.794$ million tokens), respectively. The mean difference was $+0.0161$ nats, with three positive differences and no negative differences among the non-ties. The interval includes zero.

\begin{table}[!ht]
\centering
\caption{Tier~1 fixed sequence (one-sided $\alpha=0.05$). Only P1 was tested. Tier~1B averages two seeds per design.}\label{tab:lplus-hyp}
\scriptsize\renewcommand{\arraystretch}{1.25}
\setlength{\tabcolsep}{4.0pt}
\adjustbox{max width=\textwidth}{%
\begin{tabular}{@{}llcrrccl@{}}
\toprule
ID & Contrast & Unit & $n$ & Mean & $90\%$ CI & One-sided $p$ & Verdict \\
\midrule
\textbf{P1} & adaptive \rspllm{}+ $-$ frozen \rspllm{} & 1A real table & 20 & $-0.0007$ & $[-0.0161,\; +0.0147]$ & $0.532$ & \textbf{Not confirmed (stops seq.)} \\
P2 & adaptive \rspllm{}+ $-$ \rspbase{}+ (0-LLM) & 1A real table & 20 & $-0.0058$ & $[-0.0236,\; +0.0120]$ & $0.710$ & Not tested (descriptive) \\
P3 & Norm.\ adaptive \rspllm{}+ $-$ \rspbase{}+ & 1B barrier design & 11 & $+0.3453$ & $[+0.0874,\; +0.6033]$ & $0.018$ & Descriptive \\
P4 & adaptive \rspllm{}+ $-$ \texttt{Agent} $+ 0.10$ & 1A real table & 20 & $-0.1529$ & $[-0.2859,\; -0.0200]$ & $0.969$ & Descriptive \\
\bottomrule
\end{tabular}}
\vspace{1.5pt}
\begin{minipage}{\textwidth}\scriptsize
\textbf{Tier-1A mean deployed gains (commits in parentheses):} \rspbase{} $+2.4945$ ($6/20$); \rspllm{} $+2.4998$ ($7/20$); \textbf{\rspbase{}+ $+2.5049$ ($7/20$)}; \rspllm{}+ $+2.4991$ ($7/20$); \texttt{Agent} $+2.7520$ ($15/20$).
\textbf{Guardrails:} Null commits $0/12$; Law-W8 replay $72/72$ ($100\%$); $T$-consistency $109/109$; maximum harm vs.\ \rspbase{} $0.000$ ($4/4$ twins); leakage $4/419$ built prompts blocked before sending (\textbf{$0/4$ sent}).
\end{minipage}
\end{table}

\begin{table}[!ht]
\centering
\caption{Mean deployed gains on $T$ after up to $r$ calls from a common sequence. Nats per million tokens use the sum of gains over $r_0$.}\label{tab:lplus-curve}
\scriptsize\renewcommand{\arraystretch}{1.25}
\setlength{\tabcolsep}{4.3pt}
\adjustbox{max width=\textwidth}{%
\begin{tabular}{@{}lrrrrrr@{}}
\toprule
Suite / Metric & $r_0$ (0 calls) & $r_1$ & $r_2$ & $r_3$ & $r_4$ & Adaptive \\
\midrule
\textbf{Tier 1A fresh real ($n=20$):} mean dep.\ (nats) & $+2.4904$ & $+2.5065$ & $\mathbf{+2.5090}$ & $+2.5016$ & $+2.5016$ & $+2.4991$ \\
\quad Cum.\ tokens (M) / nats per 1M tok vs.\ $r_0$ & $0.00$ / -- & $0.34$ / $\mathbf{+0.937}$ & $0.74$ / $+0.504$ & $1.19$ / $+0.187$ & $1.67$ / $+0.134$ & $0.60$ / $+0.291$ \\
\textbf{Tier 2 Block-1 real ($n=22$):} mean dep.\ (nats) & $+1.9850$ & $\mathbf{+2.0000}$ & $+1.9891$ & $+1.9366$ & $+1.9379$ & $+1.9307$ \\
\quad Cum.\ tokens (M) / nats per 1M tok vs.\ $r_0$ & $0.00$ / -- & $0.47$ / $\mathbf{+0.707}$ & $1.01$ / $+0.089$ & $1.63$ / $-0.652$ & $2.33$ / $-0.445$ & $1.33$ / $-0.895$ \\
\textbf{Tier 1B barriers ($n=22$):} mean dep.\ (raw nats) & $+0.0000$ & $+0.0620$ & $+0.0634$ & $+0.0716$ & $\mathbf{+0.0726}$ & $+0.0620$ \\
\quad Cum.\ tokens (M) / nats per 1M tok vs.\ $r_0$ & $0.00$ / -- & $0.29$ / $\mathbf{+4.775}$ & $0.56$ / $+2.470$ & $0.86$ / $+1.841$ & $1.18$ / $+1.357$ & $0.29$ / $+4.775$ \\
\bottomrule
\end{tabular}}
\vspace{1.5pt}
\begin{minipage}{\textwidth}\scriptsize
\textbf{Direct \texttt{2$\times$3} Ablation ($n=12$ Tier-1A tables):} \rspllm{}+ ($r_2$, up to 2 calls) $-$ \texttt{2$\times$3 (up to 6 calls)} $= \mathbf{+0.0161}$ nats, $90\%$ CI $[-0.0035, +0.0358]$ ($3\text{W}/9\text{T}/0\text{L}$).
\end{minipage}
\end{table}

\subsection{Features outside the search grid}\label{app:lplus-necessity}

On the real tables \rspbase{}+ averaged $+2.5049$ nats and \rspllm{}+ averaged $+2.4991$. On French Grid Load in Tier~2, expanding the deterministic alphabet alone gave $+0.810$, compared with $+0.783$ for \rspllm{} and $+0.704$ for the agent. The agent had the highest Tier~1A mean ($+2.7520$, deployed on $15/20$ tables). Its cached programs included dense Gaussian processes with multiple kernels. Consequently, this comparison varies the model class as well as the number of calls.

\paragraph{A factorial comparison.}
For \texttt{K2m}, \texttt{K2o} and \texttt{K2p}, the relevant continuous parameter falls between grid points. Neither \rspbase{}+ nor the original \rspllm{} recovered any oracle gain. With macros available, providing the node summaries raised average normalized gain across the eleven designs from $0.000$ to $0.459$ (Table~\ref{tab:lplus-barrier}). On the three \texttt{K2} designs, recovery ranged from $93\%$ to $97\%$.

One interpretation is a reduction in the number of directions screened. If $m$ proposals replace an enumeration of $|\mathcal H_k|$ directions, a squared signal $n\kappa^2$ in the range $2\log m<n\kappa^2<2\log|\mathcal H_k|$ lies between the two usual leading-order thresholds for maxima of independent squared Gaussian scores. The directions here are dependent and chosen on $D$. The comparison is a heuristic for the observed difference.

\paragraph{Stopping and the choice of comparator.}
Admission against $P^{(0)}$ can select a program worse than the incumbent. The loss on Tier~2 \texttt{yacht} was $1.504$ nats. A direct comparison with the incumbent would address this question. The omnibus stopping checks (\texttt{E0/E2}) stopped search early in six of eleven designs. On \texttt{K1i} the gain was $0.00$, compared with $0.70$ for \rspllm{}. On the eighteen Tier~2 tables with a defined query, certification of $J_{\mathrm{LLM}+}$ increased from six to ten.

\clearpage
\begin{table}[!ht]
\centering
\caption{Tier~1B normalized gains. The upper panel averages two seeds. The factorial comparison varies residual summaries and macros at seed 501.}\label{tab:lplus-barrier}
\footnotesize
\setlength{\tabcolsep}{3pt}
\begin{tabular*}{\linewidth}{@{\extracolsep{\fill}}lrrrrr@{}}
\toprule
\multicolumn{6}{@{}l}{\emph{Tier 1B. Normalized gains averaged over two seeds}}\\
 & True & \rspbase{} & \rspbase{}+ & \rspllm{} & \rspllm{}+\\
Design & (nats) & & & (static) & adaptive (fixed $r=4$)\\
\midrule
\texttt{K1c} (null-main comp.) & $0.099$ & $0.00$ & $0.00$ & $0.79$ & $\mathbf{0.91}$ ($0.89$) \\
\texttt{K2m} (off-grid param.) & $0.253$ & $0.00$ & $0.00$ & $0.00$ & $\mathbf{0.93}$ ($0.86$) \\
\texttt{K2o} (off-grid param.) & $0.092$ & $0.00$ & $0.00$ & $0.00$ & $\mathbf{0.97}$ ($0.88$) \\
\texttt{K2p} (off-grid param.) & $0.214$ & $0.00$ & $0.00$ & $0.00$ & $\mathbf{0.94}$ ($0.89$) \\
\texttt{K1i} (aborted by \texttt{E0/E3}) & $0.343$ & $0.00$ & $0.00$ & $\mathbf{0.70}$ & $0.00$ ($0.00$) \\
\texttt{KXg / KXl} (\texttt{E2@1} stop) & $0.183$ & $0.00$ & $0.10$ & $0.00$ & $0.12$ ($\mathbf{0.53}$) \\
4 hard designs (\texttt{K1g/k, KXk/m}) & $0.097$ & $0.00$ & $0.00$ & $0.00$ & $0.00$ ($0.00$) \\
\textbf{All 11 1B Designs} & -- & $0.00$ & $0.02$ & $0.14$ & $\mathbf{0.36}$ ($\mathbf{0.42}$) \\
\bottomrule
\end{tabular*}\par\smallskip
\begin{tabular*}{\linewidth}{@{\extracolsep{\fill}}lrr@{}}
\toprule
\multicolumn{3}{@{}l}{\emph{Two-round factorial comparison, $11$ designs}}\\
Condition or contrast & Mean & $90\%$ CI\\
\midrule
Blind + Macro & $0.000$ & -- \\
Blind + Static (\rspllm{}) & $0.141$ & -- \\
Sketch + Static & $0.371$ & -- \\
\textbf{Sketch + Macro (\rspllm{}+, $r=2$)} & $\mathbf{0.459}$ & -- \\
\addlinespace
Sketch effect (macro) & $\mathbf{+0.459}$ & $[+0.207,\; +0.711]$ \\
Sketch effect (static) & $+0.230$ & $[-0.053,\; +0.513]$ \\
Macro effect (sketch) & $\mathbf{+0.088}$ & $[+0.001,\; +0.174]$ \\
Macro effect (blind) & $-0.141$ & $[-0.312,\; +0.031]$ \\
\bottomrule
\end{tabular*}

\end{table}

\subsection{Replication with \SuppModel}\label{app:lplus-gemini}
The replication used $108$ blind calls, with no tool calls or leakage flags. On twelve new tables the mean deployed gain was $+0.8852$ at each of rounds two through four, $0.0099$ nats below $r_0$ ($+0.8951$). Two programs admitted against the anchor lost ground relative to the incumbent (Table~\ref{tab:gem-lplus-1a}).

On \texttt{K1c}, \SuppModel{} obtained $0.53$ without a residual summary and \texttt{gpt-6.2-astra} obtained $0.00$. On the six \texttt{K2} instances both models scored $0.00$ without the summary. With it, \SuppModel{} recovered $86\%$--$97\%$ of the oracle gain. The estimated effect on the four core designs was \GemCoreSketchEff{} (Table~\ref{tab:gem-lplus-1b}).

\begin{table}[!ht]
\centering
\caption{Deployed gains by round for \SuppModel{} on twelve Tier~1A tables.}\label{tab:gem-lplus-1a}
\adjustbox{max width=\textwidth}{
\scriptsize
\begin{tabular}{@{}lrrrrrr@{}}
\toprule
Metric (\SuppModel, 12 Tier-1A real tables) & $r_0$ & $r_1$ & $r_2$ & $r_3$ & $r_4$ & Adaptive \\
\midrule
Mean deployed gain (nats) & +0.8951 & +0.8871 & +0.8852 & +0.8852 & +0.8852 & +0.8850 \\
Delta vs.\ $r_0$ (nats) & $+0.0000$ & -0.0080 & -0.0099 & -0.0099 & -0.0099 & -0.0102 \\
Cum.\ tokens (M) & $0.00$ & 0.61 & 1.25 & 1.95 & 2.74 & 0.79 \\
\bottomrule
\end{tabular}
}
\end{table}

\begin{table}[!ht]
\centering
\caption{Fraction of oracle gain recovered on Tier~1B. The four-design contrast holds the number of rounds fixed at two.}\label{tab:gem-lplus-1b}
\adjustbox{max width=\textwidth}{
\scriptsize
\begin{tabular}{@{}lrrrrr@{}}
\toprule
1B Barrier Design (Mean of 2 Seeds) & \rspbase{}+ (0-LLM) & \rspllm{}+ (\texttt{gpt-6.2}) & \rspllm{}+ $r_2$ (Gemini) & adaptive \rspllm{}+ (Gemini) & \texttt{Blind+Macro} (Gemini) \\
\midrule
\texttt{K1c} & $0.00$ & 0.91 & 0.86 & 0.84 & 0.53 \\
\texttt{K2m} & $0.00$ & 0.93 & 0.94 & 0.93 & 0.00 \\
\texttt{K2o} & $0.00$ & 0.97 & 0.96 & 0.97 & 0.00 \\
\texttt{K2p} & $0.00$ & 0.94 & 0.93 & 0.94 & 0.00 \\
\texttt{K1i} & $0.00$ & 0.00 & 0.29 & 0.00 & -- \\
Other 6 barrier designs & $0.03$ & $0.04$ & 0.09 & 0.05 & -- \\
\midrule
\textbf{All 11 1B Designs} & $0.02$ & $0.36$ & \textbf{0.41} & \textbf{0.37} & -- \\
\textbf{4 Core Designs (Sketch $-$ Blind)} & -- & -- & \multicolumn{3}{r}{Mean +0.79 [90\% CI +0.43, +1.15]} \\
\bottomrule
\end{tabular}
}
\end{table}

\clearpage
\subsection{Extrapolation and hidden outcomes}\label{app:lplus-offsupport}
A confidence set for weights on fitted distributions need not identify an outcome outside the observed support. We examined two versions of this problem, each with a prespecified stopping rule.

\paragraph{Continuous outcomes (\texttt{ID-RSP}).}
We intersected the regions $R_\alpha$, $R_\alpha^{\mathrm{lin}}$ and $C_\beta$ with shape and range restrictions from the documentation ($\alpha=0.10$). Each of $24$ simulated designs (\texttt{W1}) has two continuations with the same law on the observed support. Under the true restrictions both $R_\alpha$ and $R_\alpha^{\mathrm{lin}}$ covered all targets, with no false alarms in $48$ cases. The mixture region $C_\beta$ missed $7/144$ targets and cannot in general be used as an identification region. For $R_\alpha^{\mathrm{lin}}$ there were $33$ misses across the restriction settings. At the true support values the optimization was feasible in six cases and the overshoot was at most $\mu^{\star\top}t$ in all six. The other $27$ problems were infeasible, so no such multiplier was available. With the multiplier at the reported optimum the corresponding bound held in $18/33$ cases.

In the $31$ real-data folds (\texttt{W2}), none of the $75$ target intervals was bounded on both sides. For $64\%$ of the covariates defining the cut we found no documented restriction, and for $24\%$ we found only one-sided monotonicity. Without these restrictions, \texttt{CQR}, \texttt{Deriv.-range} and \texttt{GP} gave coverage of $0.987$, $0.960$ and $0.853$, respectively. The study stopped at Stage~A. The $80{,}230$ linear programs had a maximum gap of $1.63\times10^{-10}$ and required no model calls (Table~\ref{tab:idrsp-stageA}).

\begin{table}[!ht]
\centering
\caption{\texttt{ID-RSP}. W1 uses true restrictions under saturating (S) and accelerating (A) continuations. Recall is the fraction of false restrictions released under \texttt{WRONG}. W2 uses documented restrictions. IS denotes interval score.}\label{tab:idrsp-stageA}
\footnotesize
\begin{tabular*}{\linewidth}{@{\extracolsep{\fill}}lrrrr@{}}
\toprule
\multicolumn{5}{@{}l}{\emph{W1. Paired simulations, $144$ targets}}\\
Method & Coverage (S/A) & Median IS & Length/oracle & Recall \\
\midrule
$R_\alpha$ (cert.\ union) & $1.000/1.000$ & $3.55$ & $2.03\times$ & $0.639$ \\
$R_\alpha^{\mathrm{lin}}$ (convex) & $1.000/1.000$ & $2.84$ & $1.72\times$ & $0.694$ \\
$C_\beta$ (simplex) & $0.944/0.958$ & $1.74$ & $1.17\times$ & $0.972$ \\
\texttt{CQR} / \texttt{Deriv.-range} & $0.896$ / $1.000$ & $4.05$ / $7.51$ & -- & -- \\
\texttt{GP} / \texttt{Engr.} / \rspbase{} & $.60/.65/.63$ & $.93/1.07/.80$ & -- & -- \\
\bottomrule
\end{tabular*}\par\smallskip
\begin{tabular*}{\linewidth}{@{\extracolsep{\fill}}lrrrrr@{}}
\toprule
\multicolumn{6}{@{}l}{\emph{W2. Real data, $31$ folds and $75$ targets}}\\
Method & Coverage & Two-sided & One-sided & Unbounded/empty & Median IS \\
\midrule
$R_\alpha$ (local SQP) & $0.987$ & $0$ & $18$ ($24\%$) & $57 / 0$ & $\infty$ \\
$R_\alpha^{\mathrm{lin}}$ (cert.) & $0.880$ & $0$ & $11$ ($15\%$) & $55 / 9$ & $\infty$ \\
$C_\beta$ (cert.) & $0.907$ & $0$ & $14$ ($19\%$) & $55 / 6$ & $\infty$ \\
\texttt{CQR} / \texttt{Deriv.-range} & $0.987$ / $0.960$ & $75$ & -- & -- & $1.94$ / $2.09$ \\
\texttt{GP} / \texttt{Engr.} / \rspbase{} & $.85/.73/.59$ & $75$ & -- & -- & $1.25/2.36/3.80$ \\
\bottomrule
\end{tabular*}
\end{table}

\paragraph{Binary outcomes (\texttt{RSP-HO}).}
The second study used $21$ tables and $137$ folds in Stages~0--3 ($209$ calls, $3.90$ million tokens, Table~\ref{tab:rspho-summary}). We formed simultaneous Clopper--Pearson intervals for the saturated risk cells ($\alpha=0.10$). The language model supplied linear restrictions on the contrasts and means $(\Delta_{\mathrm{adj}},\Delta_{\mathrm{mar}},\mu_h)$. We used public surveys, Tier~3 exceedances and four tables released after May 2026. We repeated the analysis with anonymized prompts and reversed or tripled the contrasts on $65$ folds.

The fraction of conditional contrasts with the correct sign was $0.972$ with or without the names. The method \texttt{L-tight} had lower interval scores than the numerical comparators at $n_a=0$ (median/mean IS $0.089/0.150$ vs.\ \texttt{B2} $0.416/0.507$, \texttt{AIPW} $0.326/0.786$) and improved on \texttt{PPI}/\texttt{B0a} at $n_a=25$ ($0.105/0.144$ vs.\ $0.310/0.324$). The overshoot was at most $\sum_k\lambda_k t_k$ on all $585$ misses in the prespecified evaluation and all $775$ in the subsequent analyses ($1{,}360$ in total). The corresponding count in Stages~1--2 was $24/24$. The release rate for true restrictions was at most $0.003$.

\clearpage
\paragraph{Interval width and coverage.}
Direct prompting (\texttt{L1}) and the coding agent (\texttt{A1}) gave narrower intervals for individual means. The three mean interval scores for \texttt{L1} were $0.116$, $0.154$ and $0.089$ without audits and $0.104$, $0.124$ and $0.076$ at $n_a=100$. In Stage~1, subtraction across folds in a single prompt could reveal an outcome. We discarded that batch ($0.32$ million tokens) and repeated it with at most one fold of a given table per prompt.

 Simultaneous cell boxes imposed a $0.054$ median width floor on mid-sized post-cutoff tables. Reversing or tripling the contrasts reduced coverage for every knowledge-based method at $n_a=0$ ($0.16$--$0.51$) and $n_a=100$ audits recovered ledger coverage only to $0.53$--$0.70$ vs.\ \texttt{PPI} $0.89$--$0.90$. Compiling \texttt{A1} into our reference (\texttt{A1-priced}) introduced a mismatch between the two reference distributions.

\begin{table}[!ht]
\centering
\caption{Hidden-group means (\texttt{RSP-HO}). The $90\%$ interval score is width plus $20$ times the distance to the interval. Both stress tests use the same $65$ folds.}\label{tab:rspho-summary}
\footnotesize
\renewcommand{\arraystretch}{.94}
\begin{tabular*}{\linewidth}{@{\extracolsep{\fill}}llrrrrr@{}}
\toprule
Method & Statistic & Pre-cutoff & Anonymized & Post-cutoff & Reversed & Tripled\\
& Folds & 76 & 76 & 39 & 65 & 65\\
\midrule
\multicolumn{7}{@{}l}{\emph{No audit ($n_a=0$)}}\\
\texttt{B2} & Coverage & 0.95 & 0.95 & 1.00 & 0.94 & 0.71 \\
 & Median IS & 0.416 & 0.416 & 0.336 & 0.419 & 0.532 \\
 & Mean IS & 0.507 & 0.507 & 0.344 & 0.510 & 1.279 \\
\addlinespace[2pt]
\texttt{L} & Coverage & 0.96 & 0.96 & — & 0.45 & 0.48 \\
 & Median IS & 0.170 & 0.202 & -- & 1.000 & 1.000 \\
 & Mean IS & 0.387 & 0.400 & -- & 1.249 & 1.370 \\
\addlinespace[2pt]
\texttt{L-v2} & Coverage & 0.95 & 0.95 & — & 0.45 & 0.41 \\
 & Median IS & 0.140 & 0.158 & -- & 0.409 & 0.386 \\
 & Mean IS & 0.227 & 0.216 & -- & 1.047 & 1.260 \\
\addlinespace[2pt]
\texttt{L-tight} & Coverage & 0.94 & 0.92 & 0.95 & 0.48 & 0.31 \\
 & Median IS & 0.089 & 0.126 & 0.063 & 0.348 & 1.197 \\
 & Mean IS & 0.150 & 0.197 & 0.122 & 1.407 & 1.522 \\
\addlinespace[2pt]
\texttt{L1} & Coverage & 0.94 & 0.91 & 0.93 & 0.33 & 0.16 \\
 & Median IS & 0.100 & 0.130 & 0.047 & 0.274 & 1.081 \\
 & Mean IS & 0.116 & 0.154 & 0.089 & 1.432 & 1.487 \\
\addlinespace[2pt]
\texttt{A1} & Coverage & 1.00 & 1.00 & 0.88 & 0.20 & 0.20 \\
 & Median IS & 0.100 & 0.094 & 0.046 & 0.841 & 1.376 \\
 & Mean IS & 0.115 & 0.114 & 0.047 & 2.452 & 1.891 \\
\midrule
\multicolumn{7}{@{}l}{\emph{Random audit ($n_a=100$)}}\\
\texttt{PPI} & Coverage & 0.89 & 0.89 & 0.91 & 0.90 & 0.89 \\
 & Median IS & 0.144 & 0.144 & 0.120 & 0.154 & 0.150 \\
 & Mean IS & 0.150 & 0.150 & 0.130 & 0.151 & 0.139 \\
\addlinespace[2pt]
\texttt{B0a} & Coverage & 0.92 & 0.92 & 0.94 & 0.92 & 0.94 \\
 & Median IS & 0.167 & 0.167 & 0.138 & 0.170 & 0.158 \\
 & Mean IS & 0.162 & 0.162 & 0.136 & 0.156 & 0.138 \\
\addlinespace[2pt]
\texttt{L-tight} & Coverage & 0.91 & 0.91 & 0.94 & 0.66 & 0.60 \\
 & Median IS & 0.096 & 0.119 & 0.062 & 0.169 & 0.268 \\
 & Mean IS & 0.125 & 0.152 & 0.089 & 0.388 & 0.386 \\
\addlinespace[2pt]
\texttt{L-tight-cond} & Coverage & 0.94 & 0.93 & 0.96 & 0.69 & 0.70 \\
 & Median IS & 0.107 & 0.133 & 0.094 & 0.169 & 0.138 \\
 & Mean IS & 0.124 & 0.138 & 0.115 & 0.348 & 0.311 \\
\addlinespace[2pt]
\texttt{L1A} & Coverage & 0.92 & 0.89 & 0.92 & 0.55 & 0.48 \\
 & Median IS & 0.094 & 0.114 & 0.049 & 0.193 & 0.236 \\
 & Mean IS & 0.104 & 0.124 & 0.076 & 0.363 & 0.426 \\
\bottomrule
\end{tabular*}\par
\begin{minipage}{\linewidth}\footnotesize
\texttt{B2} is a cross-cluster band requiring no model calls. \texttt{L} and \texttt{L-v2} use census contrasts and retain place names in the anonymized prompts. \texttt{L-tight} uses stated $90\%$ ranges and \texttt{L-tight-cond} uses conditional ranges only. \texttt{A1} uses five folds per setting. \texttt{PPI} adds the mean audit residual to the predicted mean \citep{angelopoulos2023ppi}. \texttt{B0a} uses the audit alone and \texttt{L1A} uses \texttt{L1} as an anchor.

Other pre-cutoff results (coverage, median IS, mean IS) were $(0.08,0.940,\text{--})$ for the observed mean, $(0.14,0.525,1.081)$ for cell regression and $(0.34,0.326,0.786)$ for \texttt{AIPW}. At $n_a=25$, \texttt{L-tight}, \texttt{PPI} and \texttt{B0a} gave $(0.92,0.105,0.144)$, $(0.85,0.310,0.324)$ and $(0.94,0.339,0.316)$, respectively.
\end{minipage}
\end{table}

\clearpage
\section{Depth-zero search and domain knowledge}\label{app:v3-ir}\label{app:programs}\label{app:v3-bench}
At a channel root the path derivative within that channel is one. An additive edit there tests a direction specified directly as a function of $x$. The depth-zero experiments ask how much can be learned from these tests and a summary of the residuals before allowing edits at interior nodes. The V3 study uses separate unit-disjoint splits. The comparisons with the multi-node search in Appendix~\ref{app:b1tables} use the seven matched splits.

\subsection{From residuals to candidate programs}\label{app:v3-controllers}
\begin{figure}[!ht]
  \centering
  \includegraphics[width=0.92\linewidth]{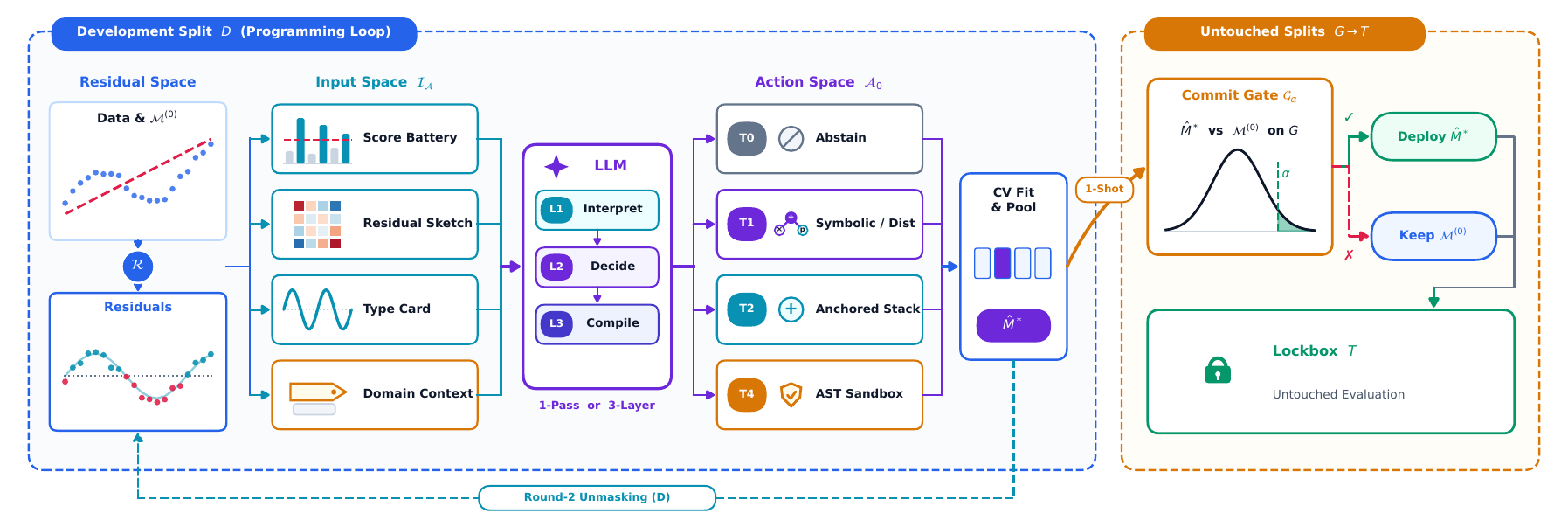}
  \vspace{-0.5em}
  \caption{Root-level search on disjoint units. The direct controller proposes a model in each pass. The three-layer controller separates interpretation, choice of model and compilation. We pool the candidate programs on $D$ and test the selected fit once on $G$ (Proposition~\ref{thm:gate}, Appendix~\ref{app:gate-v3}).}
  \label{fig:v3-arch}
\end{figure}

Write $\cP=\langle\cM^{(0)},\cR,\cA_0,\cI_\cA,\cG_\alpha\rangle$ for the anchor, residual calculation, admissible programs, information supplied to the proposer and admission rule (Figure~\ref{fig:v3-arch}, Algorithm~\ref{alg:v3-controllers}). Fivefold cross-validation by unit on $D$ supplies score and Dunn--Smyth quantile residuals \citep{dunn1996randomized}.

\paragraph{Information available to the proposer.}
The first input is a finite collection $E_\cA$ of Rao statistics indexed by action, with predicted gain $\widehat{\Delta\LS}_a=(\LM_a-2d_a)/(2n_D)$. The second, $R_{\mathrm{sketch}}$, gives six-bin univariate profiles, a $4\times4$ bivariate grid and $24$ rows stratified by residual magnitude, including both typical and extreme values. The third is the deterministic type description $S$. Only the named condition includes the fourth input, $C_{\mathrm{ctx}}$.

\paragraph{Admissible programs.}
We separate structural constants from fitted coefficients in the intermediate representation. The validator \texttt{validate\_v3\_spec} in \texttt{rsp\_v3/ir.py} checks this distinction. The former are restricted to $\{0,\ldots,8,10,12,16,24,52\}$ and the permitted quarter- and half-integers. Up to six continuous parameters \texttt{p[0..5]} are fitted by nested cross-validation on $D$. The four action codes have the following meanings.

\textbf{T0} (\texttt{ABSTAIN}),
\textbf{T1} (\texttt{SINGLE\_MODEL}/\texttt{REGIME\_MODEL}: symbolic mean/scale bases, harmonics, Student-$t$/Skew-$t$/NB2/ZIP/ZINB, smooth STAR regimes),
\textbf{T2} (\texttt{COMBINE}: our anchored version of convex log-score stacking \citep{yao2018using} over $2$--$3$ T1 members + $\cM^{(0)}$), and
\textbf{T4} (\texttt{ESCAPE\_PYTHON}: AST-sandboxed purely parametric estimator forbidding imports/trees/$k$-NN/isotonic smoothers, audited at $\alpha/2=0.025$).

\begin{algorithm}[!ht]
\caption{Direct and three-layer proposals, followed by selection on $D$}\label{alg:v3-controllers}
\scriptsize
\begin{algorithmic}[1]
\Require Unit-disjoint splits $D,G,T$, an anchor $\cM^{(0)}$ (Gaussian, logistic or Poisson), a type card $S$ and, for named inputs, context $C_{\rm ctx}$.
\State Fit the anchor by fivefold cross-validation by unit on $D$. Compute the score and quantile residuals and form $(E_\cA,R_{\rm sketch},S,C_{\rm ctx})$.
\State \emph{Direct.} Obtain the first proposals $\mathcal C_1$. Fit them by nested cross-validation on $D$, select a program by the rule below and recompute its residuals. Give the updated diagnostics to the proposer for a second set $\mathcal C_2$. Retain both sets and the anchor.
\State \emph{Three calls.} First interpret the numerical diagnostics and check them against the names. Then specify the model, including its family, regimes and penalties. Finally compile the specification, validate its syntax and constants, and fit the admissible programs on $D$.
\State \emph{Pooling.} For \texttt{RSP-Flagship} pool direct and three-call proposals from the available naming conditions. When both component fits differ from the anchor, also consider an anchored stack of the anonymous combined fit and the pooled three-call fit.
\State Select one fit on $D$, refit on all of $D$, and apply Eq.~\eqref{eq:gate-3cl} once on $G$ at level $0.05$. Evaluate the resulting choice on $T$.

\end{algorithmic}
\end{algorithm}

\paragraph{Selection on $D$.}
Let $L_u$ denote the out-of-fold log-score gain in unit $u$ and $S_u$ the decrease in secondary loss divided by the mean anchor loss (floored at $10^{-8}$). Write $\ell_L,\ell_S$ for the corresponding one-sided $95\%$ lower $t$ limits. We discard fits with either $t$ statistic below $-1$. Among the others the reference fit maximizes
\[
 R=(\ell_S)_++\tfrac12(\ell_L)_++\tfrac14(\ell_S+\tfrac12\ell_L).
\]
We retain the anchor if the maximum is at most $10^{-6}$. Otherwise, with $U_u=S_u+L_u/2$, we compare each fit having $R>0$ with the reference by the paired differences $U_{u,\rm ref}-U_u$. We take the simplest fit whose mean difference is at most half its standard error, breaking ties by larger $R$. The tolerance is on $U$, so it does not bound the shortfall in log score in Proposition~\ref{thm:pooling}.

\begin{proposition}[Directions missed by a finite collection of root scores]\label{prop:v3-blindspot}
Let $\cH_{\mathrm{bat}}=\mathrm{span}\{\phi_a:a\in\cA_{\mathrm{bat}}\}$ be the span of a fixed finite set of root directions. Suppose that $h^\star=\theta^\star-\theta^{(0)}$ satisfies
\[
 \E[w_0(X)h^\star(X)\phi(X)]=0\quad(\phi\in\cH_{\mathrm{bat}}),\qquad
 \E[w_0(X)h^\star(X)^2]=\kappa^2>0.
\]
In the Gaussian location model with known precision $w_0$ and regular, fixed-dimensional score blocks, the largest predicted gain is $O_p(n_D^{-1})$ for this fixed collection. The oracle gain is $\kappa^2/2$, and the population improvement from the span is zero. Thus for fixed $\kappa$ the gap persists as $n_D$ grows.
\end{proposition}
\begin{proof}
Assume independent observations, finite score variances and nonsingular limiting information for the identified directions. The population gain from adding $g$ is $\E[w_0 h^\star g]-\E[w_0g^2]/2$. Within the span it is maximized at zero. Without this restriction it is maximized at $g=h^\star$, giving the oracle value. The score in each block is centered by orthogonality, so its normalized sum is $O_p(1)$. The working information divided by $n_D$ converges to a positive definite matrix. Each quadratic score is therefore $O_p(1)$ and so is the maximum over the fixed collection. Dividing by $n_D$ gives the claim. The factor $\log(2|\cA_{\mathrm{bat}}|)$ in a union bound is constant here. A consistent sandwich normalization would give a $\chi^2_{d_a}$ limit. The working information used here need not give that limit under misspecification.
\end{proof}

For a smooth likelihood the local quadratic gain is $\kappa^2/2+o(\kappa^2)$. For a fixed departure, first-order orthogonality alone need not center the exact scores. Even a remainder of order $\|h^\star\|^3$ in $\E[u_0(Y,X)\phi_a(X)]$ would require control on the $n_D^{-1/2}$ scale for the central chi-square approximation.

For example, the odd interaction $h^\star(x)=x_0x_1x_2/(1+\frac12\sum_{j=0}^2x_j^2)$ may leave a pattern in conditional dispersion and in the signs of the largest residuals. These are available in $R_{\mathrm{sketch}}$ even when the individual score tests have little power. A proposal outside $\cH_{\mathrm{bat}}$ can use this information (Theorem~\ref{thm:sep}).

\paragraph{Programs fitted outside the grammar.}
No \texttt{T4} fit was deployed on the $78$ primary direct comparisons at low effort. At high effort, $76$ first calls and $24$ additional calls gave $76$ single-pass and $12$ three-pass comparisons, also with no \texttt{T4} deployments.

Across $144$ separate anonymous or named three-call fits, $14$ selected \texttt{T4} on $D$ and $12$ deployed it on nine distinct tasks. None was deployed on the $24$ null tasks. Repeating the test at $0.025$ retained $11$ of the $12$ deployments. This sensitivity check did not change the reported scores. Table~\ref{tab:t4-to-rspw} gives the corresponding model forms. Listing~\ref{lst:v3-programs} gives four examples.

\begin{table}[!ht]
\centering
\caption{Deployed \texttt{T4} fits on nine tasks and analogous graph terms (Lemma~\ref{lem:undo}). Gains are in nats, anonymous then named when both are shown.}\label{tab:t4-to-rspw}
\adjustbox{max width=\textwidth}{\scriptsize
\setlength{\tabcolsep}{3.6pt}
\begin{tabular}{@{}p{0.28\linewidth}p{0.34\linewidth}p{0.34\linewidth}@{}}
\toprule
V3 \texttt{T4} Task (V3 3L Gain) & Audited V3 Python Estimator & Corresponding \rspw{} terms \\
\midrule
\texttt{real\_energy\_cooling} \texttt{s0}/\texttt{s1} ($+0.519$/$+0.648$) & Geometry random effects ($s0$) and envelope shrinkage with height-specific variances ($s1$) & \texttt{RE} on geometry, with height effects on scale for $s1$ \\
\texttt{post26\_de\_elec\_load} ($+0.765$ Anon / $+0.741$ Named) & Hour-by-day surface ($24\!\times\!7$) with cyclic penalty (Anon), harmonic ridge with day effects (Named) & Cyclic \texttt{RE} on hour by day (Anon), \texttt{ADD} harmonics and day indicators (Named) \\
\texttt{post26\_nyc\_citibike\_cnt} ($+36.176$/$+36.310$) & NB2 with cyclic first differences (Anon), second differences and weekend interactions (Named) & \texttt{LIFT}(NB2), cyclic \texttt{RE} on hour and, for Named, \texttt{SPLIT} on weekend \\
\texttt{E6\_inv bike\_\_inv\_s1} ($+0.114$) & Hourly effects with a cyclic first-difference penalty & \texttt{RE}$(\text{loc},\text{hour},K_{\mathrm{rw1}})$ under typed \texttt{CYCLIC}$(24)$ \\
\texttt{E6\_inv yacht\_\_inv\_s1} ($+1.795$) & Geometry covariates and a hinge basis in speed, with speed-dependent scale & \texttt{ADD} speed hinges in location and speed terms in log scale \\
\texttt{e3\_OB4\_\_consistent\_\_s0} ($+0.601$) & Joint Student-$t$ MLE with learnable continuous log-scale frequencies & \texttt{LIFT}($t$) + \texttt{ADD}$(\text{scale},\text{sincos})$ with joint L-BFGS \\
\texttt{glm\_bin\_supercond} / \texttt{cnt\_bike\_casual} ($+0.105$ and $+10.623$/$+10.651$) & Logistic ridge with two local shifts / NB2 with cyclic effects & Bernoulli anchor and two \texttt{SPLIT} terms / \texttt{LIFT}(NB2) and cyclic or harmonic terms \\
\bottomrule
\end{tabular}}
\end{table}

\begin{lstlisting}[float=!htbp,basicstyle=\ttfamily\fontsize{7}{8.6}\selectfont,caption={Four recorded depth-zero (\texttt{T1}/\texttt{T2}) programs evaluated on $T$},label={lst:v3-programs}]
# 1. e3_OB1_comp_ratio__anon (3-Layer High; Lockbox T: +0.6261 nats, MSE +71.4%, Tier T1)
{"spec_mode":"SINGLE_MODEL","keep_linear_backbone":true,"n_free_params":1,"regularization":"ridge",
 "mean_basis_exprs":["safe_div(x_0*x_1*x_2, 1 + square(1+p[0])*(square(x_0)+square(x_1)+square(x_2)))"],
 "scale_mode":"hetero_ridge","scale_basis_exprs":["abs(x_0)","abs(x_1)","abs(x_2)"]}
# 2. e3_OB4_periodic_scale__consistent (Lockbox T: +0.6109 nats, Tier T1)
{"spec_mode":"SINGLE_MODEL","keep_linear_backbone":true,"n_free_params":2,"loss":"student_t_mle","dist_family":"student_t",
 "scale_mode":"hetero_symbolic","wls_feedback":true,
 "scale_basis_exprs":["sin((2.5+0.5*tanh(p[0]))*x_2)","cos((2.5+0.5*tanh(p[0]))*x_2)","cos((2.5+0.5*tanh(p[1]))*x_5)"]}
# 3. glm_cnt_real_bike_total__s0 (Lockbox T: +28.1606 nats, Deviance +84.3%, Tier T2 COMBINE)
{"spec_mode":"COMBINE","include_base_anchor":true,"members":[
  {"spec_mode":"SINGLE_MODEL","dist_family":"nb","link":"log","regularization":"group_ridge",
   "periodic_terms":[{"var":"x_3","period":24,"harmonics":8,"interact_var":"x_6"},{"var":"x_2","period":12,"harmonics":2}]},
  {"spec_mode":"REGIME_MODEL","dist_family":"nb","regime_spec":{"gate_expr":"x_2","gate_type":"smooth_star"}}]}
# 4. real_yacht_hydrodynamics__s1 (3-Layer High; Lockbox T: +2.6095 nats, MSE +95.4%, higher gain than XGB, Tier T1)
{"spec_mode":"SINGLE_MODEL","keep_linear_backbone":true,"n_free_params":1,"regularization":"ridge","wls_feedback":true,
 "mean_basis_exprs":["exp(softplus(p[0])*x_5)"],"scale_mode":"hetero_symbolic","scale_basis_exprs":["abs(x_5)","x_5"]}
\end{lstlisting}

\subsection{Calibration and predictive comparisons}\label{app:deconfound}\label{app:contam}\label{app:generalization}
The $696$ calibration samples distinguish directions in the finite collection (IB) from directions outside it (OB). The $134$ benchmark tasks then compare fitted programs. The $1{,}874$ calls include $15$ recognition probes. The call logs recorded no compilation failures. At the fitting stage, $11$ candidates failed validation or out-of-fold fitting in seven of the $82$ original named and anonymous three-call fits. They were excluded before selection.

\paragraph{Calibration.}

\begin{figure}[!ht]
  \centering
  \includegraphics[width=0.92\linewidth]{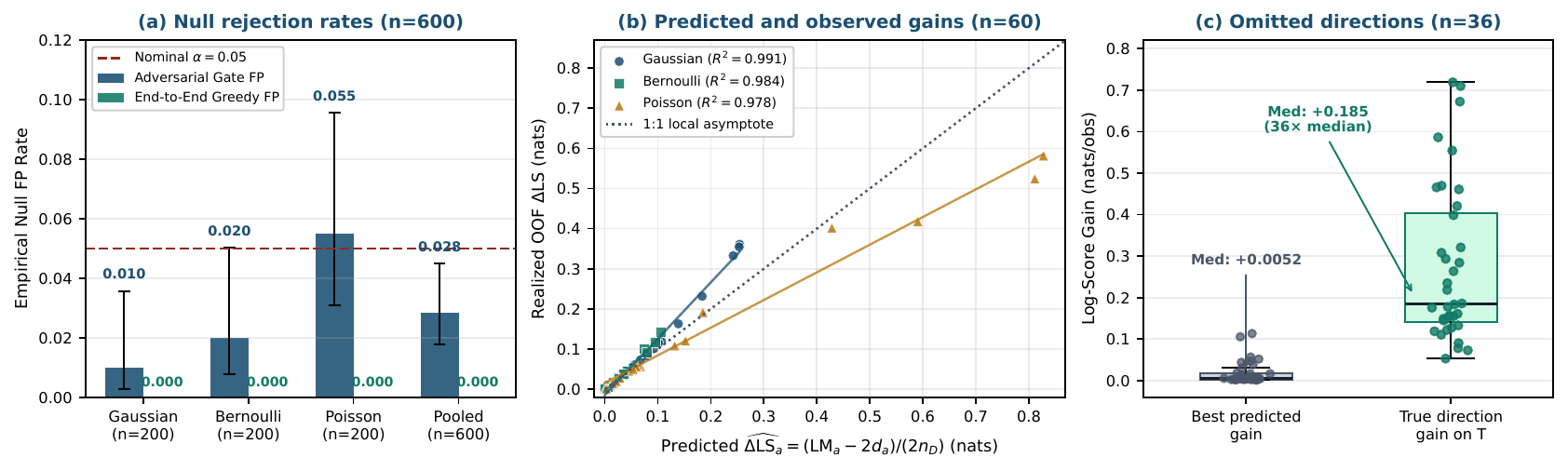}
  \vspace{-0.7em}
  \caption{Depth-zero calibration in $696$ simulations. (a) Rejection rates for $\cG_{0.05}$ on $600$ nulls ($0.0283$ overall and $0/600$ for the full \texttt{Greedy-LM} procedure). (b) Rao predictions and observed gains by family ($R^2=0.978$--$0.991$). (c) On $36$ alternatives outside the collection the ratio of the two medians was about $36$ ($p<10^{-4}$).}
  \label{fig:v3-stage0}
\end{figure}

Across $600$ adversarial nulls ($200$/family), Gate~$\cG_{0.05}$ had an empirical rejection rate of $0.0283$ ($0.010$ Gauss., $0.020$ Bern., $0.055$ Pois.; end-to-end \texttt{Greedy-LM} $0/600$). Across $60$ IB worlds, $\widehat{\Delta\LS}_a$ tracks OOF $\Delta\LS$ with $R^2\in[0.978,0.991]$. On the $36$ OB samples, the median gain on $T$ for the true direction was $+0.1849$, about $36$ times the median of the largest predicted gains ($+0.0052$, $p<10^{-4}$). See Figure~\ref{fig:v3-stage0}.

\paragraph{Predictive comparisons (Tables~\ref{tab:main}, \ref{tab:hypotheses} and~\ref{tab:semantic}).}
Inside the battery (\texttt{E3\_IB}), \texttt{Greedy-LM} met the equivalence criterion against both \texttt{1-Pass} (TOST $p=0.0024$) and \texttt{3-Layer High} (TOST $p=0.0008$). Outside the battery (\texttt{E3\_OB}), \texttt{RSP-Flagship} received $R_{\mathrm{sketch}}$. With anonymized names it gained $+0.442$ nats ($+0.251$ over \texttt{Greedy-LM}, $p_t=0.0094$). With consistent names, pooled \texttt{1-Pass} gained $+0.522$ nats ($8\text{W}/0\text{L}$, Holm $p<10^{-4}$) against \texttt{Greedy-LM}. Neither scrambled nor counterfactual names led to a pooled loss exceeding $0.01$ nats relative to the anchor. The same held on the $16$ arbitration tasks. The three-layer controller gained $0.099$ nats over \texttt{1P-Direct} ($12\text{W}/4\text{T}/0\text{L}$, $p_t=0.013$).

Across the $78$ non-null tasks, \texttt{RSP-Flagship} ($+1.385$) exceeded \texttt{XGBoost-Cal} (difference $+0.171$, $p_t=3\times 10^{-6}$, $59\text{W}/19\text{L}$), \texttt{DistBoost} (difference $+0.242$), and \texttt{Greedy-LM} ($57\text{W}/10\text{T}/11\text{L}$) with $0/24$ null FPs.

\paragraph{Reasoning tokens and call budget.}
In the V2 comparison with the same \texttt{gpt-6.2-astra} weights, low effort used $176$ reasoning tokens over $55$ calls and high effort used $314{,}769$ over $642$ calls (Table~\ref{tab:scaling_ablation}). This is a ratio of about $153$ in mean tokens per call. The runs differ in length and configuration, so this ratio does not measure the effect of the controller alone.

At low effort, the three-layer procedure reduced MSE by $49.08\%$ and gained $0.721$ nats, abstaining on the null $D_0$. The corresponding high-effort results were $44.22\%$ and $0.674$ for \texttt{RSP-Direct} and $44.60\%$ and $0.652$ for \texttt{RSP-Coupled}. Separating the statistical specification from its compilation coincided with an increase from $0/20$ to $7/20$ deployments of \texttt{AST Python} programs. The MSE difference was $+5.06\%$ on the $19$ non-null benchmarks (Wilcoxon $p=0.0009$).

\begin{figure}[!ht]
  \centering
  \includegraphics[width=0.95\linewidth]{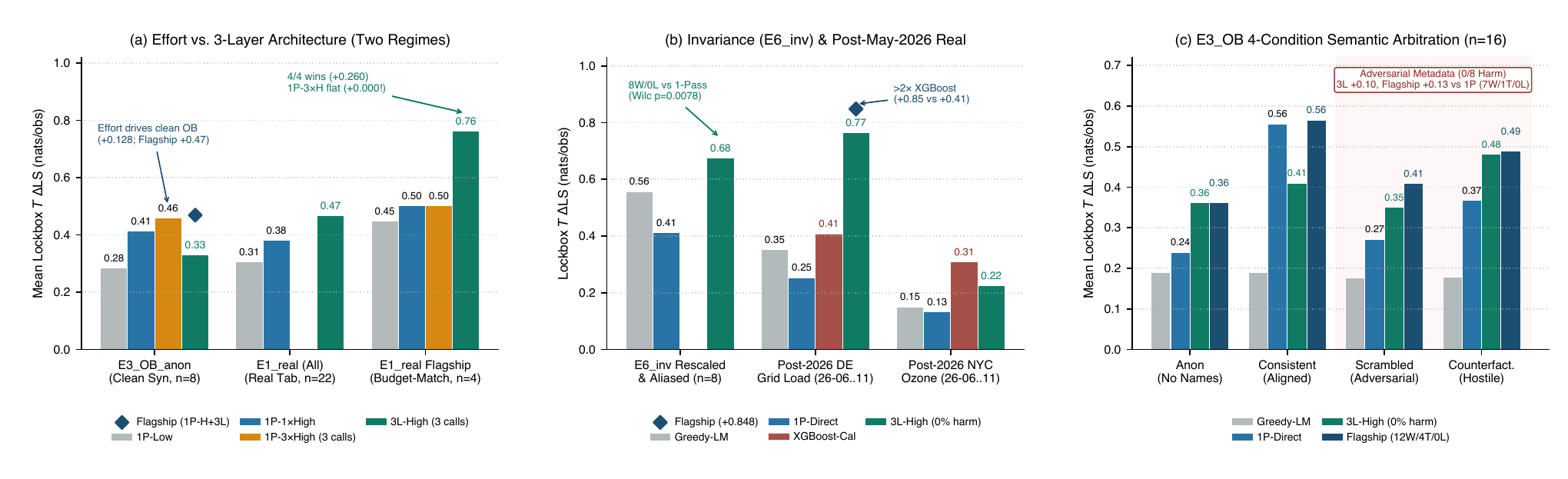}
  \vspace{-0.7em}
  \caption{Call budget, data recognition and column names. \textbf{(a)}~Comparisons of effort (\texttt{E3\_OB\_anon}) and 3-Layer decoupling (\texttt{E1\_real}, $4\text{W}/0\text{L}$ over budget-matched \texttt{1P-3$\times$High}). \textbf{(b)}~\texttt{E6\_inv} ($8\text{W}/0\text{L}$) and post-May-2026 German grid load. \textbf{(c)}~$16$-task 3-Layer semantic arbitration ($0/16$ harm).}
  \label{fig:v3-deconfound}
\end{figure}

The V3 comparison held the number of high-effort calls at three ($n=12$, Table~\ref{tab:app-budget-12}, Figure~\ref{fig:v3-deconfound}). On \texttt{E3\_OB\_anon}, \texttt{1P-3$\times$High} gained $0.460$ nats. On the four \texttt{E1\_real} tables, repeating \texttt{1P-High} three times added $0.000$. The three-layer procedure scored higher on all four ($+0.762$ versus $+0.501$, difference $+0.260$ nats). In the separate comparison on $46$ tasks, none of the three methods lost more than $0.01$ nats against the anchor.

\paragraph{Data recognition.}
A \texttt{tabmemcheck} probe \citep{bordt2024elephants} identified $14/15$ schemas (all except Beijing PM2.5) and no exact rows ($0/15$). Other exposure remains possible.

On \texttt{E6\_inv}, \texttt{3L-Named} retained a gain of $+0.675$ and exceeded \texttt{1P-Named} in all eight comparisons (Wilcoxon $p=0.0078$). On four data sets released after May 2026 (Table~\ref{tab:app-post26}), \texttt{3L-Pooled} outscored both \texttt{Direct-Pooled} and \texttt{Greedy-LM} in all four cases. The Flagship gain on German grid load was $+0.848$ compared with $+0.408$ for \texttt{XGBoost-Cal}. The run archive contains the full ledgers ($46$-task deconfounding, $16$-task semantic, $8$-task \texttt{E6\_inv}, $24$ nulls). The supplement gives the gate statistics and test gains by arm.

\begin{table}[!htbp]
\centering
\caption{Mean log-score gain on $T$ over $\cM^{(0)}$ (nats/observation). Direct uses the anonymous fit when pooling is unavailable. Flagship reverts to Direct outside the original $52$ three-layer tasks. Daggers mark eight E1 simulations, eight E2 alternatives or twelve Gaussian nulls. Section~\ref{app:deconfound} compares call budgets.}
\label{tab:main}
\scriptsize
\setlength{\tabcolsep}{3.8pt}
\begin{tabular}{@{}lccccccc@{}}
\toprule
Method & \texttt{E1\_real} & \texttt{E1\_syn} & \texttt{E2\_syn} & \texttt{E2\_real} & \texttt{E3\_IB} & \texttt{E3\_OB} & \texttt{E4\_Null} \\
 & ($n=22$) & ($n=16$) & ($n=16$) & ($n=8$) & ($n=8$) & ($n=8$) & ($n=24$) \\
\midrule
Greedy-LM ($B_{\text{small}}$) & +0.226 & +0.445 & +0.500 & +5.700 & +0.414 & +0.184 & \textbf{+0.000} \\
Greedy-LM ($B_{\text{rich}}$) & +0.332 & +0.559 & +0.460 & +4.310 & +0.429 & +0.190 & \textbf{+0.000} \\
Beam-IR (matched) & +0.354 & +0.562 & +0.515 & +5.717 & +0.429 & +0.190 & \textbf{+0.000} \\
\midrule
DistBoost (LSS) & +0.402 & +0.190 & +0.346 & +8.792 & +0.096 & +0.079 & -0.122 \\
XGBoost-Cal & \textbf{+0.516} & +0.217 & +0.464 & +8.955 & +0.143 & -0.035 & -0.071 \\
\midrule
Data-Space Raw Rows & +0.370 & +0.263 & +0.458 & +8.706 & +0.298 & +0.090 & \textbf{+0.000$^\dagger$} \\
MARICL Resid-Rows & +0.355 & +0.450 & \textbf{+0.538} & +4.199 & +0.401 & +0.354 & \textbf{+0.000} \\
RSP-NoSketch (Battery) & +0.257 & +0.566 & +0.527 & +8.934 & \textbf{+0.446} & +0.187 & \textbf{+0.000} \\
\midrule
RSP-Direct (Anon, Low) & +0.271 & \textbf{+0.646} & +0.509 & +9.037 & +0.445 & +0.285 & \textbf{+0.000} \\
RSP-Direct (Primary, Low) & +0.306 & \textbf{+0.646} & +0.509 & +9.019 & +0.445 & +0.285 & \textbf{+0.000} \\
\textbf{RSP-3Layer (High)} & +0.466 & +0.480$^\dagger$ & +0.587$^\dagger$ & \textbf{+9.044} & +0.426 & +0.331 & \textbf{+0.000} \\
\textbf{RSP-Flagship ($D$-Pool 3L+1P)} & +0.473 & \textbf{+0.646} & +0.516 & +8.995 & +0.445 & \textbf{+0.442} & \textbf{+0.000} \\
\bottomrule
\end{tabular}
\vspace{-0.8em}
\end{table}

\begin{table}[!htbp]
\centering
\caption{Paired $t$ contrasts on task means over repetitions. H1--H5 use one-sided tests or TOST (margin $0.05$), with Holm adjustment for seven tests. The last four tests are two-sided. Pooling uses $D$ (Section~\ref{app:deconfound}).}
\label{tab:hypotheses}
\scriptsize
\setlength{\tabcolsep}{3.8pt}
\begin{tabular}{@{}lcccccc@{}}
\toprule
Contrast / Hypothesis & $n$ & Mean $\Delta\mathrm{LS}$ & 95\% Paired $t$-CI & W/T/L & Raw $p$ & Holm $p$ \\
\midrule
H1b: OB Blind Spot (True vs.\ Battery) & 36 & +0.258 & [+0.200, +0.316] & 36/0/0 & $<10^{-4}$ & \textbf{$<10^{-4}$} \\
H2a: E3-IB Equivalence (Anon $-$ Greedy-LM) & 8 & +0.016 & [-0.003, +0.036] & 5/0/3 & 0.002 (TOST) & -- \\
H2b: E3-OB Anon $-$ Greedy-LM ($B_{\text{rich}}$) & 8 & +0.095 & [-0.009, +0.199] & 5/0/3 & 0.034 & 0.102 \\
H2b': E3-OB Consistent-Pooled $-$ Greedy-LM & 8 & +0.331 & [+0.264, +0.399] & 8/0/0 & $<10^{-4}$ & \textbf{$<10^{-4}$} \\
H2c: All Non-Null Sketch (Anon $-$ NoSketch) & 78 & +0.037 & [+0.010, +0.065] & 40/13/25 & 0.004 & -- \\
H3a: Budget (1-Pass $-$ $3\times$ MultiSample) & 39 & +0.002 & [-0.025, +0.030] & 17/4/18 & 0.0006 (TOST) & -- \\
H3b: Hierarchy (RSP-Anon $-$ MARICL) & 78 & +0.504 & [-0.212, +1.220] & 39/11/28 & 0.083 & 0.141 \\
H3b': Hierarchy (RSP-Anon $-$ Data-Space) & 78 & +0.130 & [+0.040, +0.220] & 48/11/19 & 0.003 & \textbf{0.011} \\
H3c: Unmasking (R1+R2 $-$ R1-Only, Anon) & 78 & +0.020 & [+0.005, +0.034] & 32/22/24 & 0.004 & -- \\
H4a: Semantic Gain (OB Consistent-Pooled $-$ Anon) & 8 & +0.237 & [+0.140, +0.333] & 8/0/0 & 0.0003 & \textbf{0.002} \\
H5: All Non-Null (RSP-Direct $-$ Greedy-LM) & 78 & +0.515 & [-0.174, +1.204] & 51/11/16 & 0.071 & 0.141 \\
\midrule
3L-1: 3-Layer High $-$ Direct (All 46 Hard) & 46 & +0.109 & [+0.005, +0.213] & 22/7/17 & 0.041 & -- \\
3L-2: Flagship $-$ Greedy-LM (\texttt{E1\_real}) & 22 & +0.140 & [+0.018, +0.263] & 17/0/5 & 0.027 & -- \\
3L-3: Flagship $-$ Greedy-LM (\texttt{E3\_OB} Anon) & 8 & +0.251 & [+0.084, +0.419] & 7/0/1 & 0.009 & -- \\
3L-4: Flagship $-$ XGBoost-Cal (All 78 Non-Null) & 78 & +0.171 & [+0.103, +0.239] & 59/0/19 & $<10^{-4}$ & -- \\
\bottomrule
\end{tabular}
\vspace{-0.8em}
\end{table}

\begin{table}[!htbp]
\centering
\caption{Naming and rescaling (eight tasks per condition). Harm is the fraction of runs with gain below $-0.01$ nats. Pooling uses $D$ and the gate uses $G$ (Propositions~\ref{thm:pooling} and~\ref{thm:gate}).}
\label{tab:semantic}
\scriptsize
\setlength{\tabcolsep}{4.5pt}
\begin{tabular}{@{}lcccccc@{}}
\toprule
Condition / Audit & Greedy-LM & RSP-Anon & RSP-Named & RSP-Pooled & Named Harm & Pooled Harm \\
\midrule
\texttt{E3\_OB}: Anon (No Names) & +0.190 & +0.285 & -- & -- & -- & -- \\
\texttt{E3\_OB}: Consistent Names & +0.190 & +0.285 & +0.526 & +0.522 & 0.000 & 0.000 \\
\texttt{E3\_OB}: Scrambled Names & +0.185 & +0.307 & +0.290 & +0.321 & 0.000 & 0.000 \\
\texttt{E3\_OB}: Counterfactual Names & +0.186 & +0.311 & +0.388 & +0.396 & 0.000 & 0.000 \\
\midrule
\texttt{E6} Original Units \& Names ($n=8$) & +0.545 & +0.351 & +0.387 & +0.416 & 0.125 & 0.000 \\
\texttt{E6} Rescaled \& Aliased ($n=8$) & +0.557 & +0.515 & +0.412 & +0.534 & 0.062 & 0.062 \\
\bottomrule
\end{tabular}
\vspace{-0.8em}
\end{table}

\begin{table}[!ht]
\centering
\caption{V2 reasoning effort (\texttt{gpt-6.2-astra}). Mean MSE reductions and log-score gains use six non-null tasks. The last column distinguishes abstention from gate rejection on $D_0$.}\label{tab:scaling_ablation}
\scriptsize
\setlength{\tabcolsep}{4.0pt}
\adjustbox{max width=\textwidth}{%
\begin{tabular}{@{}lrrrrrl@{}}
\toprule
Architecture & Low $\Delta$MSE & High $\Delta$MSE & $\Delta$ (Hi$-$Lo) & Low $\Delta$LS & High $\Delta$LS & Low $D_0$ Safety \\
\midrule
Data-Space LLM (Raw Rows) & $+36.15\%$ & $+35.50\%$ & $-0.66\%$ & $+0.487$ & $+0.465$ & 0 FP (Gate) \\
RSP-Direct (Raw Table) & $+43.25\%$ & $+44.22\%$ & $+0.97\%$ & $+0.668$ & $+0.674$ & 0 FP (Gate) \\
RSP-Coupled (2-Stage, R1) & $+44.60\%$ & $+44.60\%$ & $+0.01\%$ & $+0.652$ & $+0.652$ & 0 FP (Self) \\
RSP-Anon (3-Layer, R1) & $+45.71\%$ & $+45.54\%$ & $-0.17\%$ & $+0.639$ & $+0.627$ & 0 FP (Self) \\
RSP-DualPool (3-Layer, R1) & $\mathbf{+49.08\%}$ & $+49.53\%$ & $+0.45\%$ & $\mathbf{+0.721}$ & $+0.684$ & \textbf{0 FP (Self)} \\
\textbf{RSP 3-Layer (Full: R1 Lo / R2 Hi)} & $\mathbf{+49.08\%}$ & $\mathbf{+49.81\%}$ & $+0.73\%$ & $\mathbf{+0.721}$ & $\mathbf{+0.749}$ & \textbf{0 FP (Self)} \\
\bottomrule
\end{tabular}}
\end{table}

\begin{table}[!htbp]
\centering
\caption{One pass, three repetitions and three layers on twelve tasks. Tiers refer to deployed fits. Wins, ties and losses compare 3L with 1P-$3\times$High before rounding. $-0.000$ denotes a loss below $0.0005$ in magnitude.}
\label{tab:app-budget-12}
\scriptsize
\setlength{\tabcolsep}{4.0pt}
\resizebox{\textwidth}{!}{%
\begin{tabular}{@{}llrrrrrrl@{}}
\toprule
Task ID & Track & 1P-Low & 1P-1$\times$H & \textbf{1P-3$\times$H} & \textbf{3L-High} & 3$\times$$-$1$\times$ & 3L$-$1P3$\times$ & Tier (1P3$\times$/3L) \\
\midrule
\multicolumn{9}{@{}l}{\textbf{Regime 1: Out-of-battery tasks (\texttt{E3\_OB\_anon}, $n=8$)}} \\
\texttt{e3\_OB1\_comp\_ratio\_\_s0} & Anon & $+0.195$ & $+0.566$ & $+0.566$ & \textbf{$+0.570$} & $+0.000$ & $+0.004$ & T1/T1 \\
\texttt{e3\_OB1\_comp\_ratio\_\_s1} & Anon & $+0.223$ & $+0.256$ & \textbf{$+0.626$} & $+0.626$ & $+0.370$ & $-0.000$ & T1/T1 \\
\texttt{e3\_OB2\_nonint\_wave\_\_s0} & Anon & $+0.225$ & $+0.529$ & \textbf{$+0.529$} & $+0.295$ & $+0.000$ & $-0.234$ & T1/T1 \\
\texttt{e3\_OB2\_nonint\_wave\_\_s1} & Anon & $+0.328$ & \textbf{$+0.574$} & \textbf{$+0.574$} & $+0.573$ & $+0.000$ & $-0.001$ & T1/T1 \\
\texttt{e3\_OB3\_ratio\_gate\_\_s0} & Anon & $+0.202$ & $+0.208$ & $+0.208$ & \textbf{$+0.279$} & $+0.000$ & $+0.071$ & T1/T2 \\
\texttt{e3\_OB3\_ratio\_gate\_\_s1} & Anon & \textbf{$+0.240$} & $+0.231$ & $+0.231$ & $+0.000$ & $+0.000$ & $-0.231$ & T1/T0 \\
\texttt{e3\_OB4\_periodic\_scale\_\_s0} & Anon & \textbf{$+0.333$} & $+0.303$ & $+0.303$ & $+0.303$ & $+0.000$ & $-0.000$ & T1/T1 \\
\texttt{e3\_OB4\_periodic\_scale\_\_s1} & Anon & $+0.536$ & \textbf{$+0.640$} & \textbf{$+0.640$} & $+0.000$ & $+0.000$ & $-0.640$ & T1/T0 \\
\textbf{Mean \texttt{E3\_OB\_anon} ($n=8$)} & Anon & $+0.285$ & $+0.413$ & \textbf{$+0.460$} & $+0.331$ & $+0.046$ & \textbf{$-0.129$} & 2W/0T/6L \\
\midrule
\multicolumn{9}{@{}l}{\textbf{Regime 2: Real data (\texttt{E1\_real} \texttt{s0}, $n=4$)}} \\
\texttt{real\_airfoil\_self\_noise\_\_s0} & Named & $+0.258$ & $+0.191$ & $+0.191$ & \textbf{$+0.358$} & $+0.000$ & $+0.167$ & T1/T1 \\
\texttt{real\_bike\_sharing\_\_s0} & Named & $+0.209$ & $+0.143$ & $+0.143$ & \textbf{$+0.255$} & $+0.000$ & $+0.112$ & T1/T2 \\
\texttt{real\_energy\_cooling\_\_s0} & Named & $+0.000$ & $+0.000$ & $+0.000$ & \textbf{$+0.519$} & $+0.000$ & $+0.519$ & T0/T4 \\
\texttt{real\_yacht\_hydrodynamics\_\_s0} & Named & $+1.328$ & $+1.672$ & $+1.672$ & \textbf{$+1.915$} & $+0.000$ & $+0.243$ & T1/T1 \\
\textbf{Mean \texttt{E1\_real} \texttt{s0} ($n=4$)} & Named & $+0.449$ & $+0.501$ & $+0.501$ & \textbf{$+0.762$} & $+0.000$ & \textbf{$+0.260$} & \textbf{4W/0T/0L} \\
\bottomrule
\end{tabular}}
\end{table}

\begin{table}[!htbp]
\centering
\caption{Log-score gains on four post-cutoff data sets. Tiers refer to 3L-A, 3L-N and Flagship. The last entry compares pooled three-layer and pooled direct fits.}
\label{tab:app-post26}
\scriptsize
\setlength{\tabcolsep}{2.8pt}
\resizebox{\textwidth}{!}{%
\begin{tabular}{@{}llrrrrrrrrrrrl@{}}
\toprule
Dataset (\texttt{post26\_*}) & Family ($n_D/n_G/n_T$) & Greedy & XGB & RF & DistB & Dir-A & Dir-N & Dir-P & \textbf{3L-A} & \textbf{3L-N} & \textbf{3L-P} & \textbf{Flagship} & Tiers \\
\midrule
\texttt{de\_elec\_load} & Gauss (2689/840/838) & $+0.352$ & $+0.408$ & $+0.169$ & $+0.427$ & $+0.326$ & $+0.253$ & $+0.253$ & $+0.765$ & $+0.741$ & $+0.765$ & \textbf{$+0.848$} & T4/T4/T2 \\
\texttt{nyc\_citibike\_cnt} & Poiss (864/288/312) & $+35.814$ & \textbf{$+36.938$} & $+36.843$ & $+36.438$ & $+35.968$ & $+36.048$ & $+36.048$ & $+36.176$ & $+36.310$ & $+36.310$ & $+36.310$ & T4/T4/T4 \\
\texttt{nyc\_ozone} & Gauss (2664/696/1008) & $+0.150$ & $+0.309$ & $+0.152$ & \textbf{$+0.314$} & $+0.133$ & $+0.197$ & $+0.133$ & $+0.193$ & $+0.220$ & $+0.224$ & $+0.172$ & T1/T1/T2 \\
\texttt{nyc\_taxi\_tip\_bin} & Bern (2340/780/910) & $+0.000$ & \textbf{$+0.014$} & $+0.010$ & $+0.000$ & $+0.000$ & $+0.000$ & $+0.000$ & $+0.000$ & $+0.009$ & $+0.012$ & $+0.000$ & T2/T1/T1 \\
\midrule
\textbf{Mean ($n=4$, no harm)} & All 3 Families & $+9.079$ & \textbf{$+9.417$} & $+9.293$ & $+9.295$ & $+9.107$ & $+9.125$ & $+9.109$ & $+9.284$ & $+9.320$ & $+9.328$ & $+9.332$ & 4/4 vs Dir-P \\
\bottomrule
\end{tabular}}
\end{table}

\newpage
\subsection{Soft constraints in a linear basis}\label{app:v3-kengine}\label{app:krsp}
The depth-zero \texttt{K-Engine} varies the penalty over $\gamma\in\{0,0.3,3,30,\infty\}$. In the \texttt{TRUE} condition its mean score exceeded the hard-constrained fit by $0.108$ nats, with compliance $0.747$ versus $0.963$ (Figure~\ref{fig:b23}a). The comparison also involves changes in implementation. In Sections~\ref{sec:krsp} and~\ref{sec:b2} we replaced the finite-difference calculations, corrected the scopes of seventeen predicates and replaced the two-step procedure, whose error could reach $1.5\alpha$, by the graphical gate (Theorem~\ref{thm:fwer}).

\paragraph{Variance and extrapolation.}

Consider Gaussian linear regression with the correct restriction $A\beta=0$ of rank $q$. Let $\Sigma_D$ be the training Gram matrix divided by $n_D$, $\Sigma_T$ the target second moment, and $P_A$ the orthogonal projector onto the row space of $A\Sigma_D^{-1/2}$. Conditional on the training design, imposing the restriction reduces the covariance of least squares by $(\sigma^2/n_D)\Sigma_D^{-1/2}P_A\Sigma_D^{-1/2}$. At known variance the expected log-score gain is therefore
\[
  \frac{1}{2n_D}\operatorname{tr}(\Sigma_T\Sigma_D^{-1/2}P_A\Sigma_D^{-1/2}).
\]
For $\Sigma_T=\Sigma_D$ the gain is $q/(2n_D)$. This small variance reduction helps explain why the full-sample comparisons in Block~2 showed a change mainly in compliance. With fewer observations or greater target variation in the restricted directions the gain can be larger.

An assertion can have $\tau_\kappa=0$ on $D$ and still change predictions beyond its support. We therefore report the release score together with
\[
 \rho_\kappa=|P_{\mathrm{ood}}|^{-1}\sum_{x\in P_{\mathrm{ood}}}
 \mathrm{KL}\bigl(p_{\tilde\beta_{\mathrm{full}}}(\cdot\mid x)\,\|\,p_{\tilde\beta_{-\kappa}}(\cdot\mid x)\bigr).
\]
Algorithm~\ref{alg:v3-kengine} gives the soft-constraint fit with the graphical gate of Theorem~\ref{thm:fwer} for subsequent use.

\begin{algorithm}[!ht]
\caption{Linear fits along the soft-constraint path (\texttt{K-Engine})}\label{alg:v3-kengine}
\scriptsize
\begin{algorithmic}[1]
\Require Split $D$, frozen $3\times\texttt{high}$ consensus ledger $\mathcal{L}$ (\texttt{RESTRICT}/\texttt{EXPAND}/\texttt{OBSERVE}/\texttt{SCOPE}/\texttt{WORLD}), linear basis $\phi(x)$, $64$ support probes $P_{\mathrm{sup}}$ and $64$ world probes $P_{\mathrm{wld}}$.
\State Filter joint anchor feasibility via HiGHS LP Minimal Conflict Subset; compile active \texttt{RESTRICT} assertions into probe inequalities $R_\kappa\beta\le r_\kappa$.
\State \textbf{Support-Only KKT/LM Audit \& Priority Repair:} compute release score $\LM_\kappa=\eta_\kappa^\top V_{-\kappa}\eta_\kappa/\hat\sigma^2$, $\tau_\kappa=(\LM_\kappa-2\bar d_\kappa)/(2n_D)$, and OOD leverage $\rho_\kappa$ ($B=200$ parametric bootstrap, BH-adjusted); repair contradicted assertions (\texttt{falsifier scope} $\succ$ \texttt{Andrews split} $\succ$ \texttt{drop}; never flip).
\State \textbf{Soft-$\gamma$ Variance-Shrinkage Path:} across $\gamma\in\{0,0.3,3,30,\infty\}$ ($w_q(\gamma)=\gamma n_D/Q_\kappa$), minimise NLL $+\frac12\sum_q w_q(\gamma)\max(0,R_q\beta-r_q)^2$ (semismooth Newton QP / ALM / IRLS+QP / L-BFGS-B / EM); select largest $\gamma^\star$ within $0.5$ paired-unit SE of best 5-fold $D$-OOF score, refit on $D$, and gate on $G$ via Theorem~\ref{thm:fwer}.
\end{algorithmic}
\end{algorithm}

\begin{figure}[!ht]
  \centering
  \includegraphics[width=0.95\textwidth]{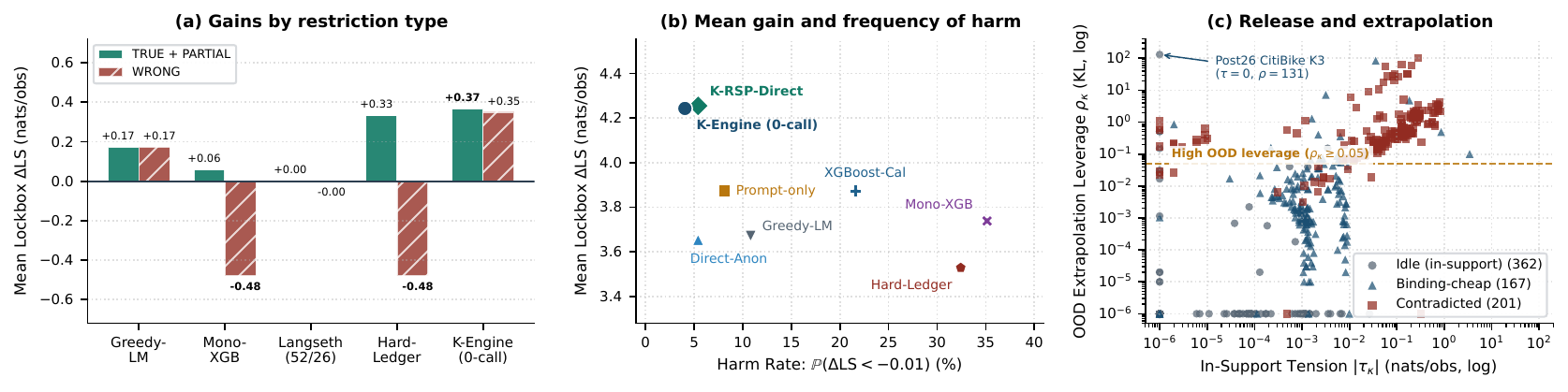}
  \vspace{-1.0em}
  \caption{Soft constraints in the depth-zero search. (a) Mean gains in the small-sample and extrapolation experiments. The two groups contain $64$ and $32$ tasks ($52$ and $26$ for Langseth). (b) Score and frequency of harm on the $74$ matched tasks. (c) Release score $|\tau_\kappa|$ and divergence $\rho_\kappa$ outside the observed support.}
  \label{fig:krsp-overview}
\end{figure}

\paragraph{Calibration and fitted constraints.}
Figure~\ref{fig:krsp-overview} and Tables~\ref{tab:krsp-main}--\ref{tab:krsp-post26} distinguish the simulated restrictions from the ledgers derived from documentation.
Stage~0 used $168$ oracle tasks and Stage~1 used $75$ blind ledgers. The contradiction test rejected $3/160$ true nulls ($0.0187$, Wilson interval $[0.0064,0.0537]$) and detected $245/256$ false restrictions ($95.7\%$). The KKT score and leave-one-out comparison agreed in $95.0\%$ of cases. On the fictional ledgers, recall was $0.875$ and precision $0.694$. Every assertion had a falsifier and none triggered a floating-point flag.

With true restrictions the mean gains for \texttt{K-Engine} and \texttt{Greedy-LM} were $+0.418$ and $+0.267$ under extrapolation (difference $+0.151$, $p=0.019$), $+0.409$ and $+0.134$ at $n_D=80$ ($+0.275$, $p=0.020$) and $+0.341$ and $+0.184$ at $n_D=200$ ($+0.157$, $p=0.036$). With incorrect restrictions the hard fit scored $-0.477$.

Stage~2 used $228$ tasks, including four data sets released after May 2026. On all $32$ simulated \texttt{WRONG} tasks, \texttt{K-Engine} scored higher than both \texttt{Hard-Ledger} and \texttt{Mono-XGB}. Across the $74$ matched tasks the respective harm counts were $3$, $24$ and $26$ ($4.1\%$, $32.4\%$ and $35.1\%$).

We found $27$ assertions with little evidence of conflict on the observed support and $\rho_\kappa\ge 0.05$. For K3 on \texttt{post26\_nyc\_citibike\_cnt} (fold \texttt{extrap\_f1}), $\tau=0.000$ and $p_{\mathrm{BH}}=1.0$, but $\rho=131.1$ nats. For K4 on \texttt{real\_superconductivity} (\texttt{small\_n120}), $p_{\mathrm{BH}}=0.139$ and $\rho=83.9$ nats.

\begin{table}[!htbp]
\centering
\caption{Stage~2 gains over $\cM^{(0)}$ (nats/observation). \emph{Both} combines small samples and extrapolation. Daggers mark matched subsets of $16,16,15,12,38$ tasks in row order. Langseth counts appear in parentheses. The last column compares K-Engine with Greedy-LM (two-sided signed ranks excluding $|\Delta|\le10^{-7}$, ties at $10^{-5}$). Harm denotes a loss $>0.01$ nats on the $74$ matched tasks.}
\label{tab:krsp-main}
\setlength{\tabcolsep}{2.2pt}
\renewcommand{\arraystretch}{1.36}
\scriptsize
\resizebox{\textwidth}{!}{%
\begin{tabular}{@{}lrrrrrrrrrr@{}}
\toprule
Slice & $n$ & Greedy & XGB & MonoXGB & Langseth & HardLedg & \textbf{K-Engine} & \textbf{K-RSP} & PromptOnly & KE$-$Gr ($p$, W/T/L) \\
\midrule
\texttt{TRUE+PARTIAL}, both & 64 & +0.173 & +0.062 & +0.057 & +0.001 (52) & +0.331 & +0.369 & +0.408$^\dagger$ & +0.411$^\dagger$ & +0.196 (5.4e-07, 33/26/5) \\
\quad\texttt{TRUE}, extrap. & 16 & +0.210 & +0.164 & +0.163 & +0.001 (13) & +0.439 & +0.436 & +0.408 & +0.411 & +0.225 (0.002, 10/4/2) \\
\quad\texttt{TRUE}, $n_D=120$ & 16 & +0.135 & -0.041 & -0.039 & +0.002 (13) & +0.362 & +0.314 & -- & -- & +0.179 (0.012, 8/7/1) \\
\quad\texttt{PARTIAL}, extrap. & 16 & +0.210 & +0.164 & +0.148 & +0.001 (13) & +0.310 & +0.434 & -- & -- & +0.224 (0.002, 10/5/1) \\
\texttt{TRUE}, random & 16 & +0.302 & +0.237 & +0.243 & +0.002 (13) & +0.445 & +0.434 & -- & -- & +0.132 (0.031, 6/9/1) \\
\texttt{WRONG}, both & 32 & +0.173 & +0.062 & -0.479 & -0.001 (26) & -0.479 & +0.349 & +0.423$^\dagger$ & +0.416$^\dagger$ & +0.177 (1.9e-04, 15/15/2) \\
\texttt{DISTRACT} & 4 & +0.108 & -0.118 & -0.118 & +0.001 & +0.126 & +0.111 & -- & -- & +0.002 (1.000, 1/1/2) \\
\midrule
\texttt{DOC}, extrap. & 30 & +2.430 & +4.395 & +4.395 & +0.134 (24) & +3.299 & +3.819 & +6.039$^\dagger$ & +4.149$^\dagger$ & +1.389 (0.041, 9/15/6) \\
\texttt{DOC}, unit-disjoint & 15 & +0.516 & +2.582 & +2.582 & +0.004 (12) & +2.476 & +2.500 & -- & -- & +1.984 (0.012, 8/6/1) \\
\texttt{DOC}, after May 2026 & 16 & +8.484 & +8.528 & +8.528 & +0.022 & +8.610 & +9.217 & +9.259$^\dagger$ & +9.075$^\dagger$ & +0.733 (0.098, 8/7/1) \\
All \texttt{DOC}, both & 57 & +4.945 & +5.907 & +5.907 & +1.225 (48) & +4.855 & +5.707 & +6.968$^\dagger$ & +6.261$^\dagger$ & +0.762 (0.041, 17/30/10) \\
\midrule
Matched, mean gain & 74 & +3.670 & +3.872 & +3.738 & +0.932 (62) & +3.529 & +4.243 & +4.254 & +3.873 & +0.573 (1.6e-05, 33/33/8) \\
Matched, harm rate & 74 & 10.8\% & 21.6\% & 35.1\% & 0.0\% (0/62) & 32.4\% & 4.1\% & 5.4\% & 8.1\% & -- \\
\bottomrule
\end{tabular}%
}
\vspace{-0.8em}
\end{table}

\begin{table}[!htbp]
\centering
\caption{Post-cutoff log-score gains. Eight of sixteen splits are shown. Means use all sixteen except for K-RSP and PromptOnly (twelve matched splits). Wins, ties and losses compare K-Engine with Greedy-LM on all sixteen.}
\label{tab:krsp-post26}
\setlength{\tabcolsep}{2.6pt}
\renewcommand{\arraystretch}{1.34}
\scriptsize
\resizebox{\textwidth}{!}{%
\begin{tabular}{@{}llrrrrrrrrcc@{}}
\toprule
Dataset \& Split & Family & Greedy & XGB & Langseth & HardLedg & \textbf{K-Engine} & \textbf{K-RSP} & PromptOnly & $\hat{\gamma}$ & Gate \\
\midrule
DE Elec Load (\texttt{extrap\_f0}) & Gauss & +0.000 & -3.747 & +0.011 & -2.620 & \textbf{+0.023} & +0.332 & -0.912 & $\infty$ & \texttt{K\_anchor} \\
DE Elec Load (\texttt{orig\_chron}) & Gauss & -11.670 & -3.575 & +0.028 & -7.900 & \textbf{+0.037} & -0.023 & -0.031 & $\infty$ & \texttt{K\_anchor} \\
NYC CitiBike (\texttt{extrap\_f0}) & Count & +36.199 & +33.710 & +0.000 & +36.189 & \textbf{+36.199} & +36.199 & +36.095 & $\infty$ & \texttt{S\_fallback} \\
NYC CitiBike (\texttt{orig\_chron}) & Count & +35.428 & +36.062 & +0.000 & +35.460 & \textbf{+35.428} & +35.428 & +35.491 & $\infty$ & \texttt{S\_fallback} \\
NYC Ozone (\texttt{extrap\_f0}) & Gauss & +0.470 & +0.506 & +0.000 & +0.375 & \textbf{+0.470} & -0.000 & +0.522 & 0.0 & \texttt{S\_with\_K} \\
NYC Ozone (\texttt{orig\_chron}) & Gauss & +1.298 & +1.477 & +0.272 & +1.215 & \textbf{+1.318} & +1.311 & +0.000 & 30.0 & \texttt{S\_with\_K} \\
NYC Taxi Tip (\texttt{extrap\_f0}) & Bin & +0.000 & -0.000 & +0.001 & +0.000 & \textbf{+0.000} & +0.005 & +0.005 & 0.0 & \texttt{K\_anchor} \\
NYC Taxi Tip (\texttt{small\_n150}) & Bin & +0.000 & -0.024 & +0.032 & +0.027 & \textbf{+0.027} & +0.027 & +0.000 & 0.0 & \texttt{K\_anchor} \\
\midrule
\textbf{All 16 Splits Mean} (12 LLM) & All & +8.484 & +8.528 & +0.022 & +8.610 & \textbf{+9.217} & \textbf{+9.259} & +9.075 & -- & 8/7/1 vs Gr \\
\bottomrule
\end{tabular}%
}
\vspace{-0.8em}
\end{table}

\clearpage
\section{Certification when models are substitutes}\label{app:v3-certify}\label{app:certify-v3}

A group of terms can be necessary for prediction even when each term has a substitute. The distinction is easiest to see with two identical predictions. We give that example first, then examine the role of the sampling unit and the numerical lower bound.

The depth-zero implementation identified deletions by pattern matching on the syntax tree. It skipped five of the $52$ tasks with the three-layer controller because it could not process their \texttt{T4} programs (Table~\ref{tab:app-certify-stage3}). The current implementation uses the recorded derivation to form $\Undo_t(P)$ (Law~W8, Section~\ref{app:w8} and Table~\ref{tab:w8}). Table~\ref{tab:b3tasks} reports the replay check in Section~\ref{sec:b3}.

\subsection{Three examples}

\paragraph{Two formulas with the same prediction (1A).}
Suppose $f_0$ gives Bernoulli probability $0.2$, and $f_1$ and $f_2$ both give $0.8$. With $q=f_1$ and six independent successes, the likelihood depends on the weights through $s=w_1+w_2$. Membership in $C_{0.05}$ requires
\[
 \left(\frac{0.8}{0.2+0.6s}\right)^6\le20
 \quad\Longleftrightarrow\quad
 s\ge \frac{0.8\cdot20^{-1/6}-0.2}{0.6}\simeq0.475950.
\]
Thus $L_{\{1\}}=L_{\{2\}}=0$, although the region requires combined mass at least $0.476$ to three decimals. The confidence statement about the population optimum follows from Theorem~\ref{thm:region}. The numerical lower bound from Proposition~\ref{prop:dual} was $0.475950$ with a reported gap of $1.25\times10^{-4}$.

\paragraph{Replicating the observations (1B).}
Across all $2^6=64$ realizations of $6$ independent Bernoulli($0.5$) units replicated into $100$ identical rows ($q=0.9$ vs.\ $f_0=0.5$, $1/\beta=20$), unit averaging $\prod_{u\in G}\langle q/f_w\rangle_u$ excludes the anchor only on $6/6$ successes ($1/64=1.5625\%\le 5\%$), whereas naive row-level products exclude on $5/6$ or $6/6$ ($7/64=10.9375\%>5\%$, violating coverage).

\paragraph{Two ratios in a count model (1C).}
For \texttt{glm\_cnt\_OB1\_ratio\_nb\_\_s1} the nine fitted distributions include two covariate-ratio NB2 models, \texttt{RESET\_ZINB} and the Poisson anchor. With $M_G=15$, the largest duality gap on a deletion face was $1.83\times10^{-6}$ (Table~\ref{tab:app-certify-suites-1c}). The lower bounds were $0.2374$ for the ratio group, $0.0000$ for each ratio separately and $0.2456$ for the dispersion and tail group. For the convex hull of the two deletions the radius in Proposition~\ref{prop:wilks} was $0.1758$, about $3.6$ times the floor of $0.049$. All units in $T$ met this tolerance.

\begin{table}[!ht]
\centering
\caption{Bounds for \texttt{glm\_cnt\_OB1\_ratio\_nb\_\_s1} ($15$ gate units, threshold $\log 20$). The last column gives group mass on $T$ in the first five rows and the fraction of units meeting tolerance in the last three.}\label{tab:app-certify-suites-1c}
\scriptsize
\setlength{\tabcolsep}{3.4pt}
\adjustbox{max width=\textwidth}{%
\begin{tabular}{@{}llrrrrrrlc@{}}
\toprule
Query / Edit Target & Dict.\ / Mode & Face $\Phi$ & $\mathrm{LB}_{\mathrm{FW}}$ & Gap & Prim.\ $L_J$ & \textbf{$L_J^{\mathrm{cert}}$} & Status & Test $T$ \\
\midrule
\texttt{ANY\_UPGRADE} & Full ($K{=}12$) & $+292.51$ & $+292.51$ & $0.0$ & $0.4794$ & $\mathbf{0.4793}$ & \textbf{Certified} & $0.9998$ \\
\texttt{RATIO\_GROUP} & Atomic ($K{=}9$) & $+8.08$ & $+8.08$ & $0.0$ & $0.2375$ & $\mathbf{0.2374}$ & \textbf{Ambig.\ Win} & $0.9995$ \\
\texttt{IND\_Ratio1\_Sat} & Atomic ($K{=}9$) & $-0.06$ & $-0.06$ & $4.4{\times}10^{-16}$ & $0.0000$ & $0.0000$ & Unresolved & $0.0619$ \\
\texttt{IND\_Ratio2\_Hinge} & Atomic ($K{=}9$) & $+0.22$ & $+0.22$ & $4.4{\times}10^{-16}$ & $0.0000$ & $0.0000$ & Unresolved & $0.9376$ \\
\texttt{DISP\_TAIL\_GROUP} & Atomic ($K{=}9$) & $+23.19$ & $+23.19$ & $1.83{\times}10^{-6}$ & $0.2457$ & $\mathbf{0.2456}$ & \textbf{Certified} & $0.9436$ \\
\midrule
M2: Delete Ratio & $\varepsilon{=}0.05$, $\pi{=}80\%$ & -- & $t_{\mathrm{fl}}{=}0.049$ & Med.\ $0.405$ & $k^\ast{=}1$ & $\mathbf{0.2012}$ & $+0.152$ vs.\ flr & $\mathbf{90\%}$ \\
M2: Delete Disp. & $\varepsilon{=}0.05$, $\pi{=}80\%$ & -- & $t_{\mathrm{fl}}{=}0.049$ & Med.\ $0.539$ & $k^\ast{=}1$ & $\mathbf{0.1758}$ & $+0.127$ vs.\ flr & $\mathbf{100\%}$ \\
M2: Convex Hull & $\varepsilon{=}0.05$, $\pi{=}80\%$ & -- & $t_{\mathrm{fl}}{=}0.049$ & Med.\ $0.331$ & $k^\ast{=}1$ & $\mathbf{0.1758}$ & $+0.127$ vs.\ flr & $\mathbf{100\%}$ \\
\bottomrule
\end{tabular}}
\end{table}

\subsection{Dependence within units and substitution across models}
\begin{figure}[!ht]
  \centering
  \includegraphics[width=0.95\textwidth]{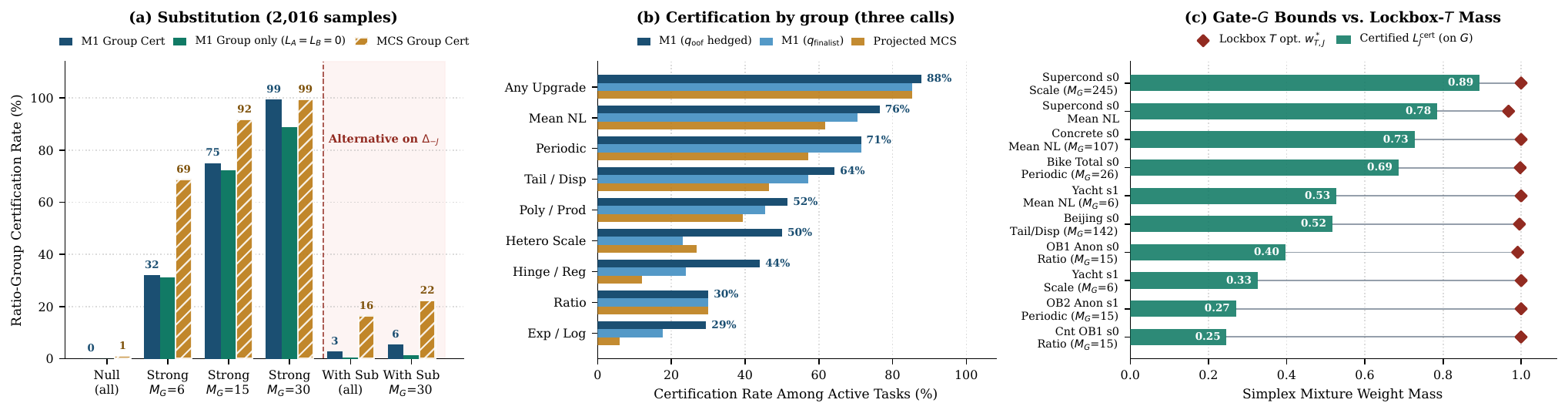}
  \vspace{-0.8em}
  \caption{Group certification in $2{,}016$ simulations and $134$ depth-zero tasks, using the saved fits. (a) Substitution under within-unit dependence. (b) Certification rates among eligible non-null three-layer tasks with each group present. (c) Comparison of $L_J^{\mathrm{cert}}$ with $w^\star_{T,J}$.}
  \label{fig:app-certify}
\end{figure}

The simulation comprises $2{,}016$ Gaussian, Bernoulli and NB2 samples with $M_G\in\{6,15,30\}$. Gaussian errors have within-unit correlation $0.45$. For Bernoulli and NB2 responses the shared normal effect enters the linear predictor with standard deviation $0.7\sqrt{0.45}$ and $0.35\sqrt{0.45}$, respectively. We projected the model confidence set (MCS) of \citet{hansen2011model} onto the same groups. Its candidates are individual models. The region in Theorem~\ref{thm:region} also admits convex mixtures. A comparison of group exclusions therefore depends on which alternatives are available (Figure~\ref{fig:app-certify}, Tables~\ref{tab:app-certify-stage2}--\ref{tab:app-certify-stage3}).

\paragraph{Coverage and power.}
The region covered the estimated optimal mixture in all $2{,}016$ samples. No ratio group was certified in $720$ null samples. At $M_G=6$ the MCS included the best single model in $224/240$ null samples ($93.3\%$) and $650/672$ overall ($96.7\%$). In \texttt{INDISP\_STRONG} with $M_G=30$, the mixture procedure certified the ratio group in $99.3\%$ of samples. The frequency of identifying the group while leaving its members unresolved was $88.9\%$, compared with $54.2\%$ for the projected MCS.

\paragraph{A substitute outside the group.}
We added a $\tanh$ term as a possible substitute for the ratios. In Gaussian, Bernoulli and NB2 samples the mixture procedure still certified the ratio group in $6.2\%$, $0.0\%$ and $2.1\%$ of cases. The corresponding rates for the projected MCS were $27.8\%$, $11.8\%$ and $9.7\%$ (Table~\ref{tab:app-certify-family-mech2}, panel~A). All surviving models must belong to the group for the MCS to select it.

\paragraph{Reference distribution and tolerance radius.}
The $41$ eligible non-null three-layer tasks gave $221$ task--group pairs. Of these, $22$ were certified by $q_D^\star=0.98f_{\hat w_D}+0.02f_0$ alone and one by the finalist alone. For \texttt{SCALE\_HETERO} the rate rose from $6/26$ to $13/26$. Across the three tracks, all $596$ lower bounds for groups certified with $q_D^\star$ were below the corresponding fitted masses on $T$. The finalist and the e-value average each gave one bound above the fitted mass, both for scale heterogeneity in the direct fit to the cooling data. Mean radii were $0.962$ under the null ($M_G=15,30$) and $0.340$--$0.462$ on feasible benchmark fits. Of these, $92.7\%$--$97.6\%$ met the $80\%$ target on $T$ (Table~\ref{tab:app-certify-family-mech2}, panel~B).

\begin{table}[!htbp]
\centering
\caption{Certification ($12$--$36$ rows per unit, $\beta=0.05$). Mixtures and vertices use $250$ fresh units. Mean $L_J$ conditions on certification. An ambiguity win certifies the group while leaving both ratios unresolved.}
\label{tab:app-certify-stage2}
\scriptsize
\setlength{\tabcolsep}{3.6pt}
\begin{tabular}{@{}lrrrrrrrrrr@{}}
\toprule
Scenario / $M_G$ & $N$ & $\mathcal{W}^*_J$ & \multicolumn{4}{c}{\textbf{Mechanism~1 (\texttt{q\_oof\_hedged})}} & M1(\texttt{fin}) & \multicolumn{3}{c}{Projected MCS ($\alpha=0.05$)} \\
\cmidrule(lr){4-7}\cmidrule(lr){9-11}
 &  & Mass & Cov.\ & Grp Cert & Ambig Win & Mean $L_J$ & Grp Cert & Cov.\ & Grp Cert & Ambig Win \\
\midrule
\texttt{NULL\_ANCHOR} (all) & 720 & 0.49 & \textbf{100.0\%} & \textbf{0.0\%} & 0.0\% & -- & 0.0\% & 96.9\% & 1.0\% & 0.8\% \\
\quad $M_G = 6$ & 240 & 0.49 & \textbf{100.0\%} & \textbf{0.0\%} & 0.0\% & -- & 0.0\% & \textbf{93.3\%} & 0.4\% & 0.0\% \\
\quad $M_G = 15$ & 240 & 0.49 & \textbf{100.0\%} & \textbf{0.0\%} & 0.0\% & -- & 0.0\% & 97.9\% & 1.7\% & 1.7\% \\
\quad $M_G = 30$ & 240 & 0.49 & \textbf{100.0\%} & \textbf{0.0\%} & 0.0\% & -- & 0.0\% & 99.6\% & 0.8\% & 0.8\% \\
\midrule
\texttt{INDISP\_MOD} (all) & 432 & 0.95 & \textbf{100.0\%} & 41.7\% & 41.7\% & 0.123 & 44.4\% & 99.1\% & 77.5\% & 60.4\% \\
\quad $M_G = 6$ & 144 & 0.95 & \textbf{100.0\%} & 2.8\% & 2.8\% & 0.014 & 4.2\% & 98.6\% & 54.9\% & 43.1\% \\
\quad $M_G = 15$ & 144 & 0.96 & \textbf{100.0\%} & 40.3\% & 40.3\% & 0.055 & 41.0\% & 99.3\% & 79.9\% & 67.4\% \\
\quad $M_G = 30$ & 144 & 0.96 & \textbf{100.0\%} & 81.9\% & 81.9\% & 0.161 & 88.2\% & 99.3\% & 97.9\% & 70.8\% \\
\texttt{INDISP\_STRONG} (all) & 432 & 0.98 & \textbf{100.0\%} & \textbf{68.8\%} & \textbf{64.1\%} & 0.220 & 70.4\% & 99.5\% & 86.6\% & 56.5\% \\
\quad $M_G = 6$ & 144 & 0.97 & \textbf{100.0\%} & \textbf{31.9\%} & \textbf{31.2\%} & 0.029 & 34.0\% & 98.6\% & 68.8\% & 52.1\% \\
\quad $M_G = 15$ & 144 & 0.98 & \textbf{100.0\%} & \textbf{75.0\%} & \textbf{72.2\%} & 0.145 & 77.8\% & 100.0\% & 91.7\% & 63.2\% \\
\quad $M_G = 30$ & 144 & 0.98 & \textbf{100.0\%} & \textbf{99.3\%} & \textbf{88.9\%} & 0.337 & 99.3\% & 100.0\% & 99.3\% & 54.2\% \\
\midrule
\texttt{WITH\_SUBSTITUTE} (all) & 432 & 0.83 & \textbf{100.0\%} & \textbf{2.8\%} & 0.5\% & 0.007 & 3.5\% & 99.3\% & \textbf{16.4\%} & 4.2\% \\
\quad $M_G = 6$ & 144 & 0.83 & \textbf{100.0\%} & \textbf{0.0\%} & 0.0\% & -- & 0.0\% & 98.6\% & \textbf{9.7\%} & 4.2\% \\
\quad $M_G = 15$ & 144 & 0.83 & \textbf{100.0\%} & \textbf{2.8\%} & 0.0\% & 0.017 & 3.5\% & 100.0\% & \textbf{17.4\%} & 3.5\% \\
\quad $M_G = 30$ & 144 & 0.83 & \textbf{100.0\%} & \textbf{5.6\%} & 1.4\% & 0.002 & 6.9\% & 99.3\% & \textbf{22.2\%} & 4.9\% \\
\bottomrule
\end{tabular}
\end{table}

\begin{table}[!htbp]
\centering
\caption{Group exclusions and tolerance radii (Proposition~\ref{prop:wilks}). Mean $L_J$ uses certified groups. Mean $R$ and validity at $\pi=0.80$ use feasible fits. Realized fractions use $k=1$ on fresh units in S2 and the target radius on $T$ in S3.}
\label{tab:app-certify-family-mech2}
\scriptsize\renewcommand{\arraystretch}{0.96}
\setlength{\tabcolsep}{2.2pt}
\begin{tabular}{@{}llrrrrrrrr@{}}
\toprule
\multicolumn{10}{@{}l}{\textbf{Panel A. Group certification by response family}} \\
\midrule
Family & Scenario & $N$ & \multicolumn{4}{c}{\textbf{Mechanism~1 (\texttt{q\_oof\_hedged})}} & \multicolumn{3}{c}{Projected MCS ($\alpha=0.05$)} \\
\cmidrule(lr){4-7}\cmidrule(lr){8-10}
 &  &  & Cov.\ & Grp Cert & Amb.\ Win & Mean $L_J$ & Cov.\ & Grp Cert & Amb.\ Win \\
\midrule
Gaussian LS & \texttt{NULL\_ANCHOR} & 240 & \textbf{100.0\%} & 0.0\% & 0.0\% & -- & 97.5\% & 0.4\% & 0.4\% \\
 & \texttt{INDISP\_MOD} & 144 & \textbf{100.0\%} & 63.9\% & 63.9\% & 0.168 & 100.0\% & 79.9\% & 59.0\% \\
 & \texttt{INDISP\_STRONG} & 144 & \textbf{100.0\%} & \textbf{92.4\%} & \textbf{83.3\%} & 0.264 & 100.0\% & 91.7\% & 52.1\% \\
 & \texttt{WITH\_SUBSTITUTE} & 144 & \textbf{100.0\%} & \textbf{6.2\%} & 1.4\% & 0.009 & 100.0\% & \textbf{27.8\%} & 6.2\% \\
\midrule
Bernoulli GLM & \texttt{NULL\_ANCHOR} & 240 & \textbf{100.0\%} & 0.0\% & 0.0\% & -- & 95.8\% & 1.2\% & 1.2\% \\
 & \texttt{INDISP\_MOD} & 144 & \textbf{100.0\%} & 18.1\% & 18.1\% & 0.084 & 99.3\% & 81.2\% & 62.5\% \\
 & \texttt{INDISP\_STRONG} & 144 & \textbf{100.0\%} & \textbf{43.8\%} & \textbf{43.8\%} & 0.204 & 98.6\% & 93.8\% & 65.3\% \\
 & \texttt{WITH\_SUBSTITUTE} & 144 & \textbf{100.0\%} & \textbf{0.0\%} & 0.0\% & -- & 99.3\% & \textbf{11.8\%} & 4.9\% \\
\midrule
NB2 Count & \texttt{NULL\_ANCHOR} & 240 & \textbf{100.0\%} & 0.0\% & 0.0\% & -- & 97.5\% & 1.2\% & 0.8\% \\
 & \texttt{INDISP\_MOD} & 144 & \textbf{100.0\%} & 43.1\% & 43.1\% & 0.073 & 97.9\% & 71.5\% & 59.7\% \\
 & \texttt{INDISP\_STRONG} & 144 & \textbf{100.0\%} & \textbf{70.1\%} & \textbf{65.3\%} & 0.171 & 100.0\% & 74.3\% & 52.1\% \\
 & \texttt{WITH\_SUBSTITUTE} & 144 & \textbf{100.0\%} & \textbf{2.1\%} & 0.0\% & 0.001 & 98.6\% & \textbf{9.7\%} & 1.4\% \\
\midrule
\multicolumn{10}{@{}l}{\textbf{Panel B. Tolerance radii in simulation and on the benchmark}} \\
\midrule
Track / Regime & $\varepsilon$ ($t_{\mathrm{fl}}$) & $N$ & Feas.\ & Mean $R$ & $R{-}t_{\mathrm{fl}}$ & Real.\ & Val.\ $\pi_{80}$ & $R_{k_1}$ & Val.\ $k_1$ \\
\midrule
S2 \texttt{NULL} ($M_G{=}15/30$) & .05 (.049) & 480 & 100.0\% & 0.962 & +0.913 & 98.6\% & 100.0\% & 0.913 & 99.8\% \\
S2 \texttt{INDISP\_MOD} ($15/30$) & .05 (.049) & 288 & 100.0\% & 0.328 & +0.279 & 95.0\% & 95.5\% & 0.283 & 94.4\% \\
S2 \texttt{INDISP\_STR} ($15/30$) & .05 (.049) & 288 & 100.0\% & 0.221 & +0.172 & 95.1\% & 94.4\% & 0.192 & 92.0\% \\
S2 \texttt{WITH\_SUB} ($15/30$) & .05 (.049) & 288 & 100.0\% & 0.222 & +0.173 & 94.8\% & 94.8\% & 0.196 & 93.4\% \\
S2 All ($M_G{=}6$, $k_1$ only) & .05 (.049) & 672 & 0.0\% & --- & --- & 90.0\% & --- & 0.538 & \textbf{96.6\%} \\
\midrule
S3 \texttt{Direct\_134} & .05 (.049) & 123 & 93.5\% & \textbf{0.340} & +0.292 & 93.9\% & \textbf{96.5\%} & 0.309 & 92.7\% \\
S3 \texttt{Direct\_134} & .10 (.095) & 123 & 93.5\% & \textbf{0.443} & +0.348 & 94.0\% & \textbf{96.5\%} & 0.410 & 92.7\% \\
S3 \texttt{3Layer\_52} & .05 (.049) & 45 & 91.1\% & \textbf{0.371} & +0.323 & 92.4\% & \textbf{95.1\%} & 0.316 & 84.4\% \\
S3 \texttt{3Layer\_52} & .10 (.095) & 45 & 91.1\% & \textbf{0.462} & +0.367 & 92.6\% & \textbf{92.7\%} & 0.400 & 91.1\% \\
S3 \texttt{Flagship\_52} & .05 (.049) & 45 & 91.1\% & \textbf{0.349} & +0.300 & 93.0\% & \textbf{97.6\%} & 0.292 & 88.9\% \\
S3 \texttt{Flagship\_52} & .10 (.095) & 45 & 91.1\% & \textbf{0.440} & +0.345 & 93.4\% & \textbf{92.7\%} & 0.373 & 93.3\% \\
\bottomrule
\end{tabular}
\end{table}

\begin{table}[!htbp]
\centering
\caption{Certification of saved V3 fits. Of $134$ direct and $52$ three-layer fits, $134$ and $47$ were eligible ($110$ and $41$ non-null). Means condition on certification, taking the largest bound per task for typed groups. Panel B conditions on group presence. Ambiguity was checked only for the hedged reference.}
\label{tab:app-certify-stage3}
\scriptsize\renewcommand{\arraystretch}{0.96}
\setlength{\tabcolsep}{2.1pt}
\begin{tabular}{@{}llrrrrrrrr@{}}
\toprule
\multicolumn{10}{@{}l}{\textbf{Panel A. Certification by reference distribution}} \\
\midrule
Track (Act./Skip) & Ref.\ $q$ & Null FP & \texttt{ANY\_UPG} & Typed & Amb.\ & $\overline{L}_{\mathrm{any}}$ & $\overline{L}_{\mathrm{typ}}$ & $w^*_T\!\ge\!L_J$ & Max Gap \\
\midrule
\texttt{Direct\_134} (123/0) & \texttt{q\_finalist} & 0/24 (0.0\%) & 99 (90.0\%) & 90 (81.8\%) & --- & 0.419 & 0.367 & 99.7\% & $1.2{\times}10^{-3}$ \\
 & \textbf{\texttt{q\_oof\_hedged}} & \textbf{0/24 (0.0\%)} & \textbf{101 (91.8\%)} & \textbf{94 (85.5\%)} & \textbf{84} & \textbf{0.436} & \textbf{0.374} & \textbf{100.0\%} & $1.2{\times}10^{-3}$ \\
 & \texttt{q\_R2\_eavg} & 0/24 (0.0\%) & 101 (91.8\%) & 93 (84.5\%) & --- & 0.435 & 0.376 & 99.7\% & $1.2{\times}10^{-3}$ \\
\midrule
\texttt{3Layer\_52} (45/5) & \texttt{q\_finalist} & 0/6 (0.0\%) & 35 (85.4\%) & 32 (78.0\%) & --- & 0.474 & 0.380 & 100.0\% & $7.8{\times}10^{0}$ \\
 & \textbf{\texttt{q\_oof\_hedged}} & \textbf{0/6 (0.0\%)} & \textbf{36 (87.8\%)} & \textbf{34 (82.9\%)} & \textbf{31} & \textbf{0.513} & \textbf{0.426} & \textbf{100.0\%} & $6.4{\times}10^{-4}$ \\
 & \texttt{q\_R2\_eavg} & 0/6 (0.0\%) & 36 (87.8\%) & 33 (80.5\%) & --- & 0.512 & 0.434 & 100.0\% & $1.2{\times}10^{1}$ \\
\midrule
\texttt{Flagship\_52} (45/5) & \texttt{q\_finalist} & 0/6 (0.0\%) & 36 (87.8\%) & 33 (80.5\%) & --- & 0.494 & 0.414 & 100.0\% & $9.3{\times}10^{-4}$ \\
 & \textbf{\texttt{q\_oof\_hedged}} & \textbf{0/6 (0.0\%)} & \textbf{36 (87.8\%)} & \textbf{35 (85.4\%)} & \textbf{33} & \textbf{0.511} & \textbf{0.409} & \textbf{100.0\%} & $7.5{\times}10^{-4}$ \\
 & \texttt{q\_R2\_eavg} & 0/6 (0.0\%) & 36 (87.8\%) & 34 (82.9\%) & --- & 0.518 & 0.417 & 100.0\% & $7.8{\times}10^{-4}$ \\
\midrule
\multicolumn{10}{@{}l}{\textbf{Panel B. Group certification on the eligible non-null three-layer tasks}} \\
\midrule
\multicolumn{2}{@{}l}{Typed Mechanism Class} & Pres.\ & \multicolumn{2}{c}{\textbf{M1 (\texttt{q\_oof\_hedged})}} & M1(\texttt{fin}) & Proj.\ MCS & Amb.\ & Mean $L_J$ & $w^*_T\!\ge\!L_J$ \\
\midrule
\multicolumn{2}{@{}l}{\texttt{ANY\_UPGRADE}} & 41 & \multicolumn{2}{r}{\textbf{36/41 (87.8\%)}} & 85.4\% & 85.4\% & 0 & \textbf{0.513} & 100.0\% \\
\multicolumn{2}{@{}l}{\texttt{MEAN\_NONLINEAR}} & 34 & \multicolumn{2}{r}{\textbf{26/34 (76.5\%)}} & 70.6\% & 61.8\% & 23 & \textbf{0.474} & 100.0\% \\
\multicolumn{2}{@{}l}{\texttt{TRIG\_PERIODIC}} & 7 & \multicolumn{2}{r}{\textbf{5/7 (71.4\%)}} & 71.4\% & 57.1\% & 4 & \textbf{0.416} & 100.0\% \\
\multicolumn{2}{@{}l}{\texttt{TAIL\_DISP}} & 28 & \multicolumn{2}{r}{\textbf{18/28 (64.3\%)}} & 57.1\% & 46.4\% & 14 & \textbf{0.292} & 100.0\% \\
\multicolumn{2}{@{}l}{\texttt{POLY\_INTERACT}} & 33 & \multicolumn{2}{r}{\textbf{17/33 (51.5\%)}} & 45.5\% & 39.4\% & 14 & \textbf{0.380} & 100.0\% \\
\multicolumn{2}{@{}l}{\texttt{SCALE\_HETERO}} & 26 & \multicolumn{2}{r}{\textbf{13/26 (50.0\%)}} & 23.1\% & 26.9\% & 12 & \textbf{0.317} & 100.0\% \\
\multicolumn{2}{@{}l}{\texttt{HINGE\_THRESHOLD}} & 25 & \multicolumn{2}{r}{\textbf{11/25 (44.0\%)}} & 24.0\% & 12.0\% & 7 & \textbf{0.265} & 100.0\% \\
\multicolumn{2}{@{}l}{\texttt{RATIO\_MECH}} & 10 & \multicolumn{2}{r}{\textbf{3/10 (30.0\%)}} & 30.0\% & 30.0\% & 2 & \textbf{0.349} & 100.0\% \\
\multicolumn{2}{@{}l}{\texttt{EXP\_LOG}} & 17 & \multicolumn{2}{r}{\textbf{5/17 (29.4\%)}} & 17.6\% & 5.9\% & 4 & \textbf{0.134} & 100.0\% \\
\bottomrule
\end{tabular}
\end{table}

\clearpage
\section{Conditional quantiles with serially dependent observations}\label{app:quantile}

For a conditional quantile the event of interest is whether the observation falls below the fitted quantile. We replace the root likelihood score by a centered indicator and evaluate the resulting edits by pinball loss \citep{koenker1978regression}. Serial dependence also changes the construction of the three samples and the variance estimate used at the gate.

\subsection{Rank scores and chronological splits}
For an out-of-fold quantile $\hat q_i^{\mathrm{OOF}}$, put $r_i=y_i-\hat q_i^{\mathrm{OOF}}$. We use the two residuals
\[
 u_{i,\tau}=\tau-\ind\{r_i<0\},\qquad
 u_{i,\mathrm{mag}}=\rho_\tau(r_i)/\overline\rho_\tau-1,
\]
where $\rho_\tau$ is pinball loss and the bar denotes the sample mean. The first is related to regression rank scores \citep{gutenbrunner1993tests}. The second distinguishes errors of like sign by magnitude and is capped at $20$. For the anchor we standardize the target, $\tilde y=(y-\mu_y)/\sigma_y$, and smooth the loss as follows.

\begin{equation}
  \label{eq:smooth-pinball}
  \rho_{\tau,\delta}(r) \;=\; \ind\{r \ge 0\}\,\tau r \;+\; \ind\{r < 0\}\,(\tau - 1)r \;+\; \delta \log\!\bigl(1 + e^{-|r|/\delta}\bigr).
\end{equation}
In~\eqref{eq:smooth-pinball} we use $\delta=0.015\max(\mathrm{IQR}(\tilde y),\mathrm{sd}(\tilde y),0.1)$ and minimize the criterion by L-BFGS-B with analytic gradients. We calibrate the intercept at the empirical $\tau$-quantile.

For the orthogonalized basis $H_\perp$ write $S_a=H_\perp^\top u_\tau$, $V_0=\tau(1-\tau)H_\perp^\top H_\perp$ and $V_B=\sum_b S_{a,b}S_{a,b}^\top$ for block scores $S_{a,b}$. Before regularization, $V_a=V_0$ under independence. For time series we use $\max(V_B,V_0)$ in one dimension and $0.7V_B+0.3V_0$ otherwise. We rank edits by
\[
 \LM_{\tau,a}=S_a^\top V_a^{-1}S_a,\qquad
 \widehat{\Delta\mathrm{PB}}_a=
 \frac{\tau(1-\tau)}{2\hat f(0)}\frac{\LM_{\tau,a}-2d_a}{n_D},
\]
where $\hat f(0)$ is the residual density estimate at zero, truncated to $[10^{-3},10^3]$. We cap $\LM_{\tau,a}$ at $10^5$. On $D$ we also compute a dynamic quantile diagnostic \citep{engle2004caviar}.

At horizon $h$ we allocate $55\%$ to $D$, $20\%$ to $G$ and the remainder to $T$ after two gaps of $h-1$. \citet{giacomini2005evaluation} test whether combining forecasts improves on one of them. We test for a positive mean reduction in pinball loss on $G$ by a one-sided unit $t$ test at $0.05$. For time series the units are blocks and a second test with a regularized Newey--West variance \citep{newey1987simple} must also reject at $0.05$. We report tail coverage separately.

\paragraph{Complexity of a fitted quantile.}
Our FRED-MD panels \citep{mccracken2016fred} have $122$ predictors. Evidence for sparsity is often weak \citep{giannone2021economic}. We assess complexity out of sample \citep{chi2025macro}. Mode Q2 (\texttt{RSP-Quantile-OOSComp}) augments Q1 with two diagnostics from cross-validation using the same gaps.
\begin{equation}
  \label{eq:oos-comp}
  r_{\mathrm{OOS}}(M) \;\defeq\; \frac{\operatorname{Var}\!\bigl(\hat{q}_M^{\mathrm{OOF}}\bigr)}{\operatorname{Var}(y_D)},
  \qquad
  \mathrm{instab}_{\mathrm{OOS}}(M) \;\defeq\; \frac{\frac{1}{n_D}\sum_{i=1}^{n_D}\operatorname{Var}_{k}\!\bigl(\hat{q}_M^{(-k)}(x_i)\bigr)}{\operatorname{Var}(y_D)}.
\end{equation}
The first ratio in~\eqref{eq:oos-comp} measures the variation in held-out predictions and the second their sensitivity to the training folds. Both use the variance of $y_D$ as the denominator. Q2 combines a common penalty for the anchor, scores by economic group, complexity limits on individual terms and stacking by pinball loss on $D$ among near-optimal fits.

\subsection{Calibration and forecast comparisons}
\begin{figure}[!ht]
  \centering
  \includegraphics[width=0.95\textwidth]{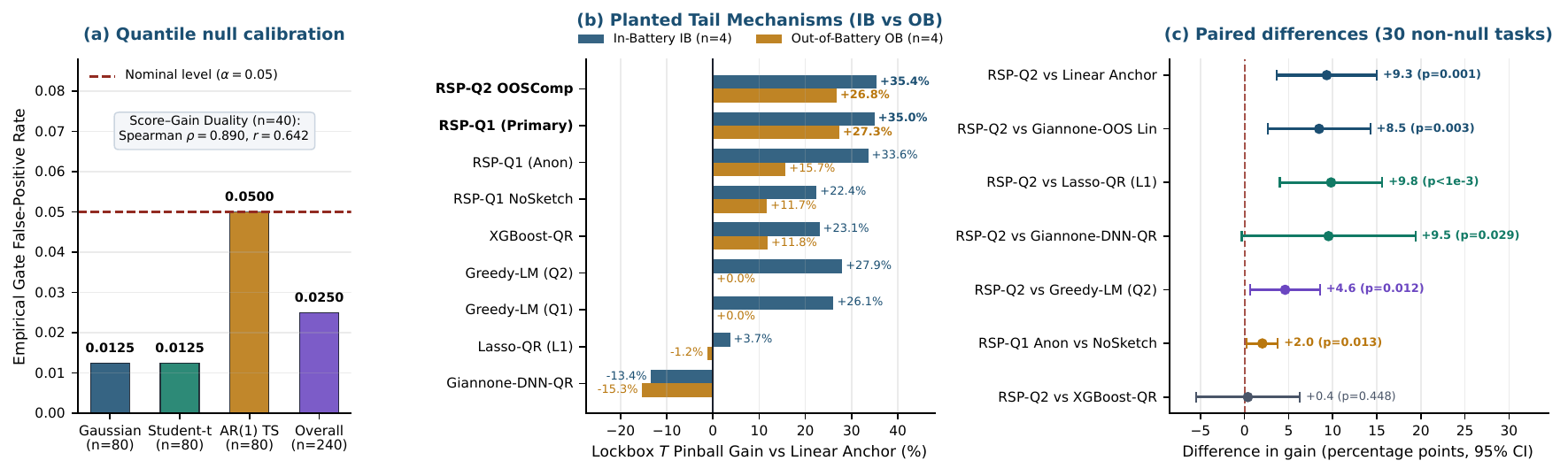}
  \vspace{-0.9em}
  \caption{Quantile forecasts. (a) Null rejection rates and agreement between predicted and realized gains. (b) Simulated alternatives inside and outside the initial collection. (c) Differences in percentage points on the $30$ non-null tasks with two-sided $95\%$ paired $t$ intervals and one-sided $p$-values.}
  \label{fig:app-quantile}
\end{figure}

Of $240$ null samples, $2.50\%$ passed the gate ($5.00\%$ for AR(1)). In $40$ further samples the rank correlation between predicted and realized gains was $0.8904$ (Figure~\ref{fig:app-quantile}).

We used six null tasks, eight simulated alternatives, twelve FRED-MD/QD forecasts and ten value-at-risk forecasts for NASDAQ, S\&P~500, VIX and BAA. The supplementary CSV gives all $30$ non-null results. All $563$ blind calls compiled. None of the $72$ specifications used \texttt{T4}. Listing~\ref{lst:quantile-specs} gives two examples.

\paragraph{Simulated outcomes.}
Of six nulls, Q1 admitted none and Q2 one (Student-$t_3$, $0.95$ quantile). Mean gains over the linear anchor were $-1.58\%$ for Q2, $-14.89\%$ for XGBoost and $-22.12\%$ for Giannone's neural fit. Four alternatives lay inside the collection and four outside. On the latter Q1 and Q2 gained $27.33\%$ and $26.77\%$. Q1 exceeded \texttt{Greedy-LM} ($0.00\%$) in all four cases ($p=0.0006$).

\paragraph{Choice of baseline.}
Table~\ref{tab:app-quantile-suites} uses the linear or unconditional forecast as indicated. Across $30$ non-null tasks Q2 reduced pinball loss by $9.32\%$ relative to the linear anchor ($p=0.0011$). Its advantages over Giannone's linear and neural fits, lasso and \texttt{Greedy-LM} were $8.46$, $9.53$, $9.81$ and $4.61$ percentage points (Table~\ref{tab:app-quantile-pairs}). The difference from XGBoost was $0.38$ points ($95\%$ CI $[-5.53,6.29]$). Losses exceeding $1\%$ occurred with frequency $0.033$ for Q2 and $0.133$ for XGBoost.

\paragraph{Forecast horizon and tail coverage.}
With expanding windows across the $22$ real series, Q2 gained $0.57\%$ relative to the unconditional forecast. On \texttt{fredmd\_cpi\_h12\_q95} the linear and complexity-penalized anchors lost $55.79\%$ and $14.18\%$ relative to the unconditional forecast. Q2 retained the latter anchor. At the $0.95$ quantile few observations fall in the upper tail. With the original fixed splits across all ten financial tasks, ungated XGBoost gained $6.26\%$ over the unconditional forecast. Its paired advantage over Q2 was $4.89$ points (two-sided signed-rank $p=0.037$).

\begin{table}[!htbp]
\centering
\caption{Percentage reduction in pinball loss relative to the linear fit (\texttt{vsAnc}) or unconditional quantile (\texttt{vsNv}). \texttt{ex-CPI12} omits the twelve-month CPI forecast. Harm is the frequency of losses exceeding $1\%$ against the linear fit, averaged first within each of $30$ non-null tasks. The last row uses $22$ real series.}
\label{tab:app-quantile-suites}
\tiny
\setlength{\tabcolsep}{2.3pt}
\begin{tabular}{@{}lcccccccc@{}}
\toprule
Method & \texttt{Q0\_null} & \texttt{Q1\_IB} & \texttt{Q1\_OB} & \texttt{Macro(12)} & \texttt{ex-CPI12} & \texttt{Fin(10)} & \texttt{ALL(30)} & Harm \\
 & (6, vsAnc) & (4, vsAnc) & (4, vsAnc) & (12, vsNv) & (11, vsNv) & (10, vsNv) & (vsAnc / vsNv) & ($<-1\%$) \\
\midrule
Unconditional Naive & -30.35\% & -20.51\% & -41.99\% & +0.00\% & +0.00\% & +0.00\% & -7.26\% / +0.00\% & 0.600 \\
Linear QR Anchor ($\mathcal{M}^{(0)}_\tau$) & +0.00\% & +0.00\% & +0.00\% & -14.32\% & -1.51\% & +0.91\% & +0.00\% / -0.01\% & 0.000 \\
Giannone OOS-Comp Linear & -2.21\% & -0.84\% & +0.00\% & -9.72\% & -0.55\% & +1.15\% & +0.86\% / +1.81\% & 0.100 \\
Lasso-QR ($\ell_1$ HiGHS) & +1.29\% & +3.69\% & -1.21\% & -14.61\% & -6.64\% & +3.01\% & -0.49\% / +0.86\% & 0.400 \\
Giannone DNN-QR (2025) & -22.12\% & -13.42\% & -15.35\% & +3.45\% & -0.60\% & +3.14\% & -0.21\% / +4.81\% & 0.433 \\
XGBoost-QR & -14.89\% & +23.05\% & +11.81\% & +1.89\% & -1.75\% & +6.26\% & +8.94\% / +11.96\% & 0.133 \\
Greedy-LM-QR (Q1) & +0.00\% & +26.09\% & +0.00\% & -14.32\% & -1.51\% & +0.91\% & +3.48\% / +2.99\% & 0.000 \\
Greedy-LM-QR (Q2) & -1.01\% & +27.94\% & +0.00\% & -9.72\% & -0.55\% & +1.20\% & +4.71\% / +5.15\% & 0.033 \\
RSP-Q1 Data-Space & -- & +23.85\% & +13.73\% & -14.32\% & -1.51\% & +0.91\% & +5.01\% / +4.03\% & 0.000 \\
RSP-Q1 NoSketch & +0.00\% & +22.42\% & +11.69\% & -14.32\% & -1.51\% & +0.91\% & +4.55\% / +3.46\% & 0.000 \\
RSP-Q1 (Anon) & +0.00\% & +33.59\% & +15.71\% & -14.32\% & -1.51\% & +0.91\% & +6.57\% / +5.11\% & 0.000 \\
\textbf{RSP-Quantile (Q1 Primary)} & +0.00\% & \textbf{+34.97\%} & \textbf{+27.33\%} & -14.23\% & \textbf{-1.42\%} & +1.47\% & \textbf{+8.54\%} / +6.80\% & 0.000 \\
RSP-Q2 OOSComp (Anon) & -1.58\% & +35.70\% & +9.90\% & -9.64\% & -0.47\% & +1.38\% & +7.16\% / +6.83\% & 0.067 \\
\textbf{RSP-Q2 OOSComp (Primary)} & -1.58\% & \textbf{+35.41\%} & \textbf{+26.77\%} & -9.72\% & \textbf{-0.55\%} & +1.31\% & \textbf{+9.32\%} / +8.56\% & 0.033 \\
\midrule
\multicolumn{9}{@{}p{0.97\linewidth}@{}}{\emph{Real-Time Expanding-Window Lockbox $T$ ($N=22$ Macro+Fin, vs.\ Exp.\ Naive):} Linear -1.33\% (Macro -4.91\%, Fin +2.96\%); Giannone-OOS Lin +0.46\%; RSP-Q1 -1.33\%; \textbf{RSP-Q2 OOSComp +0.57\%} (Macro -1.24\%, Fin +2.73\%).} \\
\bottomrule
\end{tabular}
\end{table}

\begin{table}[!htbp]
\centering
\caption{Paired differences in pinball gain (percentage points). Intervals and one-sided tests use paired $t$ statistics. Two-sided signed ranks omit $|\Delta|\le10^{-7}$ and are omitted for four-task comparisons. Ties use $10^{-4}$ points.}
\label{tab:app-quantile-pairs}
\scriptsize
\setlength{\tabcolsep}{4.0pt}
\begin{tabular}{@{}lcccccc@{}}
\toprule
Paired Contrast ($A - B$) & $n$ & Mean Diff & 95\% Paired $t$-CI & W/T/L & $p_t(A>B)$ & $p_{\mathrm{Wilc}}$ \\
\midrule
ALL (30): RSP-Q1 Primary $-$ Linear Anchor & 30 & +8.54\% & [+2.83\%, +14.25\%] & 10/20/0 & \textbf{0.002} & 0.002 \\
\textbf{ALL (30): RSP-Q2 OOSComp $-$ Linear Anchor} & 30 & +9.32\% & [+3.64\%, +15.01\%] & 13/13/4 & \textbf{0.001} & 0.001 \\
ALL (30): RSP-Q2 OOSComp $-$ Giannone-OOS Lin & 30 & +8.46\% & [+2.65\%, +14.27\%] & 10/20/0 & \textbf{0.003} & 0.002 \\
ALL (30): RSP-Q2 OOSComp $-$ Lasso-QR ($\ell_1$) & 30 & +9.81\% & [+4.00\%, +15.63\%] & 19/0/11 & \textbf{0.0009} & 0.011 \\
ALL (30): RSP-Q2 OOSComp $-$ Giannone-DNN-QR & 30 & +9.53\% & [-0.32\%, +19.37\%] & 19/0/11 & \textbf{0.029} & 0.129 \\
ALL (30): RSP-Q2 OOSComp $-$ Greedy-LM (Q2) & 30 & +4.61\% & [+0.66\%, +8.56\%] & 7/20/3 & \textbf{0.012} & 0.037 \\
ALL (30): RSP-Q1 Primary $-$ Greedy-LM (Q1) & 30 & +5.06\% & [+0.99\%, +9.13\%] & 8/20/2 & \textbf{0.008} & 0.014 \\
ALL (30): RSP-Q2 OOSComp $-$ XGBoost-QR & 30 & +0.38\% & [-5.53\%, +6.29\%] & 15/0/15 & 0.448 & 0.792 \\
ALL (30): RSP-Q1 Anon $-$ RSP-Q1 NoSketch & 30 & +2.02\% & [+0.26\%, +3.79\%] & 7/23/0 & \textbf{0.013} & 0.016 \\
ALL (30): RSP-Q2 OOSComp $-$ RSP-Q1 Primary & 30 & +0.78\% & [-0.67\%, +2.24\%] & 6/12/12 & 0.140 & 0.766 \\
\texttt{Q1\_OB} (4): RSP-Q1 Primary $-$ Greedy-LM (Q1) & 4 & +27.33\% & [+20.05\%, +34.60\%] & 4/0/0 & \textbf{0.0006} & -- \\
\texttt{Q1\_OB} (4): RSP-Q2 OOSComp $-$ Giannone-DNN & 4 & +42.12\% & [+19.09\%, +65.16\%] & 4/0/0 & \textbf{0.005} & -- \\
\texttt{Q2\_macro} (12): RSP-Q2 OOSComp $-$ RSP-Q1 & 12 & +2.13\% & [-1.53\%, +5.79\%] & 3/7/2 & 0.113 & 0.438 \\
\texttt{Q3\_fin} (10): RSP-Q2 OOSComp $-$ XGBoost-QR & 10 & -4.89\% & [-9.48\%, -0.31\%] & 3/0/7 & 0.981 & 0.037 \\
\bottomrule
\end{tabular}
\end{table}

\begin{lstlisting}[float=!htbp,basicstyle=\ttfamily\fontsize{6.8}{7.8}\selectfont,caption={Two fitted quantile programs evaluated on $T$ (pooled inputs, first repetition)},label={lst:quantile-specs}]
# 1. OB_q1_ratio_crisis (tau=0.05; Lockbox T vs Naive: +41.6%, vs Anc: +23.8%, Tier T1)
{"spec_mode":"SINGLE_QUANTILE","keep_linear_backbone":true,"n_free_params":0,"regularization":"oos_complexity_l2",
 "mean_basis_exprs":["safe_div(x_0*x_1*x_2, 1 + 0.5*(square(x_0)+square(x_1)+square(x_2)))", "x_1*x_4"]}
# 2. fin_nasdaq_w_q05 (Weekly NASDAQ VaR, tau=0.05; Gate p=0.046, T: +10.47% / +9.93% Expanding, Tier T2)
{"spec_mode":"COMBINE_QUANTILE","include_base_anchor":true,"members":[
  {"spec_mode":"SINGLE_QUANTILE","keep_linear_backbone":true,"regularization":"oos_complexity_l2","oos_complexity_cap":0.5,
   "active_groups":["Equity_Returns","Realized_Volatility","Commodities_NFCI"],"mean_basis_exprs":[]},
  {"spec_mode":"SINGLE_QUANTILE","keep_linear_backbone":true,"regularization":"oos_complexity_l2","oos_complexity_cap":0.7,
   "active_vars":["x_4","x_7","x_8","x_29","x_30"],"mean_basis_exprs":["relu(-x_29)","relu(x_30)"]}]}
\end{lstlisting}

\subsection{Reproducibility and reporting checklist}\label{app:checklist}
\paragraph{Experimental records.}
Blocks~1--3 comprise $75$, $168$ and $75$ tasks. The $40$ comparisons in Block~4 comprise $32$ E3 conditions and eight E6 pairs. Counting both members of each pair gives $48$ inputs and $96$ calls. The files \texttt{numbers\_b1.tex}, \texttt{numbers.tex} and \texttt{numbers\_supp.tex} supply the numerical macros. The tables in \texttt{tables/} and \texttt{tables\_supp/} use the saved JSON summaries. The run archive includes the initial calibrations, C1--C8 and N1, the $88$-task extension, the replication with \SuppModel{}, the cluster-level analysis and the two extrapolation studies. The V2, V3 and quantile records in Appendices~\ref{app:v3-ir}--\ref{app:quantile} use separate splits.

\paragraph{Design and computing resources.}
Section~\ref{app:registration} describes the SHA-256 manifests and split seeds. Section~\ref{app:compute} describes response caching and restrictions on tool use. Table~\ref{tab:unified-compute} reports CPU time and token counts by experiment. The cluster allocation included no GPU time. The supplement gives the task-level scores in CSV and JSON, with scripts for the gate calculations and selected numerical checks. We report the registered tests and subsequent analyses separately.

\paragraph{Scope of the claims.}
Appendix~\ref{app:proofs} gives the fifteen results for the main procedure, the qualifications in Section~\ref{app:audit} and the gate and pooling results in Section~\ref{app:gate-v3}. Proposition~\ref{prop:v3-blindspot} concerns a finite collection of root directions. The coverage guarantee concerns a fitted dictionary conditional on development. It does not establish the correctness of a scientific mechanism or identify an outcome outside the observed support.

\paragraph{Limitations.}
Section~\ref{sec:discussion} and Appendices~\ref{app:tables}--\ref{app:quantile} report the inconclusive H4 comparison, Block~2 P1 and P2, the first hypothesis for \rspllm{}+, the count models, reversed \texttt{Yacht} split, Gaussian-process fits of the coding agent, numerical sensitivity of the full search, the \texttt{decoy} naming condition and the limits of extrapolation.

\paragraph{Data and potential consequences.}
The empirical analyses used public, de-identified data. We collected no data from human participants and accessed no private records. An explicit program permits inspection of a restriction and its consequences. An incorrect restriction can still alter extrapolations, even when its removal has little effect on the development sample. A flagged assertion may be restricted in scope or deactivated. Its direction is never reversed automatically.

\end{document}